%% file: main.tex
\documentclass[11pt]{jmlr}
\usepackage{times}
\usepackage{mathtools}
\usepackage{booktabs,enumitem,array}
\usepackage{microtype}
\usepackage[capitalise,nameinlink,noabbrev]{cleveref}
\newtheorem{assumption}{Assumption}

\crefname{assumption}{Assumption}{Assumptions}
\providecommand{\qed}{{\unskip\nobreak\hfil\penalty50\hskip1em\null\nobreak\hfil
  \BlackBox\parfillskip=0pt\finalhyphendemerits=0\endgraf}}
\makeatletter
\AddToHook{cmd/@opargbegintheorem/after}{\phantomsection}
\makeatother
\AtBeginEnvironment{lemma}{\crefalias{theorem}{lemma}}
\AtBeginEnvironment{proposition}{\crefalias{theorem}{proposition}}
\AtBeginEnvironment{corollary}{\crefalias{theorem}{corollary}}
\AtBeginEnvironment{definition}{\crefalias{theorem}{definition}}
\AtBeginEnvironment{remark}{\crefalias{theorem}{remark}}

\DeclareRobustCommand{\appitemref}[1]{\hyperref[#1]{\mbox{Appendix~\Cref*{#1}}}}
\newcommand{\proofin}[1]{\mbox{\normalfont\small(Proof in #1)}}
\providecommand{\E}{}\renewcommand{\E}{\mathbb{E}}
\providecommand{\R}{}\renewcommand{\R}{\mathbb{R}}
\providecommand{\1}{}\renewcommand{\1}{\mathbf{1}}
\providecommand{\cA}{}\renewcommand{\cA}{\mathcal{A}}
\providecommand{\cD}{}\renewcommand{\cD}{\mathcal{D}}
\providecommand{\cE}{}\renewcommand{\cE}{\mathcal{E}}
\providecommand{\cF}{}\renewcommand{\cF}{\mathcal{F}}
\providecommand{\cL}{}\renewcommand{\cL}{\mathcal{L}}
\providecommand{\cP}{}\renewcommand{\cP}{\mathcal{P}}
\providecommand{\cQ}{}\renewcommand{\cQ}{\mathcal{Q}}
\providecommand{\mm}{}\renewcommand{\mm}{\mathbf{m}}
\providecommand{\Vcl}{}\renewcommand{\Vcl}{V_{\mathrm{cl}}}
\providecommand{\cdef}{}\renewcommand{\cdef}{c_{\mathrm{def}}}
\providecommand{\Vpc}{}\renewcommand{\Vpc}{V_{\mathrm{pc}}}

\providecommand{\Ltr}{}\renewcommand{\Ltr}{L_n^{\mathrm{tr}}}
\providecommand{\cR}{}\renewcommand{\cR}{\mathcal{R}}

\providecommand{\Rrng}{}\renewcommand{\Rrng}{R_{\mathrm{rng}}}
\providecommand{\dg}{}\renewcommand{\dg}{\mathsf{answer}}
\providecommand{\usd}{}\renewcommand{\usd}{\ensuremath{\mathdollar}}
\providecommand{\cI}{\mathcal I}
\providecommand{\df}{}\renewcommand{\df}{\mathsf{defer}}
\providecommand{\ct}{}\renewcommand{\ct}{\mathsf{cont}}
\providecommand{\kl}{}\renewcommand{\kl}{\mathrm{kl}}
\providecommand{\KL}{}\renewcommand{\KL}{\mathrm{KL}}
\providecommand{\TV}{}\renewcommand{\TV}{\mathrm{TV}}
\providecommand{\abs}{}\renewcommand{\abs}[1]{\lvert #1\rvert}
\providecommand{\norm}{}\renewcommand{\norm}[1]{\lVert #1\rVert}

\definecolor{paperlink}{HTML}{174D78}
\hypersetup{
  pdftitle={Certifying the Optimality of a Stopping Policy},
  pdfauthor={Yuexin Wu and Vasile Rus},
  pdfsubject={Optimality certificates for stopping policies},
  pdfkeywords={optimal stopping, model cascades, selective prediction, distribution-free inference, minimax lower bounds},
  colorlinks=true,linkcolor=paperlink,citecolor=paperlink,urlcolor=paperlink,
  bookmarksnumbered=true,bookmarksopen=false,pdfdisplaydoctitle=true
}

\newcommand{\authoremail}[1]{\href{mailto:#1}{\textsf{#1}}}
\title{Certifying the Optimality of a Stopping Policy}
\author[Yuexin Wu and Vasile Rus]{%
  \begin{tabular}{@{}c@{\hspace{4.6em}}c@{}}
    Yuexin Wu & Vasile Rus \\[1pt]
    {\small\authoremail{ywu10@memphis.edu}} &
    {\small\authoremail{vrus@memphis.edu}}
  \end{tabular}%
}
\date{}

\makeatletter
\renewcommand{\@jmlrmaketitle}{%
  \begingroup
  \centering
  {\fontsize{19}{23}\selectfont\bfseries\@title\par}%
  \vskip 11pt
  {\Large\@author\par}%
  \vskip 14pt plus 2pt minus 2pt
  \endgroup
}
\makeatother

\begin{document}
\maketitle
\thispagestyle{plain}

\begin{abstract}%
A language model proposes an answer. Should the system accept it, pay for another model or defer to a person? A stopping policy is a rule for making this choice based on what the system has seen so far. Can we certify that no alternative meeting the same limits on errors and deferrals could save more than \usd1,000 per million requests? Recording every model's output and the correct answer lets us estimate the cost of any fixed policy. Yet even for an optimal policy, arbitrarily large samples may fail to rule out substantial savings. Information that never improves a decision can make optimality harder to certify. We characterize the best achievable distribution-free lower bound on the optimal cost and give a method that approaches it. When finite summaries preserve the relevant predictions, certifying a given policy with safety to spare takes fewer samples than learning a near-optimal one. For systems with $m$ summary values across a fixed number of stages, the worst-case sample sizes are $\Theta(m/\log m)$ for certification and $\Theta(m)$ for learning, assuming a fixed, sufficiently high confidence level and sufficiently small positive constants for the feasibility margin and cost tolerance. For certification, the sample size is quadratic in the inverse of their product, up to logarithmic factors.
\end{abstract}


\section{Introduction}\label{sec:intro}

Suppose a service uses up to three language models per request. A stopping policy can accept the current answer, call the next model, or defer to a person. Our current policy spends \usd10{,}000 per million requests on extra calls and human review. A safe policy answers at least $70\%$ of requests autonomously and gets at most $15\%$ of those answers wrong. Risk control methods \citep{bates2021rcps,angelopoulos2025ltt} let us test both requirements for a given policy \citep{wu2026safe,wu2026certified}. If we know our current policy is safe, can we certify with $95\%$ confidence that no safe alternative could save more than \usd1{,}000 per million requests? For offline replay, we run all three models on each calibration request. The input, all outputs and the correct answer form a full trajectory. During evaluation, we reveal outputs in order until a fixed policy answers or defers and count only the fees it would incur. Ruling out savings above \usd1{,}000 requires showing that every safe policy costs at least \usd9{,}000.

To certify that a policy is close to optimal, we need a lower bound close to the true optimal cost. Even irrelevant information can put that bound out of reach. In a simplified version of this service, our \usd10{,}000 policy is optimal (\cref{exp:timestamp}). The first model reports high or low confidence. Our policy accepts all high-confidence answers and calls the second model on about $80\%$ of low-confidence requests. Adding an independent, continuously distributed timestamp to the first model's output leaves the optimal cost unchanged. If we require $95\%$ confidence for every distribution, the best achievable lower bound falls by more than $75\%$, from \usd10{,}000 to about \usd2{,}260 (\cref{tab:glance}). We can no longer reliably rule out savings of about \usd7{,}740. Because timestamps almost surely never repeat, the data are also consistent with a world in which each timestamp reveals the correct answer and both later outputs. If the timestamp first appears with the second model's output, it cannot guide the decision to pay for that call. The bound rises to \usd7{,}634, still below \usd9{,}000.

\begin{table}[t]
\centering\small
\setlength{\tabcolsep}{3pt}
\begin{tabular*}{\linewidth}{@{\extracolsep{\fill}}lcccc@{}}
\toprule
Timestamp first seen & Optimal cost & Best achievable lower bound & 20K trajectories & 20M trajectories\\
\midrule
Never & 0.628 & 0.628 & 0.511 & 0.625\\
After model 2 & 0.628 & 0.480 & 0.374 & 0.476\\
After model 1 & 0.628 & 0.142 & 0.061 & 0.139\\
\bottomrule
\end{tabular*}
\caption{Each extra call costs one unit and human review costs four. The optimum of 0.628 per request corresponds to \usd10{,}000 per million. The last two columns average the 95\% lower bounds from \cref{sec:barrier} over 100 runs per setting (\appitemref{tab:atoms}).}
\label{tab:glance}
\end{table}

\pagebreak[3]
With 1,000 times as much data, the mean bound in the last row of \cref{tab:glance} nears its limit but stays below a quarter of the optimum. Our three main contributions explain why this gap persists, show when a summary can close it, and bound the extra cost of discarding useful information (\cref{tab:results}).

\paragraph{Limits of certification from data alone.}
\citet{muller2025models} study risk lower bounds for a fixed class of predictors. We adapt their proof because the set of safe policies depends on the distribution. Grouping cases by observations so far lets us approach the best achievable lower bound (\cref{sec:barrier}).

\paragraph{Summaries that preserve the optimal cost.}
If we know the timestamp is independent, the limit returns to \usd10{,}000. Even some predictive features can be dropped at no cost (\cref{sec:summary}). \citet{jiao2019limits} show that estimating the minimum error can take fewer samples than learning a classifier. For finite sufficient summaries, the logarithmic saving persists across stages even when we do not know how often each score leads to the next. The sample bound is quadratic in inverse tolerance up to logarithmic factors (\cref{thm:value,cor:given}).

\paragraph{The cost of information loss.}
With a feasibility margin, \cref{thm:price} bounds the extra cost of using a summary. On the OVERRULING records, access to the raw input text lowers the optimal cost by \usd2{,}945 per million requests, more than our \usd1{,}000 target (\cref{sec:llm}).

\begin{table}[!tb]
\centering\small
\begin{tabular}{@{}>{\raggedright\arraybackslash}p{.205\linewidth}@{\hspace{.015\linewidth}}>{\raggedright\arraybackslash}p{.595\linewidth}@{\hspace{.015\linewidth}}>{\raggedright\arraybackslash}p{.170\linewidth}@{}}
\toprule
\textbf{Setting or task} & \textbf{Main finding} & \textbf{Reference}\\
\midrule
No distributional assumptions & The best achievable lower bound $\Vpc(P)$ limits every valid method at every sample size. Our lower bound approaches this limit for each distribution. & \Cref{thm:ceiling,thm:atoms}\\\addlinespace[3pt]
Summaries preserve optimal decisions & If this holds for all penalties on errors and deferrals, we can compare a policy with every safe alternative. & \Cref{thm:upper}\\\addlinespace[3pt]
Known bounds on information loss & The certificate covers policies that see the raw input. A feasibility margin also bounds the extra cost by $Br/(s+r)$. & \Cref{thm:price}\\\addlinespace[5pt]
Certify a given policy\newline with slack to spare & $\Theta(m/\log m)$ trajectories at fixed accuracy. The dependence on inverse accuracy is quadratic up to logarithmic factors. & \Cref{thm:value}\newline \Cref{cor:given}\\\addlinespace[3pt]
Learn a near-optimal\newline safe policy & Of order $m/(s^2\varepsilon^2)$ full trajectories. Without assumptions, no sample size works for all distributions. & \Cref{thm:lower}\newline \Cref{cor:minimax}\\
\bottomrule
\end{tabular}
\caption{Results at a glance. Here $\Vpc(P)$ is the optimal cost with partial foresight, $s$ the feasibility margin, $r$ the information loss budget and $\varepsilon B$ the cost tolerance. The last two rows compare worst-case sample sizes as $m$ grows for finite sufficient summaries under \cref{thm:value}, with the other parameters fixed.}
\label{tab:results}
\end{table}

\section{Problem Setting}\label{sec:setting}

\begingroup
\setlength{\abovedisplayskip}{8pt plus 2pt minus 4pt}
\setlength{\belowdisplayskip}{\abovedisplayskip}
\paragraph{The decision problem.}
Each additional model call is a test. At most $H$ tests follow the initial input~$X_0$. At stage $t$, the \emph{history} $S_t=(X_0,A_1,O_1,\ldots,A_t,O_t)$ records each test $A_j$ and its result $O_j$, with $S_0=X_0$. All policies share a fixed \emph{backbone}. Given $S_t$, it proposes an answer $\hat Y_t$ and, if $t<H$, selects the next test $A_{t+1}$. A \emph{full-history policy} $\pi$ uses $S_t$ and private randomness independent of the case to answer with $\hat Y_t$ ($\dg$), defer to a person ($\df$), or run the next test ($\ct$) if $t<H$.

A \emph{full trajectory} $Z=(X_0,Y,O_1,\ldots,O_H)$ records the initial input, the reference label $Y$ and all $H$ test results. Write $P$ for its distribution. Let $E_t=\1\{\hat Y_t\ne Y\}$ indicate a wrong proposal. At stopping stage $T$, $D$ indicates an autonomous answer and $W=DE_T$ an incorrect one. Cumulative test cost $\kappa_t(S_t)$ starts at zero and never decreases. With a deferral fee $\cdef\ge0$, the per-case cost is \mbox{$K=\kappa_T+\cdef(1-D)\le B$}. Here $B$ is a known upper bound on the total cost of serving a single request.

We aim to minimize expected cost $J(\pi;P)=\E_P K$, also written $J(\pi)$ or $J$, subject to two safety requirements. \emph{Coverage} $C=P(D=1)$ is the fraction of requests answered autonomously. For $C>0$, \emph{selective risk} $R=P(W=1\mid D=1)$ is the error rate among those answers. Given~$\alpha,\gamma\in(0,1)$, safety requires $R\le\alpha$ and $C\ge\gamma$. The risk and coverage \emph{slacks} per request are
\[
 G_1=\E_P[\alpha D-W]=\alpha C-CR=C(\alpha-R),\qquad
 G_2=\E_P[D-\gamma]=\E_P[D]-\gamma=C-\gamma.
\]
A policy is safe exactly when $G_1,G_2\ge0$. It has \emph{feasibility margin} $s>0$ if $G_1,G_2\ge s$. For $C>0$, the risk and coverage margins are $\alpha-R$ and $C-\gamma$. At $C=0$, the expectations give $G_1=0$ and $G_2=-\gamma<0$, so the policy is unsafe.

The \emph{optimal cost} is the lowest expected cost among safe full-history policies,
\[
 V(P)=\inf_{\pi:\,G_1,G_2\ge0}J(\pi;P),\qquad \inf\varnothing=+\infty.
\]
For a safe policy $\hat\pi$, the \emph{actual gap} $J(\hat\pi;P)-V(P)$ measures how much we could save by switching to the best safe alternative.

\paragraph{The certification problem.}
How tightly can we bound this gap when $P$ is unknown? For calibration we run all $H$ tests on each request, obtaining $n$ independent full trajectories from $P$. Because the backbone fixes the next test at each history, we can replay any stopping policy on the same full trajectory \citep{goel2017sample}. We reveal results until the policy stops and count only the costs it would incur. This estimates the cost of any \emph{frozen} policy, one fixed before calibration.

To bound possible savings, we need a lower bound $L_n$ on every safe policy's cost. It fails if $L_n>V(P)$. A \emph{gap certificate} returns a policy $\hat\pi$ and bound $\Gamma_n$ or declines ($\Gamma_n=+\infty$). It fails if the returned policy is unsafe or its actual gap exceeds $\Gamma_n$. Either procedure is \emph{$\delta$-valid} on $\cQ$ if its failure probability is at most $\delta\in(0,1)$ for every $P\in\cQ$, and distribution-free if $\cQ$ contains all distributions.

Let $U_n$ be an upper confidence bound on $J(\hat\pi;P)$. If $\hat\pi$ is safe and both cost bounds hold, then
\[
 L_n\le V(P)\le J(\hat\pi;P)\le U_n.
\]
Thus $\Gamma_n=U_n-L_n$ bounds the actual gap. For $\delta$-validity, it suffices that under each $P\in\cQ$, with probability at least $1-\delta$, we either decline to certify or return a safe policy for which both cost bounds hold.

\par\endgroup

\section{Limits of certification from data alone}\label{sec:barrier}

If our policy is optimal and we know its cost, the bound on savings reduces to $V(P)-L_n$. How much of this gap can more data close? In \cref{tab:glance}, a timestamp distinguishes requests without predicting outcomes. To see why this matters, we compare decisions with and without foresight.

A \emph{plan} specifies when to stop and whether to answer or defer, possibly at random. At stage $t$, a policy uses only $S_t$ and private randomness (\emph{non-anticipation}). A \emph{clairvoyant plan} sees the full trajectory $z$, including the label $Y$, from the start.

A history $x$ at stage $t$ is an \emph{atom} if $P(S_t=x)>0$ and \emph{non-atomic} otherwise. A \emph{partially clairvoyant plan} follows an ordinary policy until its first non-atomic history, when it may see the full trajectory. Once a continuous timestamp appears, for example, the probability that another independent request has exactly the same history is zero.

Under the same safety constraints, let $\Vcl(P)$ and $\Vpc(P)$ be the optimal costs with full and partial foresight. Since a plan can ignore information, $\Vcl(P)\le\Vpc(P)\le V(P)$. We will show that $\Vpc(P)$ is the \emph{ceiling} for distribution-free lower bounds. For finite $V(P)$ and $L_n$,
\[
 V(P)-L_n =
 \underbrace{V(P)-\Vpc(P)}_{\text{gap due to the information structure}}
 + \underbrace{\Vpc(P)-L_n}_{\text{shortfall below the ceiling}} .
\]
\paragraph{What more data cannot resolve.}
No matter how much data we collect, a distribution-free lower bound cannot reliably exceed $\Vpc(P)$. When $\Vpc(P)<V(P)$, the gap between these two costs persists even as the sample size grows.

\begin{theorem}[Distribution-free ceiling]\label{thm:ceiling}
Fix $P$, $n$ and any distribution-free $\delta$-valid procedure.
\begin{enumerate}[label=(\alph*),leftmargin=*,itemsep=2pt,topsep=2pt,parsep=0pt]
\item A lower bound $L_n$ satisfies $\Pr(L_n>\Vpc(P))\le\delta$. If $X_0$ has no atoms, $\Vpc(P)=\Vcl(P)$.
\item With probability at least $1-\delta$, a gap certificate declines or returns a safe policy $\hat\pi$ with\par
{\centering\upshape
$\displaystyle
 \underbrace{\Gamma_n}_{\text{reported bound}}\ \ge\
 \underbrace{J(\hat\pi;P)-V(P)}_{\text{actual gap}}\ +\
 \underbrace{V(P)-\Vpc(P)}_{\text{unavoidable excess}}.$\par}
\end{enumerate}
\noindent\proofin{\cref{app:laws}}
\end{theorem}

In \cref{sec:intro}, the timestamp reveals nothing about the correct answer to a fresh request. Yet for any fixed sample size, fresh requests are difficult to distinguish from draws from a sufficiently large random table of such requests \citep{barber2020binary,muller2025models}. In the table, each timestamp identifies a row, so a fixed policy can match a clairvoyant plan. A distribution-free certificate must allow for these potential savings, even when the current policy is already optimal on fresh requests.

\paragraph{What more data can resolve.}
At each stage, we group requests by what the policy has observed so far. Each group forms a node and splits into branches when new observations differ. We call the resulting tree the \emph{empirical tree}. A policy must assign the same action probabilities to all requests at a node. A singleton imposes no restriction, but each atom eventually recurs. We need not know which histories are atoms.

For a fixed plan, sampling error can lead us to underestimate either safety slack, $G_1$ or $G_2$, or overestimate the cost. We apply a one-sided Hoeffding bound to each of these three quantities, allocating a failure probability of $\delta/3$ to each. This allows us to relax both safety constraints by $e_n=\sqrt{\log(3/\delta)/(2n)}$ and subtract $Be_n$ from the minimum empirical cost (\cref{app:atoms}).

\begingroup
\setlength{\topsep}{4pt plus 2pt minus 3pt}
\setlength{\abovedisplayskip}{\topsep}
\setlength{\belowdisplayskip}{\topsep}
\begin{definition}[Empirical tree bound]\label{def:tree}
Hats denote averages over the empirical law $\hat P_n$ and policy randomness. Set $\min\varnothing=+\infty$ and define
\[
\Ltr=\Big[\min\big\{\hat J(\pi):\ \pi\text{ non-anticipative under }\hat P_n,\ \hat G_1(\pi)\ge-e_n,\ \hat G_2(\pi)\ge-e_n\big\}-Be_n\Big]_+.
\]
\end{definition}

\begin{theorem}[Attainment by the empirical tree]\label{thm:atoms}
\begin{enumerate}[label=(\alph*),leftmargin=*,nosep]
\item \textbf{Validity.} For every $n$, $\Ltr$ is a distribution-free $\delta$-valid lower bound on $V(P)$.
\item \textbf{Finite-sample accuracy.} Suppose the set $\cR_P$ of atoms across all stages is finite and some partially clairvoyant plan has $G_1,G_2\ge s>0$. For every $n$ and $\beta\in(0,1)$, with probability at least $1-\beta$,
\[
 \Vpc(P)-\Ltr\le B\left(1+\frac1s\right)
 \left(e_n+\sqrt{\frac{\abs{\cR_P}\log3+\log(1/\beta)}{2n}}\right).
\]
\item \textbf{Asymptotic attainment.} For every $P$, $\Ltr\to\Vpc(P)$ almost surely with the confidence levels in \hyperlink{tree-levels}{Appendix~\ref*{app:atoms}}. The bounds are valid simultaneously for all $n$. \proofin{\cref{app:atoms}}
\end{enumerate}
\end{theorem}
\endgroup

In \cref{thm:atoms}(b), the shortfall bound decreases as $1/\sqrt n$. With the timestamp after model 2, the limit of 0.480 in \cref{tab:glance} corresponds to \usd7,634 per million, below the \usd9,000 target.

Real clocks have finite precision, so two requests can share a timestamp. We model such a timestamp as an independent random identifier, uniform over $N$ values. Let $P_N$ be the law of a trajectory drawn from $P$ with this identifier added. The policy sees it from stage $\ell\in\{0,\ldots,H\}$. The backbone and fees are unchanged. A policy can simulate the identifier, so $V(P_N)=V(P)$. Let $V^{(\ell)}(P)$ be the optimal safe cost if a plan may see the full trajectory upon reaching $\ell$. For $N\ge H-\ell+2$, every distribution-free $\delta$-valid lower bound satisfies
\begin{equation}\label{eq:finiteID}
 \Pr_{P_N}\!\left(L_n>V^{(\ell)}(P)\right)
 \le \delta+\frac{n(n-1)}{N-H+\ell-1}.
\end{equation}
When repeats are rare, averaging over random assignments of decisions to identifiers nearly reproduces the original sample law (\hyperlink{proof-finite-ID}{Appendix~\ref*{app:laws}}). For fixed $H$, exceeding $\delta$ in \eqref{eq:finiteID} by a constant requires $\Omega(\sqrt N)$ trajectories. In \cref{tab:glance}, replace the first model's timestamp by such an identifier with $N=10^{18}$. Even with 20 million trajectories, a distribution-free 95\% lower bound exceeds $V^{(0)}(P)=0.142$ with probability below $5.04\%$. Yet for fixed $N$ all histories here are atoms, so the empirical tree eventually approaches the true optimum of about $0.628$. Approximating the optimum itself is a different task. At fixed accuracy, order $N/\log N$ trajectories suffice for every law with a fixed margin (\cref{thm:value}).

\section{Summaries that preserve the optimal cost}\label{sec:summary}

A summary condenses the observed history. For instance, it may retain every model answer but discard an independent timestamp. When can we use such summaries to certify optimality against full-history policies, and how much data does this take?

\subsection{Sufficient summaries}\label{sec:sufficient}

\paragraph{Discrete scores.}
Consider a score that classifies risk as low, medium or high. To decide whether to answer or call another model, we need the current error probability, the expected fee for another call and the distribution of the next score.

\begin{assumption}[Finite sufficient summary]\label{ass:S}
At stage $t$, a known map fixed before calibration summarizes the history $S_t$ by a score $\chi_t\in[m_t]=\{1,\ldots,m_t\}$. There are functions $\rho_t,p_t,\bar c_t$, possibly unknown, such that at each applicable stage
\[
 P(\hat Y_t\ne Y\mid S_t)=\rho_t(\chi_t),\quad
 P(\chi_{t+1}=y\mid S_t)=p_t(y\mid\chi_t),\quad
 \E[\kappa_{t+1}-\kappa_t\mid S_t]=\bar c_t(\chi_t).
\]
\end{assumption}

A \emph{cell} $(t,\chi_t)$ pairs a stage with one of its possible scores. Histories in the same cell have the same error probability, the same distribution of the next score and the same expected cost of the next call. The transition probabilities $p_t$ need not be known.

A deterministic rule $f$ assigns one action $f(t,\chi_t)$ to each cell. At the last stage, three risk levels give $2^3=8$ ways to choose when to answer or defer. A mixture $w$ draws one rule at random for each request and follows it at every stage, as in CROS \citep[Section~3.4]{wu2026safe}.

\begin{lemma}[Mixtures of rules]\label{lem:reduction}
Under \cref{ass:S}, every full-history policy $\pi$ has the same $(J,G_1,G_2)$ as some mixture over the set $\cF$ of all such rules. If a safe policy exists, some mixture attains $V(P)$. \proofin{\cref{app:reduction}}
\end{lemma}

These mixtures suffice because they can match any safe policy's cost, error rate and coverage.

\paragraph{Continuous scores.}
A neural network may summarize the observed history by a continuous risk score. Before calibration, fix the network and a nonempty class $\cF$ of candidate rules. Each $f\in\cF$ uses only the current stage and score and need not be safe.

To compare these rules with all full-history policies, we use Lagrangian relaxation. For nonnegative prices $\theta=(\lambda,\mu)$ on risk and coverage, define the adjusted cost $\cL(\pi;\theta)=J-\lambda G_1-\mu G_2$. Since every safe policy has nonnegative slacks,
\[
 g_{\mathrm{full}}(\theta)\coloneqq\inf_{\pi}\cL(\pi;\theta)
 \le \inf_{\pi:\,\mathrm{safe}}J(\pi;P)=V(P).
\]

Restricting policies to $\cF$ can raise the minimum adjusted cost $g_{\cF}(\theta)=\inf_{f\in\cF}\cL(f;\theta)$ above $V(P)$. To recover a valid lower bound, assume that for known $a,b\ge0$,
\begin{equation*}\tag{P}\label{eq:priced}
 \underbrace{g_{\cF}(\lambda,\mu)-a-\lambda b}_{\text{corrected lower bound}}
 \le g_{\mathrm{full}}(\lambda,\mu)\le V(P)
 \quad\text{for all }\lambda,\mu\ge0.
\end{equation*}
Here $a$ allows for extra cost and $b$ for lost risk slack, with no loss of coverage (\cref{app:priceproof}). Under \cref{ass:S}, taking all rules gives $a=b=0$ by \cref{lem:reduction}. Otherwise, these allowances require independent justification. Accurate prediction on calibration data alone does not establish \eqref{eq:priced}.

\paragraph{Three systems with the same score.}\label{ex:scores}
Can a summary discard information that helps predict errors without increasing the optimal cost? We construct three systems with equally well-calibrated risk scores. They differ only in what the discarded information reveals about errors. In one system, this information improves prediction but leaves the optimal decision unchanged. In another, it substantially reduces the cost of meeting the same safety requirements.

Suppose we can only answer or defer ($H=0$, $\cdef=B=1$), with $\alpha=0.1$ and $\gamma=0.7$. The input consists of a score $Z_0$ uniform on $[0,1/4]$ and a binary feature $I$ omitted by the score. Given $Z_0=z$, the answer is wrong with probability $z$ and $I=1$ with probability $z$ in all three systems.

\begin{center}
\small
\phantomsection\label{tab:score-systems}
\begin{tabular*}{\linewidth}{@{\extracolsep{\fill}}clcc@{}}
\toprule
 & & \multicolumn{2}{c}{Optimal cost}\\
\cmidrule(l){3-4}
System & What $I$ reveals at a given score & Score alone & Full input\\
\midrule
A & No additional information about errors & $1/5$ & $1/5$\\
B & For $z<0.1$, two risks at or below $0.1$ & $1/5$ & $1/5$\\
C & Whether the answer is wrong & $1/5$ & $1/36$\\
\bottomrule
\end{tabular*}
\end{center}

Using the score alone, the best policy answers the lowest-scoring $80\%$ of requests at exactly $10\%$ risk. In B, $I$ can distinguish a $5\%$ risk from a $10\%$ risk. Both favor answering at every pair of constraint prices because the risk is within the limit and deferral costs money. In C, $I$ identifies every error, allowing the policy to meet the same requirements by deferring only $1/36$ of all requests.

Score thresholds satisfy \eqref{eq:priced} with $a=b=0$ in A and B. In C, $a=0$ requires $b>0$. The Brier bound on $b$ uses only scores and errors and converges to $5/48$ in all three systems. With the omitted bit $I$, we can consistently estimate the smallest $b$ if the excess risk above $10\%$ is nondecreasing in the score within each group. Without this ordering, no upper bound valid for all such distributions can converge to zero in A or B, even with full trajectories (\cref{app:score}).

\subsection{Constructing an optimality certificate}\label{sec:construct}

Sampling error can make a safe competitor look unsafe or an unsafe policy look safe. We therefore solve two problems on the same data. We relax the constraints to keep all safe competitors in the comparison and tighten them to select a policy for deployment.

Hats denote averages from replay on $n$ full trajectories. Choose $e$ so that, with probability at least $1-\delta$, every $f\in\cF$ satisfies
\[
 \abs{\hat J-J}\le Be,\qquad \abs{\hat G_1-G_1}\le e,\qquad \abs{\hat G_2-G_2}\le e.
\]
For finite $\cF$, we denote $e$ by $e_n$ and use Hoeffding's inequality and a union bound (\hyperlink{finite-radius}{Appendix~\ref*{app:priceproof}}). For infinite $\cF$, we assume the regularity condition there and use uniform bounds (\cref{app:score} and \cref{app:replaygrowth}). By linearity, these bounds cover any mixture chosen on the same data.

Let $w_-$ and $w_+$ be the mixtures minimizing empirical cost $\hat J(w)$ for comparison and deployment, respectively. We allow competitors the extra cost $a$ and lost risk slack $b$ in \eqref{eq:priced}. With fixed fees and all rules on finite summary histories, an information loss bound gives $b$ with $a=0$ (\cref{sec:loss}).

\[
\begin{array}{lccc}
 &\hat G_1\ge &\hat G_2\ge &\text{cost bound}\\
 \mathcal W_-\ \text{(competitors)} & -e-b & -e & L_n=[\hat J(w_-)-Be-a]_+\\
 \mathcal W_+\ \text{(deployment)} & e & e & U_n=\min\{B,\hat J(w_+)+Be\}
\end{array}
\]
Set $L_n=0$ if $\mathcal W_-$ is empty. Return $w_+$ if feasible and decline otherwise.

\begin{theorem}[Certification by constraint prices]\label{thm:upper}
On the simultaneous confidence event above,
\begin{enumerate}[label=(\alph*),leftmargin=*,itemsep=2pt,topsep=2pt,parsep=0pt]
\item Any returned policy is safe with $J(w_+)\le U_n$. Under \eqref{eq:priced}, $L_n\le V(P)$ even if the procedure declines. On return, $U_n-L_n$ then bounds the actual gap.
\item Under \eqref{eq:priced}, if some full-history policy has feasibility margin $s>0$ and $2e+b\le s$, the procedure returns a policy satisfying
\[
 J(w_+)-V(P)\le U_n-L_n\le 2Be+a+\frac{B(2e+b)}{s}.
 \tag*{\proofin{\cref{app:priceproof}}}
\]
\end{enumerate}
\end{theorem}

By the same linear programming argument as in CROS \citep[Proposition~1]{wu2026safe}, each feasible program admits an optimal mixture of at most three rules.

In (b), $w_-$ can miss the deployment thresholds by $2e+b$ and $2e$. The margin gives a mixture at least $s$ above both relaxed thresholds. Using it in place of $w_-$ with probability $(2e+b)/s$ restores feasibility. Even a lower bound on $V(P)$ alone can incur the $1/s$ factor (\appitemref{thm:marginvalue}).

At 20 million trajectories, the mean lower bound is 0.139 when model 1 reports the timestamp (\cref{tab:glance}). Knowing its independence, we can drop it. Enumerating rules on the resulting sufficient summary raises the mean bound to 0.621 in all three settings, near the optimum of 0.628 (100 runs each, \appitemref{tab:atoms}).

\subsection{Sample complexity of learning and certification}\label{sec:samples}

A lower bound of \usd9,000 would settle the question in \cref{sec:intro} without telling us which policy to deploy. How much data does this save? We first ask how much data learning a safe policy requires.

A design specifies the backbone, fees and summary maps. Write $\mm=(m_0,\ldots,m_H)$ for the numbers of cells at each stage and $m=\sum_{t=0}^H m_t$ for their sum. Let $\cP_{\mm}(B,s)$ contain the laws for that design satisfying \cref{ass:S}, with costs in $[0,B]$ and some policy with both slacks at least $s$. Set $s_0=\min\{\alpha/2,(1-\alpha)(1-\gamma)/16\}$ and $d=\sum_t\lfloor(m_t-3)/2\rfloor$.

\begin{theorem}[Lower bound for policy learning]\label{thm:lower}
Fix $H\ge0$, $B>0$, $\min_t m_t\ge3$, $d\ge1$, $0<s\le s_0$ and $0<\delta\le1/16$. If $n\ge(d+\log(1/\delta))/(256s^2)$, there is a design for which every $\delta$-valid gap certificate on $\cP_{\mm}(B,s)$ satisfies $\Pr_P\bigl(\Gamma_n\ge c_{\alpha,\gamma}\frac Bs\sqrt{(d+\log(1/\delta))/n}\bigr)\ge\frac1{16}$ for some $P$ in that class. A learner returning an unsafe policy with probability at most $\delta$ under each law must, for some $P$, refuse or return a safe policy with at least this actual gap with probability at least $1/16$. Here $c_{\alpha,\gamma}>0$ depends only on $\alpha,\gamma$. \proofin{\cref{app:lower}}
\end{theorem}

\begin{corollary}[Minimax rate]\label{cor:minimax}
Under \cref{thm:lower}, let $\min_t m_t\ge8$ and $2e_n\le s$. For every design and $P\in\cP_{\mm}(B,s)$, \cref{thm:upper} with all rules gives, with probability at least $1-\delta$, a safe policy with $U_n-L_n\le3Be_n/s=O\bigl(\frac Bs\sqrt{(m+\log(1/\delta))/n}\bigr)$. \proofin{\cref{app:lower}}
\end{corollary}

In the hard cases, both error rates in a pair of cells exceed $\alpha$ by an amount proportional to $s$. With few observations per cell, a learner cannot reliably identify the safer member. Recovering $\Delta$ units of slack by deferring costs about $B\Delta/s$. For fixed $\delta<1/16$ and sufficiently small $\varepsilon$, learning to accuracy $\varepsilon B$ needs order $m/(s^2\varepsilon^2)$ samples (\cref{app:evallearn}).

Can we use fewer trajectories if we only want to bound the optimal cost without learning a near-optimal policy? We know the design and $s$, but the cell and transition probabilities may be arbitrary and unknown. Let $n_V^\star$ denote the least $n$ for which every design admits a procedure that uses $n$ independent full trajectories to compute a lower bound $L_n$ satisfying
\[
 \Pr_P\{0\le V(P)-L_n\le\varepsilon B\}\ge1-\delta
 \qquad\text{for every }P\in\cP_{\mm}(B,s).
\]

\begin{theorem}[Certifying the optimal cost across stages]\label{thm:value}
Fix $\alpha,\gamma\in(0,1)$. There exist $c,\varepsilon_0>0$ and $m_\dagger$ depending only on $\alpha,\gamma$ such that, for fixed $H\ge0$, $0<\delta<1/16$, $0<s\le s_0$ and $0<\varepsilon\le\varepsilon_0$, every $B>0$ and every allocation with $\min_t m_t\ge8$ and $m\ge m_\dagger$ satisfy
\[
 c\,\frac{m}{h^2\log m}\le n_V^\star\le C_{H,\delta}\frac{m}{h^2}
 \min\left\{1,\frac{\log^{5H+7}(e/h)}{\log m}\right\},\qquad h=s\varepsilon .
\]
\noindent The lower bound allows $s,\varepsilon$ to vary with $m$. The upper bound holds for all $0<s,\varepsilon\le1$ and $m\ge8$. If $H=0$ and $h\ge m^{-a}$ for fixed $a>0$, it improves to $C_{a,\delta}m/(h^2\log m)$. \proofin{\cref{app:finitevalue,app:treevalue,app:onestep}}
\end{theorem}

At fixed accuracy, bounding the optimum saves a factor of order $\log m$ over learning. Each extra call adds a conditional expectation. Yet the exponent of $1/\varepsilon$ stays at two, up to logarithmic factors. The upper bound beats the learning rate if $\log^{5H+7}(e/h)=o(\log m)$.

\paragraph{Proof sketch.}
At fixed constraint prices, we need the expected minimum adjusted cost. A direct recursion would estimate every future decision to the final precision. Instead we start with a rough estimate and add corrections at successively finer scales. To compare two resolutions, use the same next trajectory for both. They can then differ only through their estimates of future costs. Independent trajectories could give different answers even if both estimates were exact.

We cannot draw a fresh trajectory with a specified score. In a block of Poisson mean $N$, average the $X$ matches and multiply by $w_X=1-2(-\tau)^X X!/(2X+2)!$, returning zero if $X=0$. For a score of probability $p$, the cosine series gives $0\le p(1-\E w_X)\le4/(N\tau)$. Taking $\tau$ proportional to $\log m$ at fixed accuracy bounds the total missing mass by $O(m/(N\log m))$.

Large weights raise variance. Reveal blocks from the leaves up, averaging over ancestors. A score requested with mass at most $p$ contributes a factor $p^2$ to variance, cancelling the $1/p$ in the variance of a conditional average. We approximate each correction by a polynomial. Smaller corrections need lower degrees. When large coefficients threaten this variance bound, a pilot sample narrows the interval we must approximate.

For the converse, allowing a correct answer at only one stage embeds a single decision over $\Theta(m)$ cells. Two priors on masses and errors match $\Theta(\log m)$ moments. Their mean absolute deviations differ by order $s\varepsilon$, separating optimal costs by more than $\varepsilon B$ while keeping samples hard to distinguish.

\begin{corollary}[Certifying a given policy]\label{cor:given}
Under \cref{thm:value} fix $\pi$ before calibration and $s_\pi>0$. Write $N_V$ for the upper bound in \cref{thm:value} at tolerance $\varepsilon/2$ and failure level $\delta/2$. A $\delta$-valid gap certificate on $\cP_{\mm}(B,s)$ uses at most $N_V+16\log(1/\delta)/\min\{\varepsilon,s_\pi\}^2$ trajectories, up to rounding. Whenever both slacks of $\pi$ are at least $s_\pi$, it returns $\pi$ with $\Gamma_n\le J(\pi;P)-V(P)+\varepsilon B$ with probability at least $1-\delta$. At fixed $H,\alpha,\gamma,s,\varepsilon,\delta$, uniformly for $0<s_\pi\le s$, the worst case over designs and policies requires order $m/\log m+1/s_\pi^2$ observations as $m$ grows. \proofin{\cref{app:given}}
\end{corollary}

At fixed accuracy and margin, slack of order $1/\sqrt m$ can erase the saving. In the example without a timestamp, the optimal policy never passed the safety test in $100$ runs of $20$ million requests each. Raising the second-call rate on low-confidence requests to $85\%$ cost an additional \usd620 per million but met the \usd1,000 certification target in every run (\cref{exp:timestamp}).

\section{The cost of information loss}\label{sec:loss}

Two questions can elicit the same sequence of model answers, yet the last answer may be much less reliable on one of them. A policy that remembers only the answers must treat both cases alike. What could it save by reading the question?

In this section the policy keeps all summaries it has seen. Each stage contributes a finite-valued signal, and $\chi_t$ records the sequence through stage $t$. We fix the maps before calibration and allow \cref{ass:S} to fail. Let $V_\chi(0)$ be the minimum expected cost of a safe mixture of rules using $(t,\chi_t)$. When $V_\chi(0)$ is finite, the \emph{decision loss} $V_\chi(0)-V(P)$ measures the extra cost of relying on these summaries, even if we know the distribution exactly.

To bound this extra cost without knowing $V(P)$, we measure how much the summary changes the predictions available to the policy. With a fixed fee at each stage, only two predictions in \cref{ass:S} matter. Write $\rho_t^S$ and $\rho_t^\chi$ for the probabilities that the current answer is wrong given $S_t$ and $\chi_t$, respectively. Let $p_t^S$ and $p_t^\chi$ be the corresponding distributions of $\chi_{t+1}$. Averaging over full trajectories, we define the information loss as
\[
 A=\underbrace{\sum_{t\le H}\E\abs{\rho_t^S-\rho_t^\chi}}_{\text{change in error probabilities}}
 +\underbrace{\sum_{t<H}\E\,\TV(p_t^S,p_t^\chi)}_{\text{change in the next summary's distribution}} .
\]
Here $\TV$ is total variation distance.

If the full history helps a policy decide when to answer, $V_\chi(0)$ may exceed $V(P)$. To account for these potential savings, we relax the risk constraint only when evaluating competitors. A valid \emph{information loss budget} $r\ge A/2$ allows $r$ extra expected errors per request in this calculation. The policy we deploy must still meet both original requirements.

Write $V_\chi(r)$ for the minimum cost over mixtures with $G_1\ge-r$ and $G_2\ge0$. Let $L_n(r)$ be the lower bound in \cref{thm:upper} using all rules on the recorded summaries and $(e,a,b)=(e_n,0,r)$.

\begin{theorem}[Certification with information loss]\label{thm:price}
Fix $P$. Suppose $\chi_t$ records all summary signals through stage $t$ and each stage has a fixed call fee.
\begin{enumerate}[label=(\alph*),leftmargin=*,itemsep=3pt,topsep=2pt,parsep=0pt]
\item \emph{Decision loss.} For every $r\ge A/2$, $V_\chi(r)\le V(P)\le V_\chi(0)$. If a mixture has feasibility margin $s>0$, then
\[
 0\le V_\chi(0)-V(P)\le \frac{Br}{s+r}.
\]
\item \emph{Certification.} On the confidence event of \cref{thm:upper}, $L_n(r)\le V_\chi(r)$ for all $r\ge0$. For $r\ge A/2$ this gives $L_n(r)\le V(P)$. If a mixture has margin $s\ge2e_n$, the procedure returns a safe policy with $J(w_+)-V(P)\le U_n-L_n(r)$ for every such budget. \proofin{\cref{app:priceloss}}
\end{enumerate}
\end{theorem}

Within a cell, prediction differences average to zero, so selection can exploit at most half their mean absolute value (\appitemref{lem:view} and \appitemref{ex:inputloss}). Mixing in a policy with margin $s$ restores safety. The decision loss can be zero, as in system~B of \cref{sec:sufficient}. Using \cref{thm:price} requires an upper bound on the information loss~$A$. Calibration data alone may leave us unable to rule out large losses (\appitemref{cor:untestable}).

\section{Experiments with language model cascades}\label{sec:llm}
We illustrate the certificates of \cref{thm:upper,thm:price} on a simulated cascade with a known information loss budget and on recorded model outputs without one.

\paragraph{A known limit on information loss.}
In the simulation of \cref{tab:glance} without a timestamp, we hide the confidence flag on a random $1\%$ of requests until the second call. Competitors see it immediately. The summary violates \cref{ass:S} because the hidden flag predicts errors. Its known masking probability gives $r=0.005$ (\cref{exp:timestamp}). With 20 million trajectories per run and $95\%$ confidence, \cref{thm:price} gave a mean lower bound of \usd9,332 per million and a mean upper bound of \usd10,217 on the selected policy's cost. Across 100 runs the reported bound on savings averaged \usd885. Every policy was safe and every bound was valid and below \usd1,000, the target from \cref{sec:intro}.

\paragraph{A comparison restricted to the same signals.}

On OVERRULING \citep{zheng2021casehold}, models judge whether a sentence overrules an earlier court decision. We treat 2,160 FrugalGPT records \citep{chen2024frugalgpt} as an equally weighted population. Policies see whether GPT-J gave an allowed answer and whether successive models agree. We require at least $70\%$ coverage and at most $10\%$ errors among answers. We exclude the first call, fix later fees at their recorded means and price human review at ten GPT-4 calls. We selected the models, the fees and three of the seven methods below after seeing these records, so results on the records are descriptive (\cref{exp:overruling,exp:fixed}).

Here no design limits the information lost by hiding the sentence. All seven methods in \appitemref{tab:certcost} compare against every safe policy using this same signal history, including policies that use the third model or defer. The optimum is \usd5,210 per million requests. Each method targets $95\%$ confidence in safety and a bound of at most \usd1,000 on potential savings. We report the first of 22 tested sizes at which at least $95\%$ of 2,000 paired resamples yielded a policy and a bound in $[0,\usd1{,}000]$.

The first five methods apply \cref{thm:upper} with simultaneous bounds over enumerated rules (\appitemref{prop:widths}). Their first sizes reaching $95\%$ success range from 10,000 to 500,000. On the records, the best of them misses the target despite leaving just \usd519 in possible savings. It gives the exact policy cost of \usd5,729. To reach the target it must show that competitors spend at least \usd4,729. It can establish only \usd3,239 because some rules defer on unseen requests.

The last two methods exploit an expense that all safe competitors face (\appitemref{prop:earlyprice}). The initial signal cannot identify first-model errors, so competitors must often pay for help. Even a perfect third model would leave the optimum unchanged at these fees. The resulting lower bound of \usd5,018 suffices both for always taking the second answer and for randomly skipping some second calls. Only these methods reach the target at a tested size below 2,160, namely 1,500 and 750. At 750 the randomized policy met the target in 1,988 of 2,000 resamples. Two of these policies were unsafe, consistent with $95\%$ confidence. These comparisons do not test the asymptotic rate in \cref{thm:value}.

\paragraph{Giving competitors the sentence.}
Each sentence identifies a record. A policy can call the second model just on 834 sentences where it corrects the first, leaving 216 errors at full coverage. The optimum falls to \usd2,265 (\cref{exp:overruling}). Even the best summary policy now leaves \usd2,945 in real savings. Unlike an independent timestamp, the text changes the optimum itself. This also explains why the guarantee from \cref{thm:price} is weak here. The text reveals whether the first answer is wrong and whether the next answer will agree. Even the smallest allowed relaxation $r=A/2$ lets a competitor accept every first answer at zero additional cost (\cref{exp:overruling}). More samples cannot close the decision gap on this population. The lookup advantage need not transfer to new sentences.

\filbreak
\section{Related work}\label{sec:related}

\paragraph{Safety and optimality.}
Risk control certifies safety \citep{bates2021rcps,angelopoulos2025ltt,geifman2017selective,wu2026safe}. \citet{wu2026certified} determine how many cases this takes for a fixed policy. We ask how much a safe alternative could save. \citet[Theorem~2]{li2026babr} compare against a finite class with prescribed safety margins. Our benchmark includes every safe full-history policy, even at equality. We relax constraints to bound the optimum \citep{guigues2017bounds} and tighten them for deployment \citep{rigollet2011np}. In our setting, the feasibility margin affects both certification and learning. A similar dependence arises when learning a policy that must satisfy constraints exactly \citep{vaswani2022cmdp}.

\paragraph{Limits of the data.}
Optimizing over sampled paths can underestimate the multistage optimum even in the limit \citep[Section~2]{shapiro2003inference}. \citet{muller2025models} show that for a fixed predictor class, a valid risk lower bound rarely exceeds the minimum empirical risk on a much larger sample. Here the distribution also determines which policies are safe. We adapt their resampling argument \citep[see also][]{barber2021limits,lee2021distribution} by reweighting paths to preserve binding constraints. The first non-atomic history determines when foresight becomes possible. This yields a limit for every valid procedure at every sample size, attained asymptotically by the empirical tree (\cref{thm:ceiling,thm:atoms}). Elsewhere, prophet inequalities take foresight as a benchmark for stopping rules \citep{hill1992survey,correa2019iid}. With a simulator, penalties remove its advantage \citep{rogers2002monte,brown2010information}, and smoothness assumptions permit confidence bounds \citep{glanzer2025bounds}. Without either, every valid bound must allow for foresight (\cref{app:related}).

\paragraph{Summaries.}
Thresholds on a score can be optimal \citep{franc2023optimal} and audited jointly \citep{cieslak2026choice}. When a score loses information, \citet{perez2025grouping} measure the regret at one threshold. Our threshold depends on unknown constraint prices, so condition~\eqref{eq:priced} compares adjusted costs at every price \citep[cf.][for constrained omniprediction]{hu2023omni}. Across stages, \citet{subramanian2022ais} require uniformly accurate reward and transition predictions. \Cref{thm:price} instead uses average discrepancies and a feasibility margin to bound the extra cost of safety.

\paragraph{Estimating an optimum.}
\citet[Corollary~1]{jiao2019limits} obtain logarithmic savings for Bayes error under equal priors and one known uniform class-conditional law \citep[cf.][for bandits]{kong2020sublinear}. Our one-stage bound uses distance estimation \citep{jiao2018l1}. With several stages we must estimate nested expectations. Multilevel estimators can draw fresh samples at a given history \citep{syed2023optimal,sen2026multistage}, and \citet{hironaka2023estimating} use joint samples with low-dimensional outer variables. We allow arbitrary transitions and have only full trajectories.

\section{Discussion and open problems}\label{sec:open}

Full trajectories determine what we can evaluate. The information structure determines what we can certify. Sample complexity determines how much evidence this takes. Three questions remain.
\begin{enumerate}[leftmargin=*,nosep]
\item Can we remove the extra logarithms in $1/(s\varepsilon)$ from \cref{thm:value} for multiple stages? The polynomial expansion can be expensive even when it saves samples.
\item The lower bound in \cref{thm:value} relies on unknown cell probabilities. What is the minimax rate if they are known but the transition probabilities are unknown?
\item What external evidence can justify a small information loss budget (\appitemref{cor:untestable})?
\end{enumerate}\phantomsection\label{endmain}

\newpage
\pdfbookmark[1]{Research Interests and Open Collaboration}{collaboration}
\section*{Research Interests and Open Collaboration}
\begingroup
\setlength{\parindent}{0pt}
\setlength{\parskip}{5pt}
My research interests include applications of combinatorics and graph theory to economics and operations research. I am also interested in statistical learning theory, causal inference, and sequential decision-making, with particular emphasis on AI safety and oversight.

I welcome collaboration with anyone who shares a curiosity about mathematics, regardless of academic background or institutional affiliation. I especially encourage students and independent researchers with limited access to research opportunities or mentorship to reach out.

A question, a conjecture, or a partial proof is enough to start a conversation. I hope we can explore these problems together and learn from each other. \textbf{I am equally interested in problems you may wish to share with me.}

\hfill Yuexin Wu\quad{\small\authoremail{ywu10@memphis.edu}}\par
\endgroup

\pdfbookmark[1]{AI usage}{ai-usage}
\section*{AI usage}
We asked ChatGPT and OpenAI Codex (including GPT-6) to review prior work, edit prose, write experimental code, develop and check the multiscale proof and other arguments for \cref{thm:value} and \cref{app:score}, study accuracy and known cell probabilities, and check the information available to each policy. We asked Codex to design and run the delayed-confidence simulation, check the effect of hiding the input, derive and verify \eqref{eq:finiteID}, explain the tree variance, and condense and check an earlier proof on information loss budgets. We asked Claude (Fable~5.2 and Opus~5.6) to revise prose, check proofs, organize \cref{sec:samples,sec:open}, draft \cref{cor:minimax,cor:given} with their proofs and \cref{app:related}, restructure the proof in \cref{app:treevalue} into lemmas with an explicit estimator, and run the simulation of a policy with slack in \cref{exp:timestamp}.

\pdfbookmark[1]{References}{references}

\input{references}
\newpage
\appendix
\crefalias{section}{appendix}
\crefalias{subsection}{subappendix}
\pdfbookmark[1]{Guide to the proofs}{appendix-guide}
\input{appendix}

\end{document}

%% file: appendix.tex

\paragraph{Probability assumptions.}\phantomsection\label{app:probability}
The trajectory and history spaces are standard Borel. This ensures that future test results have a conditional distribution given $S_t$, even with continuous timestamps. We assume all maps are measurable. In particular, a returned policy's action is jointly measurable in the calibration sample, the random seeds and the current history. Thus expected costs and the probability of understating the true gap are well defined.

\begin{center}
\hypertarget{tab:roadmap}{\textbf{Guide to the proofs}}\par\smallskip
\small
\setlength{\tabcolsep}{3pt}
\begin{tabular}{@{}>{\raggedright\arraybackslash}p{0.29\linewidth}>{\raggedright\arraybackslash}p{0.23\linewidth}>{\raggedright\arraybackslash}p{0.45\linewidth}@{}}
\toprule
Result & Proof & Related results\\
\midrule
\Cref{thm:ceiling} and \eqref{eq:finiteID} & \cref{app:laws} & finite identifiers\\
Clairvoyant costs & \cref{app:clduality} & duality without a feasibility margin (\cref{lem:strongdual})\\
\Cref{thm:atoms} (empirical tree) & \cref{app:atoms} & a bound using a finite set of atoms (\cref{prop:atomsF})\\
\Cref{lem:reduction,thm:upper} & \cref{app:reduction,app:priceproof} & confidence radii (\cref{prop:widths})\\
\Cref{thm:lower,cor:minimax} (learning) & \cref{app:lower} & the comparison in \cref{app:evallearn}\\
\Cref{thm:value} (optimal cost) & \cref{app:finitevalue,app:treevalue,app:onestep} & matching moments, multiscale estimation and the one-stage refinement\\
\Cref{cor:given} (a given policy) & \cref{app:given} & replay, a reduction to \cref{thm:value}, a two-point test\\
\Cref{thm:price} (information loss) & \cref{app:view,app:priceloss} & the recursion (\cref{app:model}) and limits on estimating information loss (\cref{cor:untestable})\\
\Cref{sec:llm} (cascades) & \cref{exp:timestamp,exp:overruling,exp:fixed} & delayed confidence, raw text and fixed fees (\cref{prop:earlyprice})\\
Continuous representations & \cref{app:score,app:replaygrowth} & risk allowances and uniform bounds\\
\bottomrule
\end{tabular}
\end{center}

We write $P^{\otimes n}$ for the joint law of $n$ independent draws from $P$. We use $\Pr_P$ for event probabilities when we need to specify the sampling distribution $P$. Probabilities include any independent random seed used by the procedure. To study a selected policy on fresh data, we use Hoeffding's lemma conditional on the observed $\sigma$-algebra $\mathcal H$ \citep{hoeffding1963}. If $\E[\xi\mid\mathcal H]=0$ and, given $\mathcal H$, the variable $\xi$ lies in an interval of length $\ell$, then $\E[e^{u\xi}\mid\mathcal H]\le e^{u^2\ell^2/8}$ for all $u\in\R$.


\section{What full trajectories can certify}\label{app:barrier}

\subsection{The two sampling distributions in Theorem~\ref{thm:ceiling}}\label{app:laws}

A procedure valid for every distribution must also work on every finite population \citep{bahadur1956,barber2020binary,muller2025models}. We construct populations in which an ordinary policy can implement a partially clairvoyant plan. If the plan meets a constraint with equality, even small sampling fluctuations may make that policy unsafe. Reweighting the population will preserve cost and both slacks exactly.

\paragraph{Proof of (a).}
The case $\Vpc(P)=+\infty$ is immediate. Otherwise fix $\varepsilon>0$ and a partially clairvoyant plan $q^\circ$ with $G_1,G_2\ge0$ and $J\le\Vpc(P)+\varepsilon$ under $P$. To keep track of all three quantities, average over the plan's private randomness on each trajectory $z$. Write $u(z)\in[0,B]\times[-1,1]^2$ for the resulting vector of cost and contributions to $G_1,G_2$, in that order. Its mean $m=\E_Pu(Z)$ satisfies $m_1\le\Vpc(P)+\varepsilon$ and $m_2,m_3\ge0$.

\emph{Step 1. Identify the histories that permit lookup.}
Draw a file $\zeta=(z_1,\dots,z_N)$ of $N$ independent full trajectories from $P$. Almost surely no two rows share a history that is non-atomic under $P$. Indeed, fix $j\ne k$ and $t$. Conditional on $z_j$, the probability of a match at stage $t$ is $P(S_t=s)$ at $s=S_t(z_j)$. It is zero whenever $s$ is not an atom. Integrating over $z_j$ and taking the finite union over pairs and stages proves the assertion.

\emph{Step 2. Implement the plan by a policy on this population.}
At an atom of $P$, take the action of $q^\circ$ at that history, using the same private randomness. The first time a history is not an atom, look up the unique $z_j$ with that history and follow the rest of $q^\circ$ on $z_j$. If the lookup fails, defer. With atomless $X_0$ a partially clairvoyant plan can see the full trajectory immediately, so $\Vpc(P)=\Vcl(P)$. The file is fixed when we define this policy. Each action therefore depends only on the current history and private randomness. The policy reproduces the outcomes of $q^\circ$ on every row.

For any distribution $Q=\sum_jw_j\delta_{z_j}$ on the rows, the mean vector is $\sum_jw_ju(z_j)$. If its last two coordinates are nonnegative, the policy is safe under $Q$ and $V(Q)$ is at most the first coordinate.

\emph{Step 3. Match the three means exactly.}
Uniform weights approximate the means, but even a tiny decrease in a zero slack could invalidate Step~2. Write $u_j=u(z_j)$ and let $m_N$ and $C_N$ be the empirical mean and covariance matrix, with divisor $N$. Consider the weights
\[
w_j=\frac1N\Big[1-(u_j-m_N)^\top C_N^+(m_N-m)\Big],
\]
where $C_N^+$ denotes the Moore--Penrose inverse. These are the implied probabilities of Euclidean empirical likelihood \citep{antoine2007euclidean}. Use them whenever they are positive and match the three means, and otherwise set $w_j=1/N$. We show that the fallback is almost surely unnecessary for all sufficiently large $N$.

Let $\Sigma$ be the covariance matrix of $u(Z)$. Every direction in its kernel has zero variance, so $u(Z)-m$ lies almost surely in the range of $\Sigma$. The same is true of $u_j-m_N$ and $m_N-m$. By the strong law, $C_N\to\Sigma$ and $m_N\to m$. On the range of $\Sigma$ its nonzero eigenvalues are bounded away from zero. Thus, almost surely for all large $N$, $C_N$ has exactly this range and $\norm{C_N^+}\le2\norm{\Sigma^+}$, also trivially true if $\Sigma=0$. The proposed weights sum to one by centering, and
\[
\sum_jw_ju_j=m_N-C_NC_N^+(m_N-m)=m.
\]
Moreover, with $c=\sqrt{B^2+8}$ bounding $\norm{u_j-m_N}$, we have
$\max_j\abs{Nw_j-1}\le2c\norm{\Sigma^+}\norm{m_N-m}\to0$.
In particular all weights are eventually positive. Write $Q_\zeta=\sum_jw_j\delta_{z_j}$. With probability $1-p_N$, where $p_N\to0$, all three means match. On this event Step~2 gives $V(Q_\zeta)\le m_1\le\Vpc(P)+\varepsilon$.

\emph{Step 4. Compare the sampling distributions.}
To sample from $Q_\zeta^{\otimes n}$, draw $n$ independent indices with probabilities $w$. Conditional on $\zeta$, replacing these by independent uniform indices changes the distribution of the indices by at most
$\frac n2\sum_j\abs{w_j-1/N}\le\frac n2\max_j\abs{Nw_j-1}$ in total variation.
Under uniform sampling the chance of any repeated index is at most $\binom n2/N$. Conditional on distinct indices, averaging over $\zeta$ gives exactly $P^{\otimes n}$. Hence the total variation distance between the mixture of $Q_\zeta^{\otimes n}$ over random files and $P^{\otimes n}$ is at most
\[
\tau_N=\E\min\{1,\tfrac n2\max_j\abs{Nw_j-1}\}+\binom n2/N.
\]
The first term tends to zero by dominated convergence. The second tends to zero because $n$ stays fixed. For later use, the same bound compares the joint distributions of the file and indices under weighted sampling and under uniform sampling conditioned on distinct indices. The first term bounds the effect of changing the weights. The second bounds the effect of conditioning on distinct indices. Appending an independent seed preserves this bound.

\emph{Step 5. Transfer validity to $P$.}
For every $\zeta$, validity under $Q_\zeta$ gives $\Pr_{Q_\zeta}(L_n>V(Q_\zeta))\le\delta$. When the three means match, the event $\{L_n>\Vpc(P)+\varepsilon\}$ implies $\{L_n>V(Q_\zeta)\}$. Its probability under the mixture is therefore at most $\delta+p_N$. Step~4 now yields
$\Pr_P(L_n>\Vpc(P)+\varepsilon)\le\delta+p_N+\tau_N$.
First let $N\to\infty$. Then let $\varepsilon\downarrow0$, using that the events $\{L_n>\Vpc(P)+1/k\}$ increase to $\{L_n>\Vpc(P)\}$. \qed

\paragraph{Proof of (b).}
The calibration sample may determine the returned policy. How can we compare its cost and constraints under $P$ and $Q_\zeta$ despite this dependence? The unused rows in the file supply the independent observations we need.

If $\Vpc(P)=+\infty$, no policy is safe under $P$, so validity at $P$ bounds the probability of any return by $\delta$. Otherwise use the construction of part~(a). Let $\mathcal B_Q$ denote the event that the procedure returns a policy that is unsafe under $Q$ or has $\Gamma_n<J(\hat\pi;Q)-V(Q)$. By assumption $\Pr_Q(\mathcal B_Q)\le\delta$ for every $Q$. Under uniform sampling of distinct indices, Step~4 bounds the probability of $\mathcal B_{Q_\zeta}$ by $\delta+\tau_N$.

Condition on the indices, sample and random seed in this experiment. If the procedure returns a policy $\hat\pi$, it is now fixed. The $N-n$ unused trajectories are still independent draws from $P$. Define $u_\pi(z)$ as in part~(a) for a policy $\pi$ and put $\bar B=\max\{B,1\}$. Replacing the weights by uniform ones and then dropping the sampled indices gives
\begin{multline*}
\Big\|\sum_jw_ju_{\hat\pi}(z_j)-\E_Pu_{\hat\pi}(Z)\Big\|_\infty\le\bar B\max_j\abs{Nw_j-1}+\frac{2n\bar B}N\\
+\Big\|\frac1{N-n}\sum_{j\text{ unused}}u_{\hat\pi}(z_j)-\E_Pu_{\hat\pi}(Z)\Big\|_\infty .
\end{multline*}
The first term vanishes by Step~3 and the second because $n$ is fixed. The conditional Hoeffding inequality gives convergence in probability to zero for the third. Thus, whenever the procedure returns a policy, $J(\hat\pi;Q_\zeta)-J(\hat\pi;P)$ and $G_k(\hat\pi;Q_\zeta)-G_k(\hat\pi;P)$ converge to zero in probability. At the same time $V(Q_\zeta)\le\Vpc(P)+\varepsilon$ with probability tending to one.

Except on events of vanishing probability, a return with $\min_kG_k(\hat\pi;P)<-2\varepsilon$ or $\Gamma_n<J(\hat\pi;P)-\Vpc(P)-3\varepsilon$ therefore implies $\mathcal B_{Q_\zeta}$. The event involving $\hat\pi$ under $P$ depends only on the sample and seed. The sample consists of $n$ independent draws from $P$ and is independent of the seed. Hence this event has probability at most $\delta+\tau_N+o(1)$. Let $N\to\infty$ and then $\varepsilon\downarrow0$. \qed

\paragraph{Finite identifiers.}\hypertarget{proof-finite-ID}{}
We prove \eqref{eq:finiteID}. Let $P$ be the law of the original trajectory $Z$. The identifier $I$ is observed from stage $\ell$ onward and has no effect on the backbone or fees. Under $P_N$, $I$ is independent of $Z$ and uniform on $[N]=\{1,\ldots,N\}$. A policy can simulate this observation with a private draw, so $V(P_N)=V(P)$. Let $V^{(\ell)}(P)$ be the infimum over safe plans that follow a policy before $\ell$ and may see $Z$ upon reaching $\ell$. The key is that a policy can use an identifier to look up a terminal decision even when it cannot identify the entire trajectory.

\emph{Encoding the decision.}
If $V^{(\ell)}(P)$ is infinite the bound is immediate. Otherwise fix a safe plan within $\xi>0$ of this value. Move any deferral at or after $\ell$ to $\ell$ on the same cases. This preserves both slacks and cannot raise the cost, since test costs never decrease. Conditional on $Z=z$, let $h(z)$ be the probability of reaching $\ell$. Given $z$ and arrival, the remaining plan selects one of $d_\ell=H-\ell+2$ instructions, namely defer at $\ell$ or answer at one of the stages $\ell,\ldots,H$. Write $q_a(z)$ for its conditional probability of instruction $a$. When $h(z)=0$ set the instruction to deferral. These probabilities are measurable by integrating over the private seed and dividing by $h(z)$ where positive.

Draw $Z\sim P$ and then $A^\circ$ according to $q(Z)$. Set $p_a=\Pr(A^\circ=a)$, $b_N=N-d_\ell+1\ge1$ and reserve $k_a=\lceil b_N p_a\rceil$ distinct slots for each instruction, disjoint across instructions. This fits since $\sum_a k_a<b_N+d_\ell=N+1$. Choose a slot $U$ uniformly among those for $A^\circ$. Instructions of zero probability need no slots. Decode any unused slot as deferral. A fixed permutation $\sigma$ of $[N]$ names the slots. Let $Q_\sigma$ be the law of $(Z,I)$ with $I=\sigma(U)$.

Under $Q_\sigma$, a policy runs the original prefix with fresh private randomness. Upon reaching $\ell$, it decodes the instruction from $I$ using its fixed mapping and follows it. Before $\ell$ the joint law of the original trajectory and the prefix decisions is unchanged. Given $Z=z$, the probability of reaching $\ell$ and executing $a$ is $h(z)q_a(z)$, exactly as in the modified plan. This uses the independence of the prefix seed from the slot draw given $Z$. Thus the cost and both slacks match exactly, even for binding constraints. For every fixed $\sigma$,
\[
 V(Q_\sigma)\le V^{(\ell)}(P)+\xi .
\]

\emph{Comparing samples.}
We may assume $n\le N$ since otherwise the right side of \eqref{eq:finiteID} exceeds one. Let $\overline Q_n$ be the average of $Q_\sigma^{\otimes n}$ over a single uniform permutation shared by all $n$ requests. Generate independent triples $(Z_i,A_i^\circ,U_i)$ as above and independently draw $n$ uniform identifiers $I_i$. If the slots are all distinct and the identifiers are all distinct, choose a uniform permutation subject to $\sigma(U_i)=I_i$ for every $i$. Otherwise use an independent uniform permutation. Conditional on the triples, the permutation is uniform in either branch of this construction after averaging over the identifiers in that branch. Indeed, for distinct slots the ordered identifiers conditional on being distinct are uniform without replacement, and each such assignment has $(N-n)!$ extensions. Hence $(Z_i,\sigma(U_i))_{i=1}^n$ has law $\overline Q_n$ and agrees with the $P_N^{\otimes n}$ sample on the first branch.

Two identifiers agree with probability $1/N$. Two slots agree with probability $\sum_{a:p_a>0}p_a^2/k_a\le1/b_N$. Accounting for both kinds of repeats gives
\[
 \TV(\overline Q_n,P_N^{\otimes n})
 \le \binom n2\left(\frac1N+\frac1{b_N}\right)
 \le \frac{n(n-1)}{N-H+\ell-1}=:\Delta_n .
\]
Use the same independent procedure seed on both samples. Validity under each $Q_\sigma$ bounds the probability of $L_n>V^{(\ell)}(P)+\xi$ under the mixture by $\delta$. Transfer to $P_N^{\otimes n}$ and let $\xi\downarrow0$ to prove \eqref{eq:finiteID}. Thus for $0<\beta<1-\delta$, exceeding $V^{(\ell)}(P)$ with probability at least $1-\beta$ requires $n(n-1)\ge (1-\beta-\delta)(N-H+\ell-1)$. For fixed $H,\beta,\delta$ this requires $\Omega(\sqrt N)$ observations.

\emph{Known uniform frequencies.}
In general the slot probabilities can differ. If an optimal plan has all $Np_a$ integral, take $k_a=Np_a$ instead. Then every $Q_\sigma$ has a uniform identifier marginal and the error term is at most $n(n-1)/N$. Only independence from the original trajectory can fail. For the example in \cref{exp:timestamp}, the plan with foresight from stage zero answers at stages $0,1,2$ with probabilities $0.890,0.078,0.032$. With $N=10^{18}$ the counts are integers, and $n=20{,}000{,}000$ gives $n(n-1)/N<0.0004$. Thus even validity restricted to laws with uniform identifiers suffices for the numerical bound in \cref{sec:barrier}. A guarantee premised on independence need not hold under these alternatives.

\emph{A policy selected from the sample.}
The same comparison yields a bound for any distribution-free $\delta$-valid gap certificate. For any integer $k\ge1$ and $0<\eta<1$, put $u=B\sqrt{\log(2/\eta)/(2k)}$. Then
\[
 \Pr_{P_N}\!\left(\text{return and }\Gamma_n<
 J(\hat\pi;P_N)-V^{(\ell)}(P)-2u\right)
 \le \delta+\eta+\Delta_{n+k}.
\]
Assume the right side is below one. For the proof alone, replay the returned policy with fresh private randomness on $k$ independent additional trajectories. Let $\widehat J_k$ be its average cost. Use $\widehat J_k-u-\Gamma_n$ on return and zero on refusal. This is a $(\delta+\eta/2)$-valid lower bound on the optimum by validity of the certificate and Hoeffding conditional on the original data and procedure seed. Apply \eqref{eq:finiteID} to this bound with $n+k$ observations. On return, $\widehat J_k\ge J(\hat\pi;P_N)-u$ except with probability at most $\eta/2$ by the other tail. A union bound proves the claim. The original procedure uses only $n$ trajectories. \qed

\subsection{Duality without a feasibility margin}\label{app:clduality}

The empirical tree argument needs duality even when no plan satisfies both constraints strictly. We prove it first, then use it to compute the clairvoyant benchmark in \cref{exp:timestamp}. A terminal decision $a\in\cA=\{0,\ldots,H\}\times\{\dg,\df\}$ fixes the stopping stage and action. Write
\[
 \ell_\theta(a,z)=(K-\lambda(\alpha D-W)-\mu(D-\gamma))(a,z),
 \qquad \theta=(\lambda,\mu)\ge0 .
\]

\begin{lemma}[Duality at the boundary]\label{lem:strongdual}
For $r\in\{\mathrm{cl},\mathrm{pc}\}$, let $g_r(\theta;P)$ be the infimum of $\cL(q;\theta)$ over all plans $q$ of type $r$, including unsafe ones. The identity $V_r(P)=\sup_{\theta\in\R_+^2}g_r(\theta;P)$ requires no feasibility margin and allows both sides to be infinite.
\end{lemma}

\begin{proof}
Every safe plan $q$ of type $r$ satisfies $J\ge\cL(q;\theta)\ge g_r(\theta;P)$. To prove the reverse inequality, we separate any cost below the optimum from the achievable triples. We first establish closedness.

\emph{Representing plans.}
Let $q_a(Z)$ be the probability of terminal decision $a$ given the trajectory, averaging over private randomness. A clairvoyant plan may use any measurable probabilities $q_a\ge0$ with $\sum_a q_a=1$. For partially clairvoyant plans, $q_a$ must also be almost surely constant on $\{S_t=s\}$ for every atom $s$ at stage $t$ and every decision $a$ that stops at $t$.

These restrictions also suffice. Choose versions of the probabilities that are constant on each of the corresponding events $\{S_t=s\}$, of which there are at most countably many. Draw one uniform random variable and assign intervals of lengths $q_a$ to the terminal decisions in stage order, with a fixed order within each stage. Stop when the variable falls in an interval for the current stage. Every prefix of an atom is an atom, so at an atom the history determines the cumulative sums through the current stage. The resulting plan is partially clairvoyant.

\emph{Compactness.}
For either type of plan, the set $\mathcal Q$ of admissible probability vectors is convex and weak-$*$ closed in $L^\infty(P)^{\cA}$. The simplex restrictions are weak-$*$ closed, and each constancy restriction is equivalent to $\int q_a v\,dP=0$ for all $v\in L^1(P)$ supported on $\{S_t=s\}$ with integral $0$. Boundedness now gives weak-$*$ compactness. The map
\[
q\longmapsto(J,G_1,G_2)=\E\sum_aq_a(Z)\big(K,\alpha D-W,D-\gamma\big)(a,Z)
\]
is weak-$*$ continuous because the outcomes are bounded. Its image $\mathcal C$ is compact and convex. Allowing cost to rise and slacks to fall gives the closed convex set $\mathcal K=\mathcal C+(\R_+\times\R_-^2)$, where $\R_-=(-\infty,0]$.

\emph{Separation.}
Fix $u<V_r(P)$. Since $(u,0,0)\notin\mathcal K$, strict separation gives $d\cdot(u,0,0)<b\le d\cdot k$ for all $k\in\mathcal K$. The unbounded directions of $\mathcal K$ force $d=(\nu_0,-\nu_1,-\nu_2)$ with $\nu_i\ge0$. If $\nu_0>0$, division gives $g_r((\nu_1,\nu_2)/\nu_0;P)\ge b/\nu_0>u$. If $\nu_0=0$, then $\nu_1G_1+\nu_2G_2\le-b<0$ for every plan of type $r$. No plan is feasible, and nonnegative costs give $g_r(t\nu_1,t\nu_2;P)\ge tb\to\infty$. Thus $\sup_\theta g_r(\theta;P)\ge u$. Letting $u$ increase to $V_r(P)$ proves the reverse inequality.
\end{proof}

If a plan has both slacks at least $s>0$, then $g_r(\theta;P)\le B-s(\lambda+\mu)$ and $g_r(0;P)\ge0$. Bounded slacks make $g_r$ continuous, so a maximizing pair exists with $\lambda+\mu\le B/s$.

\subsection{Why the empirical tree attains the ceiling in Theorem~\ref{thm:atoms}}\label{app:atoms}

When a history identifies a row, a policy can look ahead on the sample \citep[see][Section~2]{shapiro2003inference}. See also \citet{pflug2016tree} and \citet{backhoff2022adapted}. For validity, the tree in \cref{def:tree} need only reproduce one fixed, nearly optimal partially clairvoyant plan. For accuracy, we bound the advantage from seeing an atom only once, first on a finite set of atoms and then on growing sets.

\paragraph{Sharing actions at a node.}
Under the empirical distribution $\hat P_n$, each distinct observed history is an atom. All trajectories passing through the same history must share their action probabilities there. Give each such history a node $x$. Write $y_x$ for the probability of reaching $x$, and $d_x,r_x\ge0$ for the probabilities of reaching $x$ and then answering or deferring, respectively. We need $d_x+r_x\le y_x$, with $d_x+r_x=y_x$ at stage $H$. Write $\hat P_n(x)$ for the fraction of calibration trajectories containing history $x$. At stage zero set $y_x=\hat P_n(x)$. Because the stopping decision at $x$ cannot depend on the next observation, a child $x'$ receives mass
\[
y_{x'}=\frac{\hat P_n(x')}{\hat P_n(x)}(y_x-d_x-r_x).
\]
Conversely, dividing $d_x$ and $r_x$ by $y_x$ whenever $y_x>0$ recovers the answer and deferral probabilities at each reached node. The private randomization is independent of the case. Thus, conditional on a recorded prefix $x$, the choice to reach that node and answer does not change the empirical distribution of the label. Let $\widehat\rho(x)$ denote the fraction of trajectories through $x$ on which the current proposal is wrong. With $\kappa(x)$ the cumulative cost at $x$, the empirical objective and constraints are linear in the flows,
\[
 \hat J=\sum_x\big[(d_x+r_x)\kappa(x)+r_x\cdef\big],\qquad
 \hat G_1=\sum_x d_x(\alpha-\widehat\rho(x)),\qquad
 \hat G_2=\sum_x d_x-\gamma.
\]
Each trajectory contributes at the node where it stops. The cumulative cost there already includes all earlier calls. The relaxed empirical linear program therefore uses at most $3n(H+1)$ variables. Its minimum empirical cost $v_n$ gives $\Ltr=[v_n-Be_n]_+$, with $v_n=+\infty$ if the program is infeasible. Once a node is visited by just one trajectory, every descendant lies on that same trajectory. At such a node the tree can effectively choose a stopping stage with knowledge of the full trajectory.

\paragraph{Proof of \cref{thm:atoms}(a).}
If $\Vpc(P)$ is infinite the result is immediate. Otherwise choose a safe partially clairvoyant plan $q^\circ$ of cost at most $\Vpc(P)+\varepsilon$. Steps 1 and 2 of \cref{app:laws} reproduce it on the sample almost surely. Although the reproducing policy depends on the sample, its empirical cost and slacks are averages of the three fixed functions $u$ for $q^\circ$. Their range lengths are at most $B,1,1$. Three one-sided Hoeffding bounds give, with probability at least $1-\delta$, empirical slacks at least $-e_n$ and empirical cost at most $J(q^\circ;P)+Be_n$. The tree thus gives $\Ltr\le J(q^\circ;P)$. Let $\varepsilon\downarrow0$ to obtain $\Pr(\Ltr>\Vpc(P))\le\delta$, which implies (a). \qed

\paragraph{A comparison on a finite set of atoms.}
For accuracy, we must control a tree chosen from the data. Fix prices in advance, and require a common action only at finitely many atomic histories. On leaving this set, allow the plan to see the future.

\begin{proposition}[A bound using a finite set of atoms]\label{prop:atomsF}
Fix $\theta=(\lambda,\mu)\ge0$, $\beta\in(0,1)$ and a finite set $\mathcal T$ of atoms of $P$ containing every prefix of its members. Let $p_\mathcal T$ be the probability of visiting any atom outside $\mathcal T$. With probability at least $1-\beta$,
\[
 \Ltr\ge g_{\mathrm{pc}}(\theta;P)-(B+\lambda+\mu)
 \left(e_n+p_\mathcal T+\sqrt{\frac{|\mathcal T|\log 3+\log(1/\beta)}{2n}}\right).
\]
\end{proposition}
\begin{proof}
Each selection $\sigma$ assigns one legal action to every history in $\mathcal T$. Follow these actions until stopping or leaving $\mathcal T$. Upon exit at stage $t$, minimize $\ell_\theta(a,z)$ over terminal decisions at stages $t,\ldots,H$. Write $f_\sigma(z)$ for the resulting adjusted cost, including $\mu\gamma$. Every such cost lies in
$[-\alpha\lambda-(1-\gamma)\mu,B+(1-\alpha)\lambda+\gamma\mu]$, an interval of length $R=B+\lambda+\mu$.

To implement the selection as a partially clairvoyant plan, defer at exit if the exit history is an atom. Otherwise foresight is already permitted. This change costs at most $Rp_\mathcal T$ in expectation, so $\E_P f_\sigma\ge g_{\mathrm{pc}}(\theta;P)-Rp_\mathcal T$. Conversely, fixing any empirical policy's independent seed gives a selection on $\mathcal T$ (fill in unused actions arbitrarily). Its exit minimum can only improve on the policy's remaining decisions. Thus the policy's empirical adjusted cost, averaged over its seed, is at least $\min_\sigma\hat P_n f_\sigma$, where $\hat P_n f$ denotes the sample mean. For a feasible empirical policy this cost is at most $\hat J+(\lambda+\mu)e_n$, giving
\[
 \Ltr\ge \min_\sigma\hat P_n f_\sigma-R e_n .
\]
The inequality also holds if the program is infeasible. A one-sided Hoeffding bound and a union bound over at most $3^{|\mathcal T|}$ fixed selections prove the result.
\end{proof}

\paragraph{Proof of \cref{thm:atoms}(b).}
Set $\mathcal T=\cR_P$, so $p_\mathcal T=0$. The margin and \cref{lem:strongdual} give fixed maximizing prices with $\lambda+\mu\le B/s$. Substitution in \cref{prop:atomsF} proves (b). \qed

\paragraph{Proof of \cref{thm:atoms}(c).}
\hypertarget{tree-levels}{}Compute $\Ltr$ from the first $n$ trajectories in a sequence of independent draws from $P$. In $e_n$, replace $\delta$ by $\delta_n=\delta\nu_n/2$, where $\nu_n=n^{-2}/\sum_{j\ge1}j^{-2}$. Then $\sum_{n\ge1}\delta_n=\delta/2$ and $e_n=\sqrt{\log(6/(\delta\nu_n))/(2n)}\to0$. The proof of (a) gives $\Pr(\Ltr>\Vpc(P))\le\delta_n$. By Borel--Cantelli, $\Ltr\le\Vpc(P)$ eventually almost surely.

For the reverse inequality in the limit, fix $v<\Vpc(P)$. By \cref{lem:strongdual}, choose finite prices $\theta=(\lambda,\mu)$ with $g_{\mathrm{pc}}(\theta;P)>v$. Enumerate the atoms, adding their prefixes as we go, to obtain increasing finite sets $\mathcal T_k$ with union $\cR_P$. Each trajectory visits only finitely many atoms, so $p_{\mathcal T_k}\downarrow0$. Fix $k$ with $g_{\mathrm{pc}}(\theta;P)-(B+\lambda+\mu)p_{\mathcal T_k}>v$.

Apply \cref{prop:atomsF} with $\mathcal T_k$ and $\beta_n=\delta_n$. Since $\log(1/\delta_n)=2\log n+O(1)$, the lower bound tends to $g_{\mathrm{pc}}(\theta;P)-(B+\lambda+\mu)p_{\mathcal T_k}$. The failure probabilities are summable, so Borel--Cantelli gives $\Ltr>v$ eventually almost surely. Taking a countable sequence $v\uparrow\Vpc(P)$ proves almost sure convergence, including when $\Vpc(P)=+\infty$.

Finally, a union bound gives $\Pr(\Ltr\le\Vpc(P)\text{ for all }n)\ge1-\delta/2$. Thus we may stop sampling the first time the lower bound reaches a target. \qed


\section{Certificates from constraint prices and finite summaries}\label{app:summary}

A finite sufficient summary lets a mixture of rules reproduce the expected cost and both slacks of any policy. For the certificate in \cref{thm:upper} we can ask for less. At each pair of constraint prices it suffices to approximate the infimum of the adjusted cost. We use the same representation to study information loss in \cref{app:loss} and continuous scores in \cref{app:continuous}.

\Cref{ass:S} specifies three conditional quantities. It leaves the joint distribution of the error indicator, the next summary and the next cost increment otherwise unrestricted. For example, the variance of the next cost increment may depend on the full history.

\subsection{Why mixtures of rules suffice (proof of Lemma~\ref{lem:reduction})}\label{app:reduction}
A policy's earlier decisions determine which cases reach a given cell. Matching action frequencies among cases reaching each cell preserves expected costs, errors and transition probabilities.

For a policy $\pi$, write $x_t(y,a)$ for the \emph{occupancy}, the probability that the policy is still running at stage $t$, sees $\chi_t=y$ and takes action $a$. Thus $d_t(y)=\sum_ax_t(y,a)$ is the mass reaching this cell. Define a randomized summary policy $\pi_b$ that chooses $a$ at $(t,y)$ with probability $b_t(a\mid y)=x_t(y,a)/d_t(y)$. Fix any action in a cell with $d_t(y)=0$.

The private randomness of $\pi$ is independent of the full trajectory. Conditional on $S_t$ and the randomness used so far, the next summary therefore has distribution $p_t(\cdot\mid\chi_t)$ by \cref{ass:S}. In particular, $d_0(y)=P(\chi_0=y)$ and
\[
 d_{t+1}(y')=\sum_yx_t(y,\ct)\,p_t(y'\mid y).
\]
The policies start with the same cell masses. At any stage where their masses agree, the definition of $\pi_b$ gives the same action probabilities after averaging within each reached cell. The recursion then gives identical masses at the next stage. By induction, $\pi_b$ and $\pi$ have the same occupancies $x_t$.

These occupancies determine performance. Coverage equals $\sum_{t,y}x_t(y,\dg)$. The event of answering at stage $t$ depends only on $S_t$ and the policy's private randomness. By the error condition in \cref{ass:S}, the probability of an incorrect autonomous answer is therefore $\sum_{t,y}x_t(y,\dg)\rho_t(y)$. The cost condition applies in the same way to each decision to continue. Since $\kappa_0=0$, expected cost is
\[
 \sum_{t<H}\sum_yx_t(y,\ct)\bar c_t(y)+\cdef\sum_{t,y}x_t(y,\df).
\]
Thus all three quantities agree.

Let $\cF$ contain all deterministic summary rules. Before each case, draw $f(t,y)$ independently from $b_t(\cdot\mid y)$ for each cell. These draws specify one $f\in\cF$ for the case. The resulting mixture $w$ reproduces $\pi_b$ since each cell is visited at most once. The feasible mixtures form a closed subset of a finite simplex, so the minimum is attained whenever this set is nonempty. \qed

\subsection{How constraint prices give a lower bound on the optimal cost (proof of Theorem~\ref{thm:upper})}\label{app:priceproof}

The price condition \eqref{eq:priced} controls three quantities at once. We first recover this simultaneous comparison from the inequalities at individual prices.

\paragraph{From adjusted costs to operating cost and safety.}
Write $x(\pi)=(J(\pi),G_1(\pi),G_2(\pi))$. Let $C_P$ be the closed convex hull of the triples $x(f)$ for $f\in\cF$. The cone $\cD=\R_+\times\R_-^2$ allows cost to rise and slacks to fall. Condition \eqref{eq:priced} is equivalent to
\[
 x(\pi)+(a,-b,0)\in C_P+\cD\quad\text{for every full-history policy }\pi.
\]
Equivalently, for every full-history policy $\pi$, mixtures over $\cF$ can attain, in the limit, cost at most $J(\pi)+a$ and slacks at least $G_1(\pi)-b$ and $G_2(\pi)$. This uses the geometry of convex coverage sets \citep[Definition~6]{roijers2013survey}. For finite sets of objective vectors, \citet[Proposition~2.9]{helfrich2023convex} give a multiplicative comparison. Here the allowances are additive and we take the closed convex hull.

In fact, for any compact convex $C\subset\R^3$, membership of $y$ in $C+\cD$ is equivalent to
\[
 \min_{x\in C} u^\top x\le u^\top y\qquad
 \text{for every }u=(1,-\lambda,-\mu),\quad\lambda,\mu\ge0 .
\]
Necessity follows from $u^\top d\ge0$ for every $d\in\cD$. For sufficiency, extend the inequality to all $u\in\cD$ by scaling and, when the first coordinate is zero, taking limits using compactness of $C$. If $y\notin C+\cD$, strict separation gives $u^\top y<\inf_{z\in C+\cD}u^\top z$. Finiteness of this infimum forces $u\in\cD$, a contradiction. Apply the criterion to $C_P$, compact by boundedness, and take the infimum over full-history policies for the converse.

\paragraph{Measurability and optimization.}
Let $\cF$ be nonempty. For each rule $f\in\cF$, assume a sequence from a fixed countable subclass converges pointwise to the terminal stage and action of $f$. Since the set of terminal decisions is finite, each sequence eventually agrees with the rule on any finite calibration sample. Bounded convergence gives convergence of its population coordinates. We can therefore take suprema of deviations over the countable subclass. On a sample, choose the first representative of each attained vector of terminal decisions in an enumeration of the subclass. These choices are measurable by countable comparisons. The programs on the representatives are finite, and one can select a minimizing vertex by a fixed tie convention. This reduction proves existence. To report a valid lower bound on the optimal cost, we need a global minimum of the competitor program or a certified lower bound on that minimum. The value at a locally optimized rule may be too high.

\paragraph{(a) A lower bound on the optimum and an upper bound on the returned policy cost.}
\hypertarget{finite-radius}{}For $M=\abs{\cF}<\infty$, the replay variables $K$, $\alpha D-W$ and $D-\gamma$ have range lengths at most $B,1,1$. Hoeffding's inequality and a union bound over $6M$ tails give $\Pr(\cE^c)\le6M\exp(-2ne^2)$ for the event $\cE$ in \cref{thm:upper}. Thus $e=e_n=\sqrt{\log(6M/\delta)/(2n)}$ suffices. If $B=0$ the cost deviation is zero. For any class, linearity extends the bounds on $\cE$ to every mixture. Thus every $w\in\mathcal W_+$ is safe and $J(w_+)\le U_n$ on return. If no mixture is safe, the procedure declines.

Fix a full-history policy $\pi$, possibly unsafe. Write $\hat C$ for the convex hull of the empirical triples of the rules in $\cF$. In the next display $u=(1,-\lambda,-\mu)$ weights the three coordinates of a triple. On $\cE$, under \eqref{eq:priced}, we have
\[
\begin{aligned}
 \min_{x\in\hat C}u^\top x
 &\le g_{\cF}(\lambda,\mu)+Be+(\lambda+\mu)e\\
 &\le u^\top\big[x(\pi)+(Be+a,-e-b,-e)\big].
\end{aligned}
\]
Separation gives a mixture of rules in $\cF$ with empirical cost at most $J(\pi)+Be+a$ and empirical slacks at least $G_1(\pi)-e-b$ and $G_2(\pi)-e$. If $\pi$ is safe this mixture qualifies for $\mathcal W_-$. Taking infima over safe $\pi$ and clipping at zero gives $L_n\le V(P)$, without assuming a minimizing policy exists. When $V(P)=+\infty$ this is automatic. For a benchmark restricted to safe mixtures of the same rules, the first inequality alone suffices with $a=b=0$.

\paragraph{(b) How the feasibility margin controls the reported gap bound.}
A policy with feasibility margin $s$ yields an empirical mixture $v$ with $\hat G_1(v)\ge s-e-b$ and $\hat G_2(v)\ge s-e$. In particular, both programs are feasible when $2e+b\le s$. Put $\tau=(2e+b)/s$. The mixture $(1-\tau)w_-+\tau v$ has empirical slacks at least $\tau s-e-b=e$ and $\tau s-e\ge e$. Its empirical cost exceeds that of $w_-$ by at most $\tau B$. Optimality of $w_+$ therefore gives $U_n-L_n\le 2Be+a+\tau B$. The two endpoint bounds in (a) prove the gap claim. \qed

\paragraph{Number of rules in an optimal mixture.}
The feasible set is a closed subset of the finite simplex of sample representatives. A linear objective attains its minimum at a vertex. There is one normalization equality and at most two active inequalities besides nonnegativity. With more than three positive weights we could perturb them in both directions while preserving all active constraints, contradicting extremality \citep[cf.][Proposition~1]{wu2026safe}. \qed

\subsection{Choosing a confidence radius for each policy and statistic}\label{app:widths}
Suppose two rules differ only at cells that neither can reach. Counting both in the union bound makes the intervals unnecessarily wide. It can also be inefficient to give a policy already in use the same small share of the failure probability as every alternative, or to use a range bound for an outcome with little variability. We can address all three issues without changing the linear programs' structure.

Let $\cF$ contain all summary rules or one representative per group of rules that act identically on every full trajectory. Let $\cI$ index these rules and any finitely many additional policies fixed before calibration. For each $i$, write $(J_i,G_{1,i},G_{2,i})$ for its population values and $(\hat J_i,\hat G_{1,i},\hat G_{2,i})$ for the corresponding sample averages. The confidence radii below bound the estimation errors of individual statistics. We call $e=(e_{J,i},e_{1,i},e_{2,i})_{i\in\cI}$ \emph{simultaneous confidence radii} at failure level $\delta$ if, with probability at least $1-\delta$, $\abs{\hat J_i-J_i}\le e_{J,i}$ and $\abs{\hat G_{k,i}-G_{k,i}}\le e_{k,i}$ simultaneously for all $i\in\cI$ and $k=1,2$.

For a mixture $w$ on $\cI$, set $e_\cdot(w)=\sum_iw_ie_{\cdot,i}$ and
\[
 \mathcal W^e_-=\{w:\hat G_k(w)\ge-e_k(w),\ k=1,2\},\qquad
 \mathcal W^e_+=\{w:\hat G_k(w)\ge e_k(w),\ k=1,2\}.
\]
The competitor program uses only mixtures of rules in $\cF$ to bound the optimal cost from below. Set $L^e_n=\max\{0,\min[\hat J(w)-e_J(w)]\}$, minimizing over these mixtures in $\mathcal W^e_-$ and taking zero if there are none. The deployment program can also use the additional candidate policies. If $\mathcal W^e_+\ne\emptyset$, return a minimizer $w^e_+$ of either $\hat J$ or $\hat J+e_J$ over $\mathcal W^e_+$ and set $U^e_n=\min\{B,\hat J(w^e_+)+e_J(w^e_+)\}$. Otherwise return nothing.

\begin{proposition}[Policy-specific confidence radii]\label{prop:widths}
\begin{enumerate}[label=(\alph*),leftmargin=*,itemsep=1pt,topsep=2pt]
\item Suppose $e$ gives simultaneous confidence radii at failure level $\delta$ for $\cI$ as above. On the simultaneous event, any returned $w^e_+$ is safe and satisfies $J(w^e_+)\le U^e_n$. If no mixture on $\cI$ is safe, the procedure returns no policy. Under \cref{ass:S}, $L^e_n\le V(P)\le J(w^e_+)$ whenever a policy is returned, and the lower bound remains valid even without a return. Each feasible program admits an optimal solution supported on at most three policies. Put $\bar e=\max_i\max\{e_{J,i}/B,e_{1,i},e_{2,i}\}$. If a mixture of rules has feasibility margin $s>0$ and $2\bar e\le s$, a policy is returned on this event and $U_n^e-L_n^e\le2B(1+1/s)\bar e$. If $B=0$, take the cost radius and its normalized value to be zero.
\item Before calibration allocate $\delta_i\ge0$ and fix the type of bound for each coordinate so that $\sum_{i\in\cI}\delta_i\le\delta$. Take $e_{J,i}=B\sqrt{\log(6/\delta_i)/(2n)}$ and $e_{k,i}=\sqrt{\log(6/\delta_i)/(2n)}$. These Hoeffding radii hold simultaneously at failure level $\delta$. For $n\ge2$, one may instead use the empirical Bernstein radius
\[
 \sqrt{2\hat\sigma^2_i\log(12/\delta_i)/n}+7\Rrng\log(12/\delta_i)/(3(n-1))
\]
on any coordinates specified in advance. Here $\Rrng$ is a known bound on the range length for that rule and statistic (at most $B$, $1$ or $1$), usable also in the Hoeffding formula in place of the common range and $\hat\sigma^2_i$ is the unbiased sample variance. Use the full range as a deterministic radius when $\delta_i=0$, and zero for an outcome with known constant value.
\end{enumerate}
\end{proposition}

\begin{proof}
We first verify the simultaneous event in (b), then show why it suffices for (a).

For each $i$ with positive allocation, each of the six one-sided deviations has probability at most $\delta_i/6$ of exceeding its radius. This follows from Hoeffding's inequality or, after rescaling to $[0,1]$, the empirical Bernstein inequality of \citet[Theorem~4]{maurer2009empirical} at level $\delta_i/6$. Candidates fixed in advance yield independent bounded observations across trajectories, whether we average over their private randomness or randomize independently on each trajectory. A union bound over the six deviations and $\cI$ gives total failure probability at most $\sum_i\delta_i\le\delta$. Rules agreeing at every cell they can reach produce identical outcomes on every trajectory and can be counted once.

On the simultaneous event, linearity and the triangle inequality give $\abs{\hat G_k(w)-G_k(w)}\le e_k(w)$ and $\abs{\hat J(w)-J(w)}\le e_J(w)$ for every $w$. In particular, every mixture in $\mathcal W^e_+$ is safe with cost at most $\hat J(w)+e_J(w)$. Every safe mixture of rules lies in $\mathcal W^e_-$ and its adjusted empirical cost is at most its true cost. Under \cref{ass:S}, \cref{lem:reduction} equates the optimum over these mixtures to $V(P)$. Even without this assumption the lower endpoint bounds the optimum over safe mixtures of these rules, the benchmark for \cref{sec:llm}. Both programs still have only two inequalities in addition to the simplex constraints.

To bound $U_n^e-L_n^e$, combine the minimizer of the competitor program with the strictly feasible mixture of rules, using weight $2\bar e/s$ on the latter. The empirical slacks are at least $-\bar e$ for the minimizer and $s-\bar e$ for the strictly feasible mixture. The combination therefore meets both deployment constraints even at the largest confidence radius $\bar e$. The returned upper endpoint before clipping is at most the comparison mixture's empirical cost plus $B\bar e$ for either objective. Subtracting the lower endpoint therefore gives $U_n^e-L_n^e\le2B(1+1/s)\bar e$.

\end{proof}

\paragraph{Counting policies in a cascade.}
On OVERRULING, each cell is a node in the tree of summary histories. Let $N_x$ count the distinct ways to act starting at node $x$. At stage $H$, $N_x=2$. Earlier, we can stop in two ways or continue and choose independently at each child. Thus $N_x=2+\prod_{y\text{ child of }x}N_y$. Multiplying over the stage-zero nodes gives $M'=38^2=1{,}444$ representative rules in \cref{exp:fixed}, compared with $M=3^6\cdot2^8=186{,}624$ rules before grouping.

\section{How many trajectories does each task require?}\label{app:rates}

We first bound the sample size needed to learn a safe policy with a small gap. The same construction cannot by itself prove that the optimal cost is difficult to estimate, since changing which action is best need not change its value. We therefore give separate lower bounds for estimating the value. \Cref{app:taskrates} proves the matching sample sizes in \cref{tab:results}.

\subsection{Learning a safe policy and certifying its gap}\label{app:lower}

The sample size in the last row of \cref{tab:results} is necessary even if the learner need not report a gap. In the construction below, tests are free and deferral costs $B$. We group cells into pairs of equal mass. Both error rates in a pair exceed $\alpha$ by an amount proportional to $s$. An error-free group supplies just enough risk slack to answer in the safer cell of each pair. Swapping the two error rates reverses the optimal decisions but leaves the optimal cost unchanged.

With few observations per cell, a learner cannot reliably identify the safer member. For some law, Assouad's lemma \citep{assouad1983} forces mistakes on a constant fraction of pairs with constant probability. Favoring the riskier member consumes more slack for the same coverage. Recovering $\Delta$ units of slack by deferring in these cells costs on the order of $B\Delta/s$ (\cref{lem:regret}).

The construction uses $d_t=\lfloor(m_t-3)/2\rfloor$ pairs at stage $t$. Let $d=\sum_{t=0}^H d_t$ and $s_0=\min\{\alpha/2,(1-\alpha)(1-\gamma)/16\}$. Set
\[
 q_p=(1-\gamma)/2,\quad \beta=2s/q_p,\quad
 \kappa=\min\{\alpha(1-\alpha),3(1-\alpha)/16\},\quad
 c_{\alpha,\gamma}=q_p^{3/2}\sqrt{\kappa}/256 .
\]
We prove \cref{thm:lower} with this constant, and then \cref{cor:minimax}.

Write $\KL(P\|Q)$ for Kullback--Leibler divergence, $\kl(a\,\|\,b)$ for its specialization to Bernoulli distributions with success probabilities $a,b$, and $\TV(P,Q)$ for total variation distance. We use three elementary inequalities.

\begin{enumerate}[label=(F\arabic*),leftmargin=*,itemsep=1pt,topsep=3pt]
\item For Bernoulli distributions, $\kl(a\,\|\,b)\le(a-b)^2/(b(1-b))$.
\item Data processing gives $\KL(P\|Q)\ge\kl(P(A)\,\|\,Q(A))$ for every event $A$. When $q\le p$, $\kl(p\,\|\,q)$ is nondecreasing in $p$ and nonincreasing in $q$.
\item Pinsker's inequality gives $\TV(P,Q)\le\sqrt{\KL(P\|Q)/2}$.
\end{enumerate}
If the procedure uses a random seed, include that seed in the observation. Its common independent distribution leaves the divergences unchanged.

\paragraph{A family of paired cells.}
Reserve $d_t$ pairs of summary values at each stage $t$. For $d'\in\{1,\dots,d\}$ choose $d'$ of these pairs, leaving the others at probability zero. Write $t(j)$ for the stage assigned to pair $j$. This keeps the backbone, maps and costs fixed as the number of pairs varies. Choose $\epsilon\in(0,\beta]$ and define the cell masses by
\[
q=\frac{q_p}{2d'},\qquad q_{\mathsf a}=\frac s\alpha,\qquad q_{\mathsf c}=1-q_p-q_{\mathsf a}.
\]
\emph{Paths.} Draw one active cell per trajectory. The anchor $\mathsf a$ and coverage cell $\mathsf c$ at stage zero have masses $q_{\mathsf a}$ and $q_{\mathsf c}$. Each cell $(j,\pm)$ of a selected pair has mass $q$ and belongs to stage $t(j)$. The path records $\star$ before the active cell, its identity at that stage, and $\dagger$ thereafter. Stage zero needs the two special cells and at most one passage value $\star$. Later stages need at most $\star$ and the absorbing value $\dagger$ in addition to the pairs. Thus $3+2d_t\le m_t$ values suffice.

Whenever $\star$ is reachable at $t<H$, the entire history there consists of $\star$ values, so the next summary law depends only on the stage and current summary. Specifically, each cell of a pair active at $t+1$ has conditional probability $1/(2\#\{j:t(j)>t\})$, with any remaining mass on $\star$. After any other value the next summary, if any, is $\dagger$.

\emph{Labels and costs.} Take $X_0=\chi_0$ and $O_t=\chi_t$, and use the last observation as the summary. The prediction space is $\{1,2,3\}$, whereas $Y\in\{1,2\}$. The backbone always errs at the passage and absorbing values, where it outputs $\hat Y_t=3$. Everywhere else it outputs $\hat Y_t=1$. Conditional on the path, the probability of $Y=2$ is $\rho(y)$, where $y$ is the active cell and
\[
\rho(\mathsf a)=0,\qquad\rho(\mathsf c)=\alpha,\qquad\rho(j,\pm)=\alpha+\beta+\epsilon(1\pm\sigma_j),
\]
for $\sigma\in\{-1,+1\}^{d'}$. In pair $j$, the high cell $(j,\sigma_j)$ has risk $\alpha+\beta+2\epsilon$ and the low cell has risk $\alpha+\beta$. Tests are free and deferral costs $B$. Write $P_\sigma$ for this law.

\emph{Feasibility and sufficiency.} The risk is one at $\star,\dagger$ and $\rho(\chi_t)$ elsewhere. Together with the transitions above and zero test costs this proves \cref{ass:S}. Answering at $\mathsf a,\mathsf c$ and deferring otherwise at stage zero gives $G_1=\alpha q_{\mathsf a}=s$ and $G_2=1-q_p-\gamma\ge s$. Only $\mathsf a$ supplies positive risk slack, so no policy has $G_1>s$.

Since $s\le s_0$, we have $q_{\mathsf a}\le1/2$, $q_{\mathsf c}\ge\gamma/2$ and $\beta\le(1-\alpha)/4$. Thus $\beta+\epsilon\le(1-\alpha)/2$, and every paired risk $x$ lies in $[\alpha,(3+\alpha)/4]$, where $x(1-x)\ge\kappa$.

\paragraph{How a decision error increases the cost of a safe policy.}
A policy may stop before reaching the active cell. We count this as a missed opportunity to answer there. The next lemma relates these missed opportunities to the actual gap.

\begin{lemma}[Optimal cost and actual gap]\label{lem:regret}
Set $\lambda=B/(\beta+\epsilon)$. For a fixed policy $\pi$, let $w_{j,\pm}$ be the probability of answering at stage $t(j)$ conditional on the active cell being $(j,\pm)$. Denote the two probabilities in pair $j$ by $w^{\mathrm{high}}_j$ and $w^{\mathrm{low}}_j$ according to their error probabilities under $\sigma$. For every $\sigma$ the following hold.
\begin{enumerate}[label=(\roman*),leftmargin=*,itemsep=1pt,topsep=2pt]
\item $V(P_\sigma)=Bq_p/2$.
\item $J(\pi;P_\sigma)$ and the probabilities $w_{j,\pm}$ do not depend on $\sigma$.
\item Every policy $\pi$ that is safe under $P_\sigma$ satisfies
$J(\pi;P_\sigma)-V(P_\sigma)\ge q\lambda\epsilon\sum_{j=1}^{d'}\big(1-w^{\mathrm{low}}_j+w^{\mathrm{high}}_j\big)$.
\end{enumerate}
\end{lemma}

\begin{proof}
Changing $\sigma$ changes only the conditional law of the hidden label. The observed histories and costs have the same law, proving (ii). We choose an error price so that answering saves as much in the low cell as it costs in the high cell.

Use constraint prices $(\lambda,0)$, so $\cL(\pi)=J-\lambda G_1=\E[K-\lambda(\alpha D-W)]$. Conditional on active cell $y$, let $\tilde w_y$ be the probability that $\pi$ answers at $y$. If it does, its expected contribution to $K-\lambda(\alpha D-W)$ is $\lambda(\rho(y)-\alpha)$. All other decisions contribute at least $B$ to the adjusted cost. Deferral contributes $B$, while answering at $\star$ or $\dagger$ incurs $\lambda(1-\alpha)\ge B$ since $1-\alpha\ge\beta+\epsilon$.

The chosen error price gives $\lambda\beta=B-\lambda\epsilon$ and $\lambda(\beta+2\epsilon)=B+\lambda\epsilon$. Thus the expected contribution conditional on the active cell is at least $B-\lambda\epsilon\tilde w_y$ in a low cell and $B+\lambda\epsilon\tilde w_y$ in a high cell. It is at least $-\lambda\alpha$ when $y=\mathsf a$, and at least $0$ when $y=\mathsf c$. Weighting by cell mass and using $2qd'=q_p$ and $\alpha q_{\mathsf a}=s$ yields
\[
\cL(\pi)\ \ge\ -\lambda s+Bq_p+q\lambda\epsilon\sum_j\big(w^{\mathrm{high}}_j-w^{\mathrm{low}}_j\big).
\]
The rule $f^\sigma$ continues at $\star$, answers at $\mathsf a$, $\mathsf c$ and every low cell, and defers elsewhere. It attains equality because $w^{\mathrm{low}}_j=1$ and $w^{\mathrm{high}}_j=0$. Its cost is $J(f^\sigma)=Bqd'=Bq_p/2$ and its slacks are $G_1(f^\sigma)=s-qd'\beta=0$ and $G_2(f^\sigma)=1-q_p/2-\gamma>0$. In particular, it is feasible with $\cL(f^\sigma)=J(f^\sigma)$. Any policy $\pi$ safe under $P_\sigma$ has $G_1(\pi)\ge0$. Consequently
\[
J(\pi)\ge\cL(\pi)\ge\cL(f^\sigma)+q\lambda\epsilon\sum_j\big(1+w^{\mathrm{high}}_j-w^{\mathrm{low}}_j\big)=J(f^\sigma)+q\lambda\epsilon\sum_j\big(1-w^{\mathrm{low}}_j+w^{\mathrm{high}}_j\big).
\]
Every summand on the right is nonnegative. This proves optimality, $V(P_\sigma)=J(f^\sigma)$, and gives (iii) by subtraction.
\end{proof}

\paragraph{High confidence requires distinguishing two distributions.}
One pair suffices for the confidence term. Take $d'=1$ at any stage $t$ with $d_t\ge1$ and set
$\epsilon=\epsilon_T=\sqrt{\kappa\log(1/\delta)/(16nq_p)}$. The sample size condition gives $\epsilon_T\le\beta$. Write $P_\pm$ for $P_\sigma$ with $\sigma=\pm1$. The only difference between these distributions is the conditional distribution of $Y$ in cells $(1,\pm)$. Since $q=q_p/2$, (F1) gives
\begin{align*}
n\,\KL(P_-\|P_+)&=nq\big[\kl(\alpha{+}\beta\,\|\,\alpha{+}\beta{+}2\epsilon)+\kl(\alpha{+}\beta{+}2\epsilon\,\|\,\alpha{+}\beta)\big]\\
&\le\frac{8nq\epsilon^2}{\kappa}=\frac{4nq_p\epsilon^2}{\kappa}=\frac14\log\frac1\delta .
\end{align*}
For $\sigma=\pm$, let $E_\sigma$ denote refusal or return of a policy safe under $P_\sigma$. For a certificate, let $E'_\sigma\subseteq E_\sigma$ also require a correct gap bound on return. Each applicable event has probability at least $1-\delta$ under its own law. We show that safety under $P_+$ or refusal must also occur often under $P_-$. If $\Pr_{P_-}(E_+^c)>1/2$, then $\Pr_{P_+}(E_+^c)\le\delta<1/2$ and (F2) would imply
\[
\tfrac14\log\tfrac1\delta\ \ge\ n\,\KL(P_-\|P_+)\ \ge\ \kl\big(\tfrac12\,\|\,\delta\big)=\tfrac12\log\tfrac{1}{4\delta(1-\delta)}\ >\ \tfrac12\log\tfrac1\delta-\log2\ \ge\ \tfrac14\log\tfrac1\delta,
\]
where the last inequality uses $\delta\le1/16$. This contradiction gives $\Pr_{P_-}(E_+)\ge1/2$. Intersecting with the safety event under $P_-$ leaves probability at least $1/2-\delta\ge7/16$. For a certificate we can use the stronger intersection $\Pr_{P_-}(E_+\cap E'_-)\ge1/2-\delta\ge7/16$.

On $E_+\cap E_-$, any returned policy is safe under both distributions. By \cref{lem:regret}(i,ii), its actual gap $\Delta=J(\hat\pi;P_\sigma)-V(P_\sigma)$ is the same under either sign. The two brackets in \cref{lem:regret}(iii) are $1-w_{1,-}+w_{1,+}$ and $1-w_{1,+}+w_{1,-}$. Adding cancels the unknown action probabilities, so $2\Delta\ge2q\lambda\epsilon$. Since $\epsilon\le\beta$,
\[
\Delta\ \ge\ q\lambda\epsilon_T\ \ge\ \frac{q_p}{2}\cdot\frac{B}{2\beta}\cdot\epsilon_T=\frac{q_p^2B}{8s}\,\epsilon_T=\frac{q_p^{3/2}\sqrt{\kappa}}{32}\cdot\frac Bs\sqrt{\frac{\log(1/\delta)}{n}}.
\]
Thus under $P_-$, with probability at least $7/16$, the procedure either returns nothing or returns a safe policy with at least this actual gap. A valid gap certificate on $E'_-$ also has $\Gamma_n\ge\Delta$ whenever it returns a policy, with an infinite reported gap bound otherwise.

\paragraph{Many cells require many simultaneous decisions.}
For the dimension term take $d'=d$ and $\epsilon=\epsilon_A=\sqrt{d\kappa/(8nq_p)}$. Since $8q_p\kappa\le1$, the sample size condition gives $\epsilon_A^2\le32\kappa s^2/q_p\le\beta^2$. We decode a sign vector from the action probabilities of the returned policy. Set $\hat\sigma_j=+1$ when $w_{j,-}>w_{j,+}$ and $\hat\sigma_j=-1$ otherwise. If nothing is returned set $\hat\sigma_j=+1$ for every $j$.

Whenever a policy is returned, a mistake $\hat\sigma_j\ne\sigma_j$ implies $w^{\mathrm{high}}_j\ge w^{\mathrm{low}}_j$. Indeed, for $\sigma_j=+1$ the high cell is $(j,+)$ and $\hat\sigma_j=-1$ means $w_{j,-}\le w_{j,+}$. For $\sigma_j=-1$ the high cell is $(j,-)$ and $\hat\sigma_j=+1$ means $w_{j,-}>w_{j,+}$. Thus, writing $N(\sigma)=\#\{j:\hat\sigma_j\ne\sigma_j\}$, \cref{lem:regret}(iii) gives the following bound for every policy returned safely under $P_\sigma$.
\[
J(\hat\pi;P_\sigma)-V(P_\sigma)\ \ge\ q\lambda\epsilon_A\,N(\sigma).
\]
It remains to show that many signs must be decoded incorrectly with positive probability. If $\sigma$ and $\sigma'$ differ only at $j$, their distributions differ only in the conditional distribution of $Y$ in the two cells of pair $j$, each of mass $q=q_p/(2d)$. By (F1),
\[
 n\,\KL(P_\sigma\|P_{\sigma'})\le8nq\epsilon_A^2/\kappa=4nq_p\epsilon_A^2/(d\kappa)=1/2.
\]
Hence (F3) gives $\TV(P^{\otimes n}_\sigma,P^{\otimes n}_{\sigma'})\le1/2$.

Apply Assouad's lemma \citep{assouad1983} in the form of \citet[Lemma~2.12]{tsybakov2009}. For each $j$, pair $\sigma$ with $\sigma^{(j)}$, obtained by flipping sign $j$. The events $\{\hat\sigma_j\ne\sigma_j\}$ and $\{\hat\sigma_j\ne\sigma^{(j)}_j\}$ are complementary, whence
\[
 \Pr_{P_\sigma}(\hat\sigma_j\ne\sigma_j)+\Pr_{P_{\sigma^{(j)}}}(\hat\sigma_j\ne\sigma^{(j)}_j)
 \ge1-\TV(P^{\otimes n}_\sigma,P^{\otimes n}_{\sigma^{(j)}}).
\]
Averaging over uniform $\sigma$ and summing over $j$ bounds the average of $\E_\sigma N(\sigma)$ from below by $d/4$. In particular, $\max_\sigma\E_\sigma N(\sigma)\ge\frac d2(1-\frac12)=\frac d4$.

Let $\sigma^\dagger$ attain the maximum. Since $0\le N\le d$, we have $\frac d4\le\E_{\sigma^\dagger}N\le\frac d8+d\,\Pr_{P_{\sigma^\dagger}}(N\ge d/8)$, so $\Pr_{P_{\sigma^\dagger}}(N\ge d/8)\ge1/8$. The validity event for a gap certificate, or the safety event for a learner, has probability at least $1-\delta\ge15/16$. Under $P_{\sigma^\dagger}$ the intersection therefore has probability at least $1/16$. On that intersection either nothing is returned or the returned policy is safe with gap at least the following amount, which is also a lower bound on $\Gamma_n$ for a certificate.
\[
q\lambda\epsilon_A\frac d8\ \ge\ \frac{q_p}{2d}\cdot\frac{B}{2\beta}\cdot\epsilon_A\cdot\frac d8=\frac{q_p^2B}{64s}\,\epsilon_A=\frac{q_p^{3/2}\sqrt\kappa}{64\sqrt8}\cdot\frac Bs\sqrt{\frac dn}.
\]

\paragraph{Combining the two comparisons.}
Let $c_1=q_p^{3/2}\sqrt\kappa/(64\sqrt8)$, which is smaller than the two-point constant $q_p^{3/2}\sqrt\kappa/32$. Use the two-point family when $\log(1/\delta)\ge d$ and the Assouad family otherwise. In either case some $P\in\cP_\mm(B,s)$ gives the required event with probability at least $1/16$ at level
\[
 c_1\frac Bs\sqrt{\max\{d,\log(1/\delta)\}/n}\ge\frac{c_1}{\sqrt2}\frac Bs\sqrt{(d+\log(1/\delta))/n}.
\]
Since $c_1/\sqrt2=q_p^{3/2}\sqrt\kappa/256=c_{\alpha,\gamma}$, the claim follows. \qed

\paragraph{Proof of \cref{cor:minimax}.}
When every $m_t\ge8$, we have $m_t/4\le d_t\le m_t/2$, hence $m/4\le d\le m/2$. Under \cref{ass:S}, \cref{lem:reduction} gives $a=b=0$ for the class of all rules, and $2^m\le M\le3^m$. With $e_n=\sqrt{\log(6M/\delta)/(2n)}$, the condition $2e_n\le s$ means $n\ge2\log(6M/\delta)/s^2$. On the confidence event, \cref{thm:upper}(b) returns a policy with $U_n-L_n\le2Be_n(1+1/s)\le3Be_n/s$, since $s\le s_0<1/2$. This gives $U_n-L_n\le(3B/s)\sqrt{(m\log3+\log(6/\delta))/(2n)}$. For the converse, $2\log(6M/\delta)\ge2(m\log2+\log(1/\delta))\ge d+\log(1/\delta)$, so \cref{thm:lower} applies at this $n$, and $d+\log(1/\delta)\ge(m+4\log(1/\delta))/4$. Finally $\log(6/\delta)\le2\log(1/\delta)$ for $\delta\le1/16$, so the ratio of the two bounds is at most $5/c_{\alpha,\gamma}$. \qed

\subsection{Certifying the optimal cost and the role of the feasibility margin}\label{app:value}

A small change in one cell can free enough risk slack to answer many more requests in another.

\begin{theorem}[Effect of the feasibility margin]\label{thm:marginvalue}
Fix $B>0$, $0<\delta<1/16$, $H=0$, $\cdef=B$ and two cells. For sufficiently small $s>0$ and $n\ge c_1\log(1/\delta)/s^2$, there exist $P_0,P_1\in\cP_{(2)}(B,s)$ such that every lower bound $\delta$-valid on both satisfies
\[
 \Pr\nolimits_{P_0}\!\left(V(P_0)-L_n\ge c_2\,\frac Bs\sqrt{\frac{\log(1/\delta)}n}\right)\ge\frac12 .
\]
The constants $c_1,c_2>0$ depend only on $\alpha,\gamma$.
\proofin{\cref{app:value}}
\end{theorem}

\paragraph{Proof of \cref{thm:marginvalue}.}

Set $p=(1+\gamma)/2$, $q=1-p$, $c_1=\alpha(1-\alpha)/(8p)$ and $\xi=\sqrt{c_1\log(1/\delta)/n}\le s$. Under $P_i$ for $i=0,1$, a constant binary proposal has error rates $\alpha-2s-i\xi$ and $\alpha+4sp/q$ on inputs of masses $p,q$ with $\chi_0=X_0$. For small enough $s$ the rates lie in $[\alpha/2,(1+\alpha)/2]$, and answering only in cell one gives both slacks at least $s$. For answer probabilities $w_1,w_2$, safety requires $4sw_2\le(2s+i\xi)w_1$. Coverage is maximized at $w_1=1$, $w_2=(2s+i\xi)/(4s)$, giving $V(P_i)=Bq(1/2-i\xi/(4s))$.

Only the first cell changes, so $n\KL(P_0\|P_1)\le 2np\xi^2/(\alpha(1-\alpha))=\tfrac14\log(1/\delta)$. By validity, $\Pr_{P_1}(L_n>V(P_1))\le\delta$. The binary comparison in \cref{app:lower} therefore gives $\Pr_{P_0}(L_n\le V(P_1))\ge1/2$. Since $V(P_0)-V(P_1)=Bq\xi/(4s)$, take $c_2=q\sqrt{c_1}/4$.\qed

\subsection{The lower bound for optimal cost certification (proof of Theorem~\ref{thm:value})}\label{app:finitevalue}

\Cref{app:taskrates} proves the upper bound. For the converse we use the design of \cref{app:lower} with unknown cell masses as well as unknown error rates. We add a cell at which answering and deferring have equal adjusted costs. Varying how often we answer there converts changes in the error rates of the other cells into changes in the optimum.

We use two priors whose first $k$ moments agree but whose mean absolute deviations differ, a device used in estimating nonsmooth functionals \citep{cai2011nonsmooth,jiao2018l1}. Matching $k$ of order $\log m$ makes the sample laws close across all pairs. The absolute deviation controls how much a policy gains by answering in the safer cell. We write $\pi_{\mathrm{circ}}$ for the circle constant. In the next two lemmas $\lesssim$ and $\asymp$ hide only absolute constants.

\begin{lemma}[A smoothing kernel]\label{lem:kernel}
On $[-\pi_{\mathrm{circ}},\pi_{\mathrm{circ}}]$ let $d\omega(v)=dv/(2\pi_{\mathrm{circ}})$. For an integer $k\ge1$ let
\[
 \varphi_k(v)=c_k\Big(\frac{\sin(kv/2)}{\sin(v/2)}\Big)^6,\qquad \int\varphi_k\,d\omega=1 ,
\]
extended continuously to $v=0$. This is an even trigonometric polynomial of degree $3(k-1)$ with nonnegative Fourier coefficients. Moreover $\varphi_k(0)\asymp k$, $\varphi_k(v)\lesssim k(1+k\abs v)^{-6}$ and $\int\abs v^j\varphi_k(v)\,d\omega(v)\lesssim k^{-j}$ for $j=1,\dots,4$.
\end{lemma}

\begin{proof}
The squared ratio equals $\abs{\sum_{r=0}^{k-1}e^{\mathrm irv}}^2$, whose Fourier coefficients are triangular and nonnegative. Cubing it gives the degree and the sign of the coefficients. In absolute value the ratio is at most $\min\{k,\pi_{\mathrm{circ}}/\abs v\}$, and it is at least $2k/\pi_{\mathrm{circ}}$ for $\abs v\le1/k$. Integrating its sixth power gives $c_k\asymp k^{-5}$. The remaining bounds follow by rescaling $v$.
\end{proof}

\begin{lemma}[Matching moments]\label{lem:matching}
There are absolute constants $\bar C,\bar c>0$ with the following property. If $0<t\le1/2$ and $k$ is an integer with $k\sqrt t\ge\bar C$, there are probability distributions $\mu_0,\mu_1$ on $[0,1]$ with equal moments up to degree $k$ and $1/3\le d\mu_0/d\mu_1\le3$. For $X$ drawn from $\mu_b$ they satisfy
\[
 \max_{b=0,1}\E_b(X-t)^2\lesssim t/k^2,\qquad
 \E_1\abs{X-t}-\E_0\abs{X-t}\ge\bar c\,\sqrt t/k .
\]
\end{lemma}

\begin{proof}
Choose $\theta\in(0,\pi_{\mathrm{circ}}/2]$ with $(1-\cos\theta)/2=t$. With $\varphi_k$ from \cref{lem:kernel} let
\[
 X=\frac{1-\cos(\theta+v)}2,\qquad v\ \text{of density}\quad
 \varphi_k(v)\Big(1+\frac{(-1)^b}2\cos(5kv)\Big)\ \text{relative to }d\omega .
\]
A polynomial of degree at most $k$ in $X$, multiplied by $\varphi_k$, is a trigonometric polynomial of degree at most $4k-3$. It is orthogonal to $\cos(5kv)$, which gives normalization and equal moments. The map to $X$ preserves the bound on the density ratio. Also
\[
 X-t=\tfrac12\sin\theta\sin v+\tfrac12\cos\theta\,(1-\cos v).
\]
The second and fourth moments of the kernel bound $\E_b(X-t)^2$ by a multiple of $t/k^2+k^{-4}\lesssim t/k^2$.

Replacing $\abs{X-t}$ by $\frac12\sin\theta\abs{\sin v}$ introduces an error of at most $v^2/4$ pointwise. The Fourier coefficients of $\abs{\sin v}$ are $-2/(\pi_{\mathrm{circ}}(j^2-1))$ at nonzero even integers $j$ and vanish at odd ones. Writing hats for Fourier coefficients and $\psi_{\sin}(v)=\abs{\sin v}$,
\[
 \int\varphi_k(v)\cos(5kv)\psi_{\sin}(v)\,d\omega(v)=\sum_{\abs j\le3(k-1)}\hat\varphi_k(j)\hat\psi_{\sin}(5k-j)\le-\frac ck .
\]
Indeed, the frequencies $5k-j$ lie between $2k$ and $8k$, and the nonnegative coefficients $\hat\varphi_k(j)$ with $j$ of the parity of $5k$ sum to $(\varphi_k(0)+(-1)^{5k}\varphi_k(\pi_{\mathrm{circ}}))/2$, which is of order $k$ because $k\ge\bar C$ is large. The difference of the two mean absolute deviations is thus at least $\frac12\sin\theta\cdot c/k-O(k^{-2})$. Since $\sin\theta=2\sqrt{t(1-t)}\ge\sqrt{2t}$, the first term dominates once $\bar C$ is large.
\end{proof}

\paragraph{Two priors on the active cells.}
Recall $q_p=(1-\gamma)/2$, $\beta=2s/q_p$ and $d\ge m/4$ from \cref{app:lower}. Use $D'=d-1$ pairs and one position in the remaining pair as a threshold cell. We need a perturbation of size $r$ even when $r\log m$ is small. For large constants $A,R$ depending only on $\alpha,\gamma$, let $0<r\le s/R$ and put
\[
 k=\lceil A\log D'\rceil,\quad u=rk,\quad M=\max\{1,u\},\quad
 t=\frac1{2M^2},\quad N=\frac{D'}{r^2k},\quad n=\lfloor N\rfloor .
\]
Now $k\sqrt t=\min\{k,1/r\}/\sqrt2\ge\bar C$ for all sufficiently large $m$, uniformly in $s,r$. Take $X\sim\mu_b$ from \cref{lem:matching} and put $z=2uM(X-t)$. This scaling keeps the center of the construction at $t=1/2$ for $u\le1$. The two laws of $z$ match moments through degree $k$, with
\[
 z\ge-u/M\ge-1,\qquad \E_b z^2\lesssim r^2,\qquad
 \E_1\abs z-\E_0\abs z\ge\sqrt2\,\bar c r .
\]

Under prior $b$ take independent copies $z_1,\dots,z_{D'}$ of $z$. We specify unnormalized masses so the Poisson counts below can be compared separately for each pair. Put
\[
 a_0=(1+\gamma/4)s/\alpha,\quad \varpi=q_p/128,\quad q=\varpi/D',
 \quad \eta=\tfrac14\min\{\alpha,1-\alpha\}.
\]
The active cell and its error indicator specify the full trajectory, as in \cref{app:lower}. We allow a new mass function on active cells. At each passage value the conditional probabilities of later activations are now proportional to the remaining masses. There is still a unique history leading to a passage cell. After activation the next observation is deterministic and the proposal always wrong. At activation the current cell identifies the path. Hence \cref{ass:S} continues to hold, with the same summary maps and costs, for every choice of these masses and error rates. Use the following masses and conditional error probabilities.
\[
\begin{array}{lcc}
 \text{cell}&\text{mass before normalization}&\text{error probability}\\
 \hline
 \text{anchor }\mathsf a&a_0&0\\
 \text{coverage }\mathsf c&1-q_p-a_0&\alpha\\
 \text{threshold}&q_p-2\varpi&\alpha+\beta\\
 (i,\pm),\ 1\le i\le D'&q(1+z_i/2)&\alpha+\beta\pm\eta z_i/(2+z_i)
\end{array}
\]
The coverage cell has mass at least $3\gamma/8$. Since $\abs{z_i}\le 2+z_i$ and $\beta\le(1-\alpha)/4$, the probabilities lie in $[0,1]$. Let $\Theta_z$ be total mass and divide by it to obtain $P_z$. Write $\Xi_z$ for the reduction in unnormalized excess error mass from answering in the safer member of every pair in place of the same mass at the threshold cell. Then
\[
 \Theta_z=1+q\sum_i z_i,\qquad \Xi_z=\tfrac12q\eta\sum_i\abs{z_i}.
\]
Each unnormalized joint mass of a paired cell and its label is affine in $z_i$. The absolute value enters through the choice of which member to answer.

\paragraph{Separation of optimal costs.}
Let $\bar\Theta=\E_0\Theta_z=\E_1\Theta_z$ and $\Xi_b=\E_b\Xi_z$. The moment bounds give $\abs{\bar\Theta-1}+\Xi_0+\Xi_1\lesssim r$ and $\Xi_1-\Xi_0\ge\varpi\eta\bar c r/2$. Both random sums have variance $O(r^2/D')$. For any fixed $\zeta>0$, Chebyshev's inequality thus gives prior probability $1-o(1)$ to
\[
 \mathcal G_b=\{\abs{\Theta_z-\bar\Theta}\le\zeta r,\ \abs{\Xi_z-\Xi_b}\le\zeta r\}.
\]
For $\zeta\le1$ and $R$ large, this event implies $\abs{\Theta_z-1}\le\min\{\gamma/4,q_p/8\}$ and $\Xi_z\le s/8$. Answering only in $\mathsf a,\mathsf c$ gives slacks $\alpha a_0/\Theta_z\ge s$ and $(1-q_p)/\Theta_z-\gamma\ge q_p/2\ge s$. Thus $P_z\in\cP_{\mm}(B,s)$ on $\mathcal G_b$.

Now answer in the safer member of each pair as well, breaking ties arbitrarily. To attain zero risk slack, also answer at the threshold cell on unnormalized mass
\[
 \frac{\alpha a_0+\Xi_z}\beta-q\sum_i\Big(1+\frac{z_i}2\Big)
 =\frac{(1+\gamma/4)q_p}2+\frac{\Xi_z}\beta-\varpi-\frac{\Theta_z-1}2 .
\]
To check that this is a valid policy, note that $\Xi_z/\beta\le q_p/16$ and $\abs{\Theta_z-1}/2\le q_p/16$. The displayed mass therefore lies between $7q_p/16-\varpi$ and $3q_p/4-\varpi$. These are strictly inside $[0,q_p-2\varpi]$. Dividing the required mass by $q_p-2\varpi$ gives the probability of answering in the threshold cell. Coverage can only increase relative to answering in $\mathsf a,\mathsf c$ alone.

To see why the construction is optimal, condition on the identity of the active cell. An ordinary policy can wait for activation at no cost. Once there it knows the cell, but it has no information about the label beyond the cell's error probability. At prices $(B/\beta,0)$, answering at activation weakly improves on deferral precisely when the risk is at most $\alpha+\beta$. At any other stage the adjusted cost of answering is $(1-\alpha)B/\beta>B$. Hence the proposed rule minimizes expected adjusted cost conditional on each active cell. It is safe and its adjusted cost equals its actual cost. Consequently
\begin{equation}\label{eq:hardvalue}
 V(P_z)=B\Big(1-\frac{1-q_p+(\alpha a_0+\Xi_z)/\beta}{\Theta_z}\Big).
\end{equation}
Let $v_b$ be the right side with $(\Theta_z,\Xi_z)$ replaced by $(\bar\Theta,\Xi_b)$. Then
\[
 \Delta=v_0-v_1=\frac{B(\Xi_1-\Xi_0)}{\beta\bar\Theta}\ge c\frac{Br}s
\]
for $c>0$ depending only on $\alpha,\gamma$. On $\mathcal G_b$, the denominator in \eqref{eq:hardvalue} is bounded away from zero and the numerator is bounded. Thus $\abs{V(P_z)-v_b}\le C\zeta Br/s\le\Delta/4$ if $\zeta$ is sufficiently small.

\paragraph{Closeness of the sample laws.}
Given the perturbations, draw independent Poisson counts for every active cell and label with means $2N$ times the unnormalized joint masses. Write $\mathbb Q_b$ for the count law averaged over prior $b$. The three special cells have identical count laws across priors, and pairs are independent even after averaging. Fix one pair and drop its index. Its four counts have means $\nu_j(1+b_j z)$. The error counts have $\nu_j=2Nq(\alpha+\beta)$ and $b_j=\frac12(1\pm\eta/(\alpha+\beta))$. The correct counts have $\nu_j=2Nq(1-\alpha-\beta)$ and $b_j=\frac12(1\mp\eta/(1-\alpha-\beta))$. Hence $0\le b_j\le1$ and $\sum_j\nu_j b_j=2Nq$.

The interval for $z$ has half-length $a=uM$ and midpoint $z_0=[u^2-1]_+$. Set $\mathcal I=\sum_j\nu_j b_j^2/(1+b_j z_0)$. Since $b_j/(1+b_j z_0)\le1/(1+z_0)$,
\[
 a^2\mathcal I\le2Nqa^2/(1+z_0)=2Nqu^2=2\varpi k .
\]
Relative to the product Poisson law $R_0$ at $z_0$, let $\ell_z$ be the likelihood ratio at $z$. For one count with reference mean $v>0$ and alternative means $v+w$ and $v+w'$, the likelihood ratios at count $l$ are $e^{-w}(1+w/v)^l$ and $e^{-w'}(1+w'/v)^l$. The reference expectation of their product is $\exp(ww'/v)$ by the Poisson generating function. Here the change in coordinate $j$ is $\nu_j b_j(z-z_0)$. Multiplying the four expectations gives
\[
 \E_{R_0}[\ell_z\ell_{z'}]=\exp\{\mathcal I(z-z_0)(z'-z_0)\}.
\]
Write $p_b=\E_b\ell_z$ for the one-pair mixture density. Expanding the exponential on this bounded interval, moments through degree $k$ cancel, leaving
\[
 \E_{R_0}(p_0-p_1)^2=\sum_{j>k}\frac{\mathcal I^j}{j!}\big(\E_0(z-z_0)^j-\E_1(z-z_0)^j\big)^2
 \le4\sum_{j>k}\frac{(2\varpi k)^j}{j!}\le4\sum_{j>k}(2\mathrm e\varpi)^j .
\]
Since $2\mathrm e\varpi<1$, Cauchy--Schwarz bounds the total variation distance for a pair by $C\exp(-c'k)$. Summing over the $D'$ independent pairs gives $\TV(\mathbb Q_0,\mathbb Q_1)=o(1)$ for sufficiently large $A$.

The identity $a^2/(1+z_0)=u^2$ holds in both regimes. It keeps the tail small at $N=D'/(r^2k)$ even when $r$ decreases with $m$. Matching $k$ moments with $k$ proportional to $\log D'$ makes the distance per pair negligible compared with $1/D'$.

\paragraph{Returning to exactly $n$ observations.}
The count experiment used unnormalized masses to keep the pairs independent. The total mass depends on the unknown perturbations. We therefore have to relate this experiment to an ordinary sample without giving the procedure either that mass or the cell probabilities.

Shuffle the counted trajectories uniformly. Given the perturbations and any total count at least $n$, the first $n$ trajectories have law $P_z^{\otimes n}$ by Poisson conditioning. Let $\mathcal E$ be the event that the count is at least $n$ and the reported $L_n$ on these observations exceeds $(v_0+v_1)/2$. On $\mathcal G_1$ the optimum is below this midpoint, so validity gives $\mathbb Q_1(\mathcal E)\le\delta+o(1)$. Shuffling and procedure randomization cannot increase total variation, hence $\mathbb Q_0(\mathcal E)\le\delta+o(1)$ too.

On $\mathcal G_0$ the total count has mean $2N\Theta_z\ge3N/2$, so it falls below $n\le N$ with probability $o(1)$ uniformly there. Under prior zero, with probability at least $1-\delta-o(1)$, $\mathcal G_0$ holds, the count is at least $n$ and $L_n\le(v_0+v_1)/2$. Then $V(P_z)-L_n\ge\Delta/4$. Thus for each sufficiently large $m$, averaging over the perturbations yields some $z\in\mathcal G_0$ such that
\[
 \Pr_{P_z}\{V(P_z)-L_n\ge cBr/(4s)\}\ge\tfrac12 .
\]
Take $r=8s\varepsilon/c$, where $\varepsilon\le c/(8R)$. The shortfall is at least $2\varepsilon B$. The error terms above are $O(1/D'+1/N+D'\exp(-c'k))$ with constants independent of $s,\varepsilon$. Thus the threshold on $m$ depends only on $\alpha,\gamma$. Since any procedure for fewer observations could discard extras, $n_V^\star=\Omega(m/(s^2\varepsilon^2\log m))$. We may take $\varepsilon_0=\min\{c/(8R),4c_{\alpha,\gamma},1/4\}$, with $c_{\alpha,\gamma}$ from \cref{thm:lower}. This argument varies the cell probabilities, so it does not establish the same lower bound when they are known. \qed

\subsection{Certifying a given policy (proof of Corollary~\ref{cor:given})}\label{app:given}

A bound on the optimal cost leaves two quantities to check for a given policy, its safety and its own cost. They can be checked on the same trajectories.

\paragraph{Sufficiency.}
Compute $L_n$ by \cref{thm:value} at tolerance $\varepsilon/2$ and failure level $\delta/2$. Replay $\pi$ on the same trajectories and put $e=\sqrt{\log(12/\delta)/(2n)}$. Return $\pi$ with $\Gamma_n=\hat J(\pi)+Be-L_n$ if $\hat G_1(\pi),\hat G_2(\pi)\ge e$. Decline otherwise. Six one-sided Hoeffding bounds at level $\delta/12$ control both errors of $\hat J/B$, $\hat G_1$ and $\hat G_2$ at radius $e$. They hold together with the guarantee for $L_n$ with probability at least $1-\delta$. On this event every return is safe and
\[
 J(\pi;P)-V(P)\le\Gamma_n\le J(\pi;P)-V(P)+2Be+\tfrac12\varepsilon B .
\]
Both $2e\le\varepsilon/2$ and $2e\le s_\pi$ hold for $n\ge8\log(12/\delta)/\min\{\varepsilon,2s_\pi\}^2$. Up to rounding, this adds at most $16\log(1/\delta)/\min\{\varepsilon,s_\pi\}^2$ trajectories to those needed for $L_n$. A policy with both slacks at least $s_\pi$ then passes the test, and the upper bound is at most $J(\pi;P)-V(P)+\varepsilon B$.

\paragraph{Necessity.}
In the construction of \cref{app:finitevalue}, let $\pi$ answer only in the anchor and coverage cells and defer on all other requests. Under every $P_z$ with $z\in\mathcal G_0\cup\mathcal G_1$ both of its slacks are at least $s$, so take $s_\pi=s$. Suppose that a certificate with $n$ trajectories is $\delta$-valid on $\cP_{\mm}(B,s)$ and returns $\pi$ with $\Gamma_n\le J(\pi;P)-V(P)+\varepsilon B$ with probability at least $1-\delta$ under all these laws. Let $\hat J$ be the mean cost of $\pi$ on $k'=\lceil2\log(1/\delta')/\varepsilon^2\rceil$ further trajectories, with $\delta'=(1/16-\delta)/2$. Set $L'=\hat J-\varepsilon B/2-\Gamma_n$ on return and $L'=0$ otherwise. Each tail $\pm(\hat J-J(\pi;P))>\varepsilon B/2$ has probability at most $\delta'$. Hence $L'\le V(P)$ and $V(P)-L'\le2\varepsilon B$ each fail with probability at most $\delta+\delta'<1/16$. The argument in \cref{app:finitevalue} uses only these two properties under the laws $P_z$. After halving $\varepsilon_0$ if necessary, it applies to $L'$ with accuracy $2\varepsilon$ and gives $n+k'\ge c\,m/(4s^2\varepsilon^2\log m)$. Since $k'$ does not depend on $m$, the claim follows for large $m$. The bound concerns this design and policy. It does not say that every policy is this hard to certify.

\paragraph{The slack term.}
The term of order $1/s_\pi^2$ is necessary as well. For distribution-free tests of safety this is the rate of \citet[Corollary~4.1]{wu2026certified}. We check that it persists within $\cP_{\mm}(B,s)$. Let $0<s_\pi\le s/4$ and take the design of \cref{app:finitevalue} with every $z_i=0$, so the total mass is one. Let $\pi$ answer in the anchor and coverage cells, answer in the threshold cell with probability $\theta$ and defer otherwise. Since $\beta(q_p-2\varpi)=63s/32$, its risk slack is $(1+\gamma/4)s-63\theta s/32$. Choose $\theta$ to make this equal to $s_\pi$. Then $8/21\le\theta<1$ and $\theta(q_p-2\varpi)\ge3q_p/8$. The coverage slack is at least $q_p\ge s_\pi$. Call this law $P$.

Let $P'$ raise the error probability in the threshold cell from $p=\alpha+\beta$ to $p+\xi$ and change nothing else, where
\[
 \xi=\frac{2s_\pi}{\theta(q_p-2\varpi)}\le\frac{16s_\pi}{3q_p}\le\frac{1-\alpha}6 .
\]
Under $P'$ the risk slack of $\pi$ is $-s_\pi$, so $\pi$ is unsafe. Answering only in the anchor and coverage cells still has both slacks at least $s$, and \cref{ass:S} holds as in \cref{app:finitevalue}. Thus $P,P'\in\cP_{\mm}(B,s)$. The two laws differ only in the label given the threshold cell, which has probability at most $q_p$. Since $p+\xi\ge\alpha$ and $1-p-\xi\ge(1-\alpha)/2$, bounding the divergence between the two Bernoulli laws by their chi-square distance gives
\[
 \KL(P\,\|\,P')\le\frac{q_p\,\xi^2}{(p+\xi)(1-p-\xi)}\le\frac{2q_p\,\xi^2}{\alpha(1-\alpha)}\le\frac{1024\,s_\pi^2}{9\,\alpha(1-\alpha)(1-\gamma)} .
\]
Suppose a certificate with $n$ trajectories is $\delta$-valid on $\cP_{\mm}(B,s)$ and returns $\pi$ with probability at least $1-\delta$ whenever both slacks of $\pi$ are at least $s_\pi$. It returns $\pi$ with probability at least $1-\delta$ under $P$ and at most $\delta$ under $P'$. The data processing inequality for this event gives
\[
 n\,\KL(P\,\|\,P')\ge(1-2\delta)\log\frac{1-\delta}{\delta}\ge\tfrac34\log(1/\delta)
\]
for $\delta<1/16$. Hence $n\ge\alpha(1-\alpha)(1-\gamma)\log(1/\delta)/(152\,s_\pi^2)$.

The policy in the necessity argument above has both slacks at least $s\ge s_\pi$, so that bound applies as well. For fixed $H,\alpha,\gamma,s,\varepsilon,\delta$ and $0<s_\pi\le s$, the worst case over designs and policies is therefore of order $m/\log m+1/s_\pi^2$. This is of order $m/\log m$ at constant slack, $m$ at $s_\pi$ of order $1/\sqrt m$ and $m^2$ at $s_\pi$ of order $1/m$. \qed

\section{Information loss and the limits of certification}\label{app:loss}

A policy that reads the full input may choose to answer precisely when the recorded signals overstate the risk. We first compute the best adjusted cost using the signals, then bound the advantage of selecting requests within a cell. The same calculation handles selection for another model call.

\subsection{The value of a rule based on summaries}\label{app:model}

Let $\cF$ be the set of all deterministic rules on the finite cells $(t,\chi_t)$. As in \cref{sec:loss}, let $V_\chi(r)$ be the minimum cost over mixtures with $G_1\ge-r$ and $G_2\ge0$, with value $+\infty$ if none exists. We need the following calculation in two settings.
\begin{itemize}[leftmargin=*,topsep=2pt,itemsep=1pt,parsep=0pt]
\item In \cref{sec:loss}, $\chi_t$ retains the entire sequence of signals through $t$. The signals can discard predictive information.
\item In \cref{app:treevalue}, \cref{ass:S} holds. The current summary need not determine any earlier summary.
\end{itemize}
Given $\chi_t=y$, let $\rho_t(y)$ be the error probability. For $t<H$, write $p_t(\cdot\mid y)$ for the conditional law of $\chi_{t+1}$ and $\bar c_t(y)$ for the conditional mean cost of the next call. These are population quantities on full trajectories. Choose any admissible values on null cells.

\begin{lemma}[Adjusted costs and the relaxed optimum]\label{lem:modeldual}
In either setting, fix $\theta=(\lambda,\mu)\ge0$. Set $q_H=+\infty$ and work backwards, leaving the constant $\mu\gamma$ out of the recursion. Define
\[
\begin{aligned}
 a_t(y)&=\lambda(\rho_t(y)-\alpha)-\mu,&
 q_t(y)&=\bar c_t(y)+\sum_{y'}p_t(y'\mid y)v_{t+1}(y')\quad(t<H),\\
 v_t(y)&=\min\{a_t(y),\cdef,q_t(y)\}.
\end{aligned}
\]
Then $-\alpha\lambda-\mu\le v_t(y)\le(1-\alpha)\lambda-\mu$ and, for every $r\ge0$,
\[
 g_{\cF}(\theta)=\mu\gamma+\E v_0(\chi_0),\qquad
 V_\chi(r)=\sup_{\lambda,\mu\ge0}\{g_{\cF}(\lambda,\mu)-\lambda r\}.
\]
\end{lemma}

\begin{proof}
Fix a rule. In the first setting the current sequence determines whether the rule has continued at every earlier stage. Reaching the cell therefore conveys no further information given that sequence. In the second setting, even conditioning on $S_t$ leaves the three quantities above unchanged by \cref{ass:S}. In both settings they apply at every reached cell of positive probability.

Answering contributes $a_t(y)$ in conditional expectation, deferring costs $\cdef$, and continuing costs the mean fee plus the expected remaining value. Backward induction gives the minimum at each cell, attained simultaneously by breaking ties in a fixed order. Adding back $\mu\gamma$ gives $g_{\cF}$. The option to answer gives the upper bound on $v_t$. The lower bound follows by induction since an answer costs at least $-\alpha\lambda-\mu$ after adjustment and all fees are nonnegative.

For the second identity, minimize $J(w)$ on the finite simplex of mixtures subject to the two slack constraints. Dualizing them gives $\inf_w\{\cL(w;\theta)-\lambda r\}=g_{\cF}(\theta)-\lambda r$ by linearity. Linear programming duality proves equality when feasible. Otherwise the compact convex set of pairs $(G_1(w)+r,G_2(w))$ is disjoint from the nonnegative quadrant. Strict separation gives $\lambda,\mu\ge0$ with $\lambda(G_1(w)+r)+\mu G_2(w)\le-\epsilon<0$ for all $w$. Scaling these prices makes the dual value arbitrarily large since costs are nonnegative.
\end{proof}

\subsection{The advantage of observing the full history}\label{app:view}

We now use the recorded signal sequences and fixed fees of \cref{sec:loss}. Approximate information states often require uniform control of prediction errors \citep{subramanian2022ais,khan2023cooperative}. Here the prediction errors are averaged over all requests, including those on which the policy would already have stopped.

\begin{lemma}[Selection within a cell]\label{lem:view}
Under the assumptions of \cref{thm:price}, for every full-history policy $\pi$ and $\theta=(\lambda,\mu)\ge0$,
\[
 \cL(\pi;\theta)\ge g_{\cF}(\theta)-\lambda A(P)/2 .
\]
\end{lemma}

\begin{proof}
On a full trajectory let $I_t^a,I_t^d,I_t^c$ indicate that $\pi$ reaches stage $t$ and answers, defers or continues, respectively. All three are zero after stopping, and $I_H^c=0$. Write $V_t^\theta=v_t(\chi_t)$. Each continuation reaches the next stage, so the remaining values telescope along the trajectory,
\[
 V_0^\theta=\sum_{t=0}^H(I_t^a+I_t^d+I_t^c)V_t^\theta-\sum_{t<H}I_t^c V_{t+1}^\theta.
\]
Subtract this identity in expectation from $\cL(\pi;\theta)-\mu\gamma$. Conditional on $S_t$ and the independent private seed, the three indicators are fixed. For an answer the expected adjusted cost is $\lambda(\rho_t^S-\alpha)-\mu$. For a call the fee is fixed and the expected next value is $\sum_y p_t^S(y)v_{t+1}(y)$. Relative to the corresponding summary predictions the changes are
\[
 \xi_t^a=\lambda(\rho_t^S-\rho_t^\chi)\quad(t\le H),\qquad
 \xi_t^c=\sum_y(p_t^S(y)-p_t^\chi(y))v_{t+1}(y)\quad(t<H).
\]
Deferral has the same cost for both. Each action's adjusted cost under the summary predictions is at least $V_t^\theta$ by \cref{lem:modeldual}. Dropping these nonnegative excesses gives
\[
 \cL(\pi;\theta)-g_{\cF}(\theta)
 \ge \sum_{t\le H}\E[I_t^a\xi_t^a]+\sum_{t<H}\E[I_t^c\xi_t^c].
\]

Both changes have mean zero conditional on $\chi_t$ by iterated expectation. The action may depend on the change. For any indicator $I$ and centered $\xi$ we still have
\[
 \abs{\E[I\xi]}=\abs{\E[(I-1/2)\xi]}\le\tfrac12\E\abs{\xi}.
\]
The next values lie in an interval of length $\lambda$ by \cref{lem:modeldual}. Subtracting the midpoint of this interval from each value leaves $\xi_t^c$ unchanged and gives $\abs{\xi_t^c}\le\lambda\,\TV(p_t^S,p_t^\chi)$. Summing the two bounds gives the claim.
\end{proof}

\subsection{Proof of Theorem~\ref{thm:price}}\label{app:priceloss}

\paragraph{(a) Decision loss.}
Taking the infimum over $\pi$ in \cref{lem:view} gives \eqref{eq:priced} with $a=0$ and $b=A/2$. For every $r\ge A/2$ and every pair of nonnegative prices,
\[
 g_{\cF}(\lambda,\mu)-\lambda r\le g_{\mathrm{full}}(\lambda,\mu)\le V(P).
\]
Taking the supremum gives $V_\chi(r)\le V(P)$ by \cref{lem:modeldual}. Every mixture is a full-history policy, so $V(P)\le V_\chi(0)$.

If a mixture $w_0$ has both slacks at least $s>0$, the relaxed problem has a minimizer on the finite simplex. Mix it with $w_0$, assigning $w_0$ weight $\tau=r/(s+r)$. The risk slack is at least $-(1-\tau)r+\tau s=0$ and coverage still meets its target. This costs at most $B\tau$ extra, so $V_\chi(0)-V(P)\le V_\chi(0)-V_\chi(r)\le Br/(s+r)$.

\paragraph{(b) Certification.}
On the simultaneous event of \cref{thm:upper}, any mixture with $G_1\ge-r$ and $G_2\ge0$ has $\hat G_1\ge-r-e_n$ and $\hat G_2\ge-e_n$. It qualifies for the competitor program and its empirical cost minus $Be_n$ is at most its true cost. Thus $L_n(r)\le V_\chi(r)$ simultaneously for all $r\ge0$, including an infeasible population problem or clipping at zero. Part (a) gives validity against all safe policies for $r\ge A/2$.

If $s\ge2e_n$, the empirical slacks of $w_0$ are at least $s-e_n\ge e_n$. Hence the deployment program is feasible and \cref{thm:upper}(a) gives a safe $w_+$ with $J(w_+)\le U_n$. Subtracting $L_n(r)$ proves (b). \qed

To choose a budget when $p_t^S=p_t^\chi$ at each call, suppose we know bounds $\E\abs{\rho_t^S-\rho_t^\chi}\le\eta_t$. Then $r=\tfrac12\sum_{t=0}^H\eta_t$ suffices.

\begin{example}[When the factor of one half is necessary]\label{ex:inputloss}
Take one decision with $\alpha=0.1$, $\gamma=0.7$ and deferral cost one. Three inputs have masses $1/2,1/4,1/4$ and error rates $0,0.3,0.4$. The first input supplies at most $0.05$ of risk slack. Each further unit of coverage consumes at least $0.2$, so answering the first two types is optimal and $V(P)=1/4$.

Pooling the last two types gives risk $0.35$ and $A=0.025$. It is optimal to answer the first type. Answering an additional mass $y$ from the pooled cell gives $G_1=0.05-0.25y$. The largest feasible $y$ is $\min\{0.5,0.2+4r\}$, giving coverage at least $0.7$. Thus $V_\chi(r)=[0.30-4r]_+$ equals $V(P)$ at $r=A/2=0.0125$. No smaller correction suffices.
\end{example}

\subsection{What calibration data can establish about information loss}\label{app:untestable}

The predictions given the recorded signals put an upper bound on $A(P)$. The largest discrepancies arise when the full history reveals every error and next signal. In that case the loss equals
\[
 A_{\max}(P)=2\sum_{t\le H}\E[\rho_t^\chi(1-\rho_t^\chi)]
 +\sum_{t<H}\E[1-p_t^\chi(\chi_{t+1})].
\]
Indeed, replacing $\rho_t^S$ by $E_t$ and $p_t^S$ by the point mass at $\chi_{t+1}$ can only increase expected absolute and total variation distances by conditional Jensen. Given $\chi_t$, the mean absolute deviation of $E_t$ from its mean is $2\rho_t^\chi(1-\rho_t^\chi)$. The distance from the point mass at $y$ to $p_t^\chi$ is $1-p_t^\chi(y)$.

\begin{corollary}[A limit on estimating information loss]\label{cor:untestable}
Fix the finite signal maps and $n$. If $\Pr_Q(\hat A_n<A(Q))\le\delta$ for every law $Q$, then for every $P$ with atomless $X_0$,
\[
 \Pr_P\{\hat A_n<A_{\max}(P)\}\le\delta .
\]
\end{corollary}

\begin{proof}
Use the random file of \cref{app:laws}. Put uniform mass on each of $N$ independent trajectories from $P$, giving a law $P_\zeta$. Almost surely the initial inputs are distinct, so each history identifies its trajectory. Consequently $A(P_\zeta)=A_{\max}(P_\zeta)$. The latter converges almost surely to $A_{\max}(P)$ by the strong law for finitely many cell, error and transition frequencies. Conditional frequencies converge in every cell of positive probability, and null cells are absent almost surely.

Fix $\tau>0$. Given the file, validity applies under $P_\zeta$. Averaging over files and using the sampling comparison in \cref{app:laws} gives
\[
 \Pr_P\{\hat A_n<A_{\max}(P)-\tau\}
 \le\delta+\Pr\{A(P_\zeta)<A_{\max}(P)-\tau\}+\binom n2/N .
\]
The last term bounds the probability of a repeated row index. Let $N\to\infty$ and then $\tau\downarrow0$, using continuity from below.
\end{proof}

For example, split a continuous input into two equally likely cells with constant risks $0.16$ and $0.32$ within them. With one decision the true loss is zero, yet a distribution-free upper bound must be at least $0.352$ with probability at least $1-\delta$.

\section{Numerical checks and cascade experiments}\label{app:numerics}

On OVERRULING we sample full trajectories with replacement from the uniform distribution on the recorded requests. We can therefore compute population costs and check safety exactly. Larger samples contain no new inputs. We used Python 3.11.8, NumPy 1.26.4, SciPy 1.14.1 and scikit-learn 1.6.0.

\subsection{The timestamp experiment}\label{exp:timestamp}
Code the first answer as $0$, with $Y=1$ for an error. The first model reports high confidence with probability $0.6$ and low confidence otherwise. The corresponding error rates are $0.1$ and $0.5$. Until the label is revealed, each subsequent call independently reveals it with probability $0.3$. Otherwise the model keeps the answer and signals agreement with probability $0.75$ if correct and $0.25$ if wrong, signaling disagreement otherwise. The signals are independent given correctness. Once revealed, $Y$ remains the answer.

Each further call costs one unit and deferral costs four. Set $\alpha=0.15$, $\gamma=0.7$ and $\delta=0.05$. The posterior odds of error are powers of three until revelation. Grouping by these odds, with a separate value for revelation, gives $\mm=(2,4,5)$ and $23{,}328$ rules. On the $28$ trajectory types we checked \cref{ass:S} to within $4\times10^{-16}$. The summary ignores any independent continuous timestamp. A policy can simulate one, so all three settings in \cref{tab:glance} have the same optimum $V=6908/10995$.

\paragraph{Checking the costs in \cref{sec:intro}.}
For each setting we give a feasible plan and a price at which the minimum adjusted cost equals the cost of that plan. This proves optimality without rounding the probabilities. Set the coverage price to zero. For error price $\lambda$, write $D_j(p)$ for the minimum remaining adjusted cost when the current error probability is $p$ and $j$ calls remain. Before any timestamp, the alternatives are answering, deferring and paying for one more call.

Given no revelation, let $a$ be the probability of an agreement signal. Bayes' rule gives the error probabilities $p_+$ and $p_-$ after agreement and disagreement,
\[
 a=0.75(1-p)+0.25p,\qquad p_+=\frac{0.25p}{a},\qquad
 p_-=\frac{0.75p}{1-a}.
\]
If the call reveals the label, answering immediately incurs adjusted cost $-\lambda\alpha$. Thus $D_0(p)=\min\{4,\lambda(p-\alpha)\}$ and, until foresight becomes available,
\[
 D_j(p)=\min\big\{4,\lambda(p-\alpha),
  1-0.3\lambda\alpha+0.7[aD_{j-1}(p_+)+(1-a)D_{j-1}(p_-)]\big\}.
\]
At the stage where the timestamp first appears, replace the recursion by the cost with foresight. A correct answer is accepted at once. On an error the plan can accept or defer at cost $u=\min\{4,\lambda(1-\alpha)\}$, or pay for the first call that resolves the error. Its cost before seeing those outcomes averages to
\[
 D_j(p)=-(1-p)\lambda\alpha+
 p\left[0.7^j u+\sum_{i=1}^j 0.3(0.7)^{i-1}\min\{u,i-\lambda\alpha\}\right].
\]
The lower bound is $0.6D_2(0.1)+0.4D_2(0.5)$, or $D_2(0.26)$ if the first confidence flag is hidden.

\paragraph{No timestamp.}
All $30$ histories can recur. An optimal policy accepts high-confidence answers and orders the second call on a fraction $1760/2199$ of low-confidence requests. A disagreement triggers the third call, with deferral only after two disagreements. To check feasibility, condition on the first answer being correct or wrong. The probabilities of disagreement without revelation are $v_0=0.7(0.25)$ and $v_1=0.7(0.75)$, respectively. Given that the policy orders the second call and the initial error indicator is $i$, the expected cost is $1+v_i+4v_i^2$ and the deferral probability is $v_i^2$. A wrong answer requires an initial error followed by agreement without revelation, either immediately or after one unresolved disagreement. Thus
\[
 P(W=1\mid \text{second call},E_0=i)
 =i\big[(0.7-v_i)+v_i(0.7-v_i)\big]=i(0.7-v_i)(1+v_i).
\]
The factor $0.7-v_i$ excludes the $0.3$ probability of learning the true label. Averaging gives risk $\alpha$, coverage above $\gamma$ and cost $6908/10995$, matching the recursion at $\lambda=12560/2199$.

Hiding the confidence flag gives initial error probability $0.26$. The same calculation with initial call probability $88000/141171$ gives cost $723052/705855$, matching the bound at $\lambda=1314640/141171$. A cost $x$ corresponds to $\usd10{,}000\,x/V$ per million requests.

\paragraph{Timestamp with model 2.}
Accept high-confidence answers and call model 2 on all low-confidence requests. On that branch the plan now knows whether model 3 would correct an outstanding error. Calling it on precisely those requests costs $0.4(0.5)(0.7)(0.3)=0.042$ per request on average. The remaining error mass is $0.6(0.1)+0.4(0.5)(0.7)^2=0.158$. Defer on mass $x=(0.158-\alpha)/(1-\alpha)$ of unresolved low-confidence errors. Then $(0.158-x)/(1-x)=\alpha$ and coverage is $1-x>\gamma$. The cost $0.4+0.042+4x=4077/8500$ matches the recursion at $\lambda=80/17$.

\paragraph{Timestamp with model 1.}
Correct all $0.26(0.3)=0.078$ errors per request that model 2 can resolve. Model 3 could correct a further $0.26(0.7)(0.3)=0.0546$. Correcting just $0.26-0.078-\alpha=0.032$ of the total mass suffices, with full coverage. The cost $0.078+2(0.032)=0.142$ matches the foresight formula at $\lambda=2$.

\begin{table}[!htbp]
\centering\small
\setlength{\tabcolsep}{4pt}
\begin{tabular*}{\linewidth}{@{\extracolsep{\fill}}llccccc@{}}
\toprule
Timestamp & Quantity & Target & $n=2\cdot10^4$ & $2\cdot10^5$ & $2\cdot10^6$ & $2\cdot10^7$ \\
\midrule
After model 1 & Tree $\Ltr$ & $0.142$ & 0.061 & 0.116 & 0.134 & 0.139 \\
After model 2 & Tree $\Ltr$ & $0.480$ & 0.374 & 0.445 & 0.469 & 0.476 \\
Never & Tree $\Ltr$ & $0.628$ & 0.511 & 0.591 & 0.616 & 0.625 \\
\midrule
Any setting & Summary $L_n$ & $0.628$ & 0.404 & 0.557 & 0.606 & 0.621 \\
& Summary $J(\hat\pi)$ & & 0.740 & 0.663 & 0.639 & 0.632 \\
& Summary $U_n$ & & 0.855 & 0.700 & 0.651 & 0.635 \\
\bottomrule
\end{tabular*}
\caption{Means over $100$ replications per size. The tree targets $\Vpc$ (seed $20261216$). Summary enumeration (\cref{thm:upper}) targets $V$. It ignores the timestamp and reuses the same runs across settings (seed $2027$). No lower bound exceeded its target. Enumeration always returned a safe policy with $J(\hat\pi)\le U_n$.}
\label{tab:atoms}
\end{table}

\paragraph{A policy with slack.}
Without a timestamp, the optimal policy has zero risk slack. Its conditional risk slacks are $0.05$ at high confidence and $-0.075$ at low confidence. Moving probability mass $\eta$ from the first group to the second while keeping both conditional laws fixed makes the policy unsafe. The $n$-sample law changes by at most $n\eta$ in total variation, so a distribution-free $\delta$-valid safety test passes the policy under the original law with probability at most $\delta+n\eta$. Let $\eta\downarrow0$ \citep[Corollary~D.1]{wu2026certified}.

Raising the second-call probability on low-confidence requests from $1760/2199$ to $0.85$ gives slacks $0.00682$ and $0.24794$ and an actual gap of \usd620 per million. We used the safety test and cost upper bound from \cref{app:given} and computed $L_n$ by \cref{thm:upper} over all $23{,}328$ rules at failure level $\delta/2$. In $100$ runs each at $2$ million and then $20$ million requests (NumPy default generator, seed $20261228$), the optimal policy never passed the safety test and the modified policy always passed. Its mean reported bound fell from \usd1,100 to \usd772 (range \usd755--\usd789 at $20$ million).

\paragraph{Delayed confidence.}
In the no-timestamp system, add an independent mask bit with probability $0.01$ to the full input. A summary shows the confidence flag unless masked, and restores the entire observed history after the second call. In the masked cell, let $p$ be the probability of high confidence. The mean absolute difference between the two error predictions is $2p(1-p)$ times the difference in group error rates in absolute value. The mean total variation distance for the next signal is $2p(1-p)$, since that signal identifies the group. Each term is at most $1/2$. All other cells contribute zero, so $A/2\le0.005$ regardless of the two error rates. Here $p=0.6$ and $A/2=0.00336$. The procedure uses only the design bound.

For $0\le r\le0.005$, answer on all masked cases and all high-confidence cases. On visible low-confidence cases use initial call probability $(1760/2199)(1-r/0.11)/0.99$, with the same continuation rule as above. This multiplies the overall call probability within the low-confidence group by $1-r/0.11$. Since always answering gives $G_1=-0.11$, linearity gives $G_1=-r$ and coverage above $\gamma$. The cost is $V-(12560/2199)r$. The full-history price $12560/2199$ gives the same lower bound on $V_\chi(r)$. Thus the summary violates \cref{ass:S} but preserves the optimum at $r=0$.

We sampled multinomial counts on the $56$ full trajectories for $100$ independent runs of $20$ million requests (NumPy default generator, seed $20270103$). The summary history counts are $(3,16,40)$. We used the two programs in \cref{thm:price} with $B=6$, $M=3^{19}2^{40}$ and $e_n=0.00115528\ldots$. At each history the action probabilities including reach sum to the parent's probability of continuing, or one at the root. We checked the objective against the dual by backward induction and evaluated each return on the exact population. Mean $L_n,J,U_n$ were $0.58631,0.63498,0.64193$. All bounds and both safety constraints held in all runs. Calling on every visible low-confidence case with the same later rule gives slacks $0.02606$ and $0.23936$, both above $2e_n$.

\subsection{OVERRULING and access to the input}\label{exp:overruling}
For OVERRULING \citep[Section~4.1]{zheng2021casehold} we pooled the training and test splits from \href{https://github.com/stanford-futuredata/FrugalGPT/releases/tag/0.0.1}{FrugalGPT release~0.0.1} \citep{chen2024frugalgpt}, each with $1{,}080$ distinct prompts and answers from all $12$ models. We scored the first word, ignoring case and surrounding punctuation. Anything other than yes or no counts as an error. We chose the least expensive model, the most accurate at an intermediate fee and the most accurate overall. GPT-J 6B, \mbox{text-davinci-002} and GPT-4 err on $48.61\%$, $5.14\%$ and $4.95\%$ of requests. We exclude the common first call. In units of the mean GPT-4 fee (\usd8{,}946.75 per million), we fix subsequent call fees at $c=0.65564$ (rounded) and $d=1$ and review at $h=10$. We set $\alpha=0.1$, $\gamma=0.7$ and $\delta=0.05$. Model and fee selection on these records makes results on the pooled data descriptive. Confidence guarantees apply to fresh samples with the design fixed.

\paragraph{The full-history optimum.}
At most $216$ wrong autonomous answers are allowed in expectation, even with full coverage. Of the $1{,}050$ first-answer errors, at least $834$ must therefore be avoided in expectation, each costing at least $\min(c,h)=c$. The second model corrects $1{,}040$ of them. Each input identifies a record, so a policy can store any $834$ correctable inputs, use the second answer on those alone and otherwise use the first. This gives full coverage at exactly $10\%$ risk, attaining $V(P)=834c/2160$ or \usd2,264.87 per million. Compared with the summary optimum of \usd5,209.92 below, access to the raw input text saves \usd2,945.05 (\cref{fig:input-costs}). The lookup relies on this empirical population.

\paragraph{How much does the summary hide?}
The sentence determines the first error and the first agreement indicator on this population. Their respective probabilities are $p=1050/2160$ and $u=1019/2160$. The first summary is constant. The initial error term of $A$ is $2p(1-p)$ and the initial transition term is $2u(1-u)$. Thus $A/2\ge p(1-p)+u(1-u)>0.499$. Answering immediately costs zero and has risk slack $\alpha-p>-0.387$ at full coverage. It is feasible for the relaxed comparison at $r=A/2$, so $V_\chi(A/2)=0$. The two specialized methods in \cref{tab:certcost} use the same fees but restrict the comparison to policies with the same signals.

\subsection{Certificates and paired sampling on OVERRULING}\label{exp:fixed}

The first five of the seven methods in \cref{tab:certcost} mix rules as in CROS \citep[Section~3.4]{wu2026safe}. For each rule we bound the errors in cost and both safety slacks. Hoeffding enumeration \citep{hoeffding1963} covers $186{,}624$ rules. Grouped Hoeffding identifies rules differing only after stopping, leaving $1{,}444$ behaviors. Risk-only Bernstein keeps this grouping and uses empirical Bernstein for risk slack. All-Bernstein extends it to cost and coverage \citep[Corollary~5]{maurer2009empirical}. These four use the cost range $[0,B]$ and minimize empirical cost among mixtures certified safe. Rule-specific ranges minimizes an empirical Bernstein upper bound with each rule's own range.

All seven methods know the fees. The last two also know the expected cost of every policy they can return. Each consults the second model with a fixed probability independent of the request. We derive their common lower bound below.

\begin{table}[!htbp]
\centering\small
\setlength{\tabcolsep}{2.5pt}
\begin{tabular*}{\linewidth}{@{\extracolsep{\fill}}lrrrrrrr@{}}
\toprule
& \multicolumn{6}{c}{Original 2,160 records} & Paired samples\\
\cmidrule(lr){2-7}\cmidrule(l){8-8}
Method & Risk & Policy & Upper bound & Actual & Lower bound & Reported & First size with\\
& radius & cost & excess & gap & shortfall & bound & 95\% success\\
\midrule
Hoeffding enumeration & 6.26 & 17,290 & 6,527 & 12,080 & 5,210 & 23,817 & 500,000\\
Grouped Hoeffding & 5.28 & 7,593 & 5,510 & 2,384 & 5,210 & 13,104 & 400,000\\
Risk-only Bernstein & 3.78 & 5,729 & 5,510 & 519 & 5,210 & 11,240 & 400,000\\
All-Bernstein & 3.78 & 5,729 & 1,438 & 519 & 2,035 & 3,992 & 20,000\\
Rule-specific ranges & 3.78 & 5,729 & 0 & 519 & 1,971 & 2,491 & 10,000\\
\addlinespace[3pt]
Always second & 1.28 & 5,866 & 0 & 656 & 192 & 848 & 1,500\\
Two-stage mixture & 1.28 & 5,398 & 0 & 188 & 192 & 380 & 750\\
\bottomrule
\end{tabular*}
\caption{OVERRULING, dollars per million requests. The reported bound adds the overestimate of policy cost, actual possible savings and underestimate of the optimum. The risk radius is the error allowance for Always second in percentage points.}
\label{tab:certcost}
\end{table}

\paragraph{Full coverage and the risk test.}
GPT-J always gives an allowed label, so the first observed bit is constant. At full coverage the policy can take this answer or consult the second model. After that call, the policy sees only agreement or disagreement. Accepting the second answer makes $10$ errors on the $1{,}019$ agreements and $101$ on the $1{,}141$ disagreements. Taking the third instead gives $31$ and $76$ errors. Randomization cannot beat the smaller count within either group. Thus $86$ errors are unavoidable and the largest feasible risk slack at full coverage is $0.1-86/2160=0.060185\ldots$. The Hoeffding radius $0.062591$ barely fits the unrestricted empirical margin $0.062639$, forcing deferrals.

The resulting policy defers on $3.02\%$ of requests. Grouping reduces the required slack to $5.28$ percentage points, allowing full automation but excluding Always second. GPT-4 use drops from $97.45\%$ to $19.31\%$. Always second has $4.86$ points of slack, enough for the Bernstein correction of $3.78$ points. The mixture selected by all three Bernstein methods on the original records has a risk correction of $3.85$ points.

\paragraph{How sampling error enters the comparison.}\label{exp:eb}
Split $\delta$ equally among rules in \cref{prop:widths}. Average their radii with the mixture weights. For deployment, each empirical slack must cover its radius. Add the cost radius to empirical cost, capped at $B=c+d+h$. For competitors, relax each constraint by its radius and minimize empirical cost minus its radius, with a floor of zero. For Rule-specific ranges, include unseen branches.

Fixing $1{,}444$ rules and empirical Bernstein for risk, we varied cost and coverage bounds independently between Hoeffding and empirical Bernstein. All four give an actual gap of \usd519 on the records. Coverage never binds. Both selected rules have constant cost, so Bernstein cuts the cost radius from \usd5,510 to \usd1,438.

\paragraph{Fixed fees.}
Let $E_0,E_1$ indicate errors in the first two answers. Let $F$ indicate that the first answer is an allowed label and $G$ that the two answers agree. The policy observes only $F$ at stage zero and $(F,G)$ at stage one. Later signals are unrestricted. The second call costs $c>0$, continuing beyond it costs at least $d>0$, and deferral adds $h>0$ at any stage.

For a fixed model pair, use seven one-sided Clopper--Pearson limits with tail probability $\delta/7$ each. With probability at least $1-\delta$, for $i,g\in\{0,1\}$,
\[
\begin{aligned}
 p_-&\le P(F=1), &P(E_i=1)&\le u_i,\\
 \ell_i&\le P(E_i=1\mid F=1), \qquad & P(E_1=1\mid F=1,G=g)&\le b_g .
\end{aligned}
\]
The union bound applies since each conditional error count is binomial given its group size. Impose conditions only for groups of positive probability and use $[0,1]$ for empty samples. Set $m_+=\max_g b_g$ and $V_\chi=V_\chi(0)$.

\begin{proposition}[A certificate with fixed call fees]\label{prop:earlyprice}
On this event every safe policy using the indicated signals has cost at least
\begin{equation}\label{eq:earlyprice}
 L_\chi=\max_{\lambda\ge0,\ \lambda m_+\le\min(d,h)}
 \left\{p_-\min\{\lambda\ell_0,c+\lambda\ell_1,h\}-\lambda\alpha\right\}.
\end{equation}
Choose the largest $q\in[0,1]$ satisfying $qu_0+(1-q)u_1\le\alpha$. If no such $q$ exists, decline to return a policy. Otherwise flip an independent coin on each request and answer with the first prediction with probability $q$ and the second with probability $1-q$. This policy is safe, covers every request and has expected cost $U=c(1-q)$. This gives the gap bound $U-L_\chi$ relative to $V_\chi$. In \cref{sec:llm} these two cost bounds are denoted $U_n$ and $L_n$.
\end{proposition}

\begin{proof}
Safety gives $\E W\le\alpha\E D\le\alpha$, hence $J\ge\E(K+\lambda W)-\lambda\alpha$. On $F=1$, if the policy continues, accepting the second answer incurs an expected penalty at most $\lambda m_+$ in either agreement group. Even a perfect third answer or deferral would cost at least $\min(d,h)$ in fees alone. Thus accepting the second answer minimizes the expected remaining penalized cost. The policy reaches this stage using only $F$ and private randomness, so averaging over $G$ gives conditional cost including the call fee of at least $c+\lambda\ell_1$.

On $F=1$ the other first-stage actions cost at least $\lambda\ell_0$ for answering and $h$ for deferral. Take the minimum, weight by $p_-$ and use nonnegativity on $F=0$. Subtracting $\lambda\alpha$ and maximizing proves \eqref{eq:earlyprice} on the same event. The independent coin gives risk at most $qu_0+(1-q)u_1$ and expected cost $c(1-q)$.
\end{proof}

To compute \eqref{eq:earlyprice}, intersect the three lines inside the minimum in pairs. Evaluate the objective at each intersection in the allowed interval and at its endpoints. It is affine between successive intersections. If $m_+=0$, the interval has no finite upper endpoint, but the minimum is at most $h$, so the objective tends to $-\infty$ as $\lambda$ grows. For the deployment rule, $q=1$ is admissible if $u_0\le\alpha$. Otherwise a feasible mixture requires $u_1\le\alpha$ and the largest feasible $q$ is $(\alpha-u_1)/(u_0-u_1)$.

\paragraph{Sharpness on the records.}
Here $F=1$ always. At the population probabilities $p_0=1050/2160$ and $p_1=111/2160$ of the two errors, the price $\lambda=c/(p_0-p_1)$ ties the first two actions below $h$. It is admissible since $\lambda\max(10/1019,101/1141)\approx0.134<d$. Thus $V_\chi\ge\lambda(p_0-\alpha)=834c/939$, or \usd5,209.92 per million, even with a perfect third model. Taking the first answer with probability $105/939$ and the second otherwise attains this value at risk $\alpha$.

\begin{figure}[!ht]
\centering
\begin{minipage}[t]{.468\linewidth}
\centering
\includegraphics[width=\linewidth]{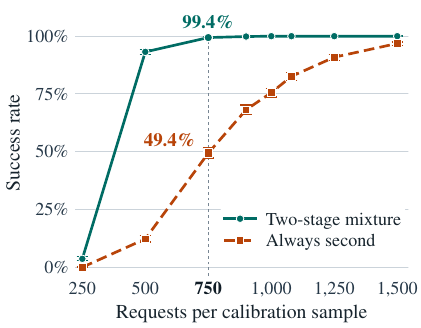}
\caption[Certification success by sample size.]{Certification success by sample size. Rates before verification use 2,000 samples per size with pointwise 95\% Wilson intervals.}
\label{fig:exp-paired}
\end{minipage}\hfill%
\begin{minipage}[t]{.500\linewidth}
\centering
\includegraphics[width=\linewidth]{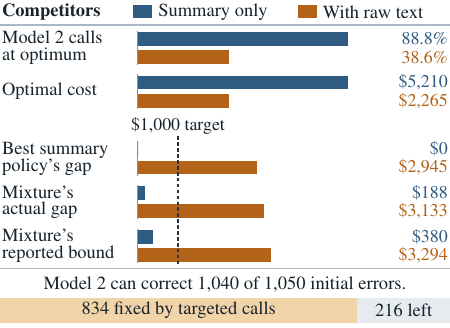}
\caption[The value of raw input text.]{The value of raw input text. On the 2,160 records the mixture costs \usd5,398 in both cases. All amounts are per million requests.}
\label{fig:input-costs}
\end{minipage}
\end{figure}

Using confidence limits gives $q=0.07984$ and a cost of \usd5,397.54. Relative to the sample error, the risk correction is the corresponding weighted average of the two upper-limit corrections, $1.39$ percentage points versus $1.28$ for Always second. Of the \usd3,611.84 reduction from All-Bernstein in the reported bound, tighter upper and lower bounds contribute \usd1,437.59 and \usd1,842.48, or $90.8\%$ combined. For raw-text competitors, $P(F=1,E_0=1)\ge p_-\ell_0$ on the same event. Avoiding each error costs at least $\min(c,h)$, giving $V(P)\ge\min(c,h)[p_-\ell_0-\alpha]_+$. This gives \usd2,103.09 per million and hence the reported bound of \usd3,294 in \cref{fig:input-costs}.

\paragraph{Paired design.}
At each of $22$ sizes from $250$ to $10^6$ we drew $2{,}000$ independent samples (seed $8462173$). The two fixed-fee methods share $L_\chi$. Always second fixes $q=0$ and requires $u_1\le\alpha$. The mixture maximizes $q$ as in \cref{prop:earlyprice}. We added Grouped Hoeffding, All-Bernstein and Rule-specific ranges after inspecting the data, matching all $44{,}000$ samples to the original draws. When a first-bit value is absent there are only $38$ distinct plans on the observed branch. For Rule-specific ranges we keep the completion with the narrowest cost range for deployment and the widest for competitors. We checked both optima against full enumeration on the records and the first draw at each size. The confidence calculation still covers $1{,}444$ rules for each grouped method.

\begin{table}[!ht]
\centering
\small
\setlength{\tabcolsep}{3pt}
\begin{tabular*}{\linewidth}{@{\extracolsep{\fill}}lrrrrrr@{}}
\toprule
& \multicolumn{2}{c}{Previous grid point} & \multicolumn{4}{c}{First point with at least $95\%$ success}\\
\cmidrule(lr){2-3}\cmidrule(lr){4-7}
Method & $n$ & Success & $n$ & Success & Verified & Lower limit\\
\midrule
Hoeffding enumeration & 400,000 & 0.00 & 500,000 & 100.00 & 100.00 & 99.58\\
Grouped Hoeffding & 300,000 & 0.00 & 400,000 & 100.00 & 100.00 & 99.58\\
Risk-only Bernstein & 300,000 & 2.05 & 400,000 & 100.00 & 100.00 & 99.58\\
All-Bernstein & 10,000 & 0.00 & 20,000 & 100.00 & 100.00 & 99.58\\
Rule-specific ranges & 5,000 & 0.00 & 10,000 & 100.00 & 100.00 & 99.58\\
Always second & 1,250 & 90.90 & 1,500 & 96.85 & 96.80 & 95.25\\
Two-stage mixture & 500 & 93.20 & 750 & 99.40 & 99.30 & 98.53\\
\bottomrule
\end{tabular*}
\caption{OVERRULING. Success requires a return with $0\le U_n-L_n\le{}$\usd1{,}000 per million. Verified success also requires safety and correct bounds on the empirical population. Percentages include all $2{,}000$ samples. The last column bounds the success probability from below.}
\label{tab:ovr-calibration}
\end{table}

We average over private randomness when checking costs and safety. A refusal or a negative bound counts as failure. For \cref{tab:ovr-calibration} we retained the original one-sided Clopper--Pearson correction $0.05/(10\cdot22)$ over ten methods and 22 sizes, including three auxiliary controls. The first tested size reaching $95\%$ is unchanged for all seven methods if we use either the lower limits or verified success rates. These limits control Monte Carlo error for fixed methods. They do not cover choosing a method after calibration.

\paragraph{Paired checks.}
At $n=20{,}000$, Risk-only Bernstein and All-Bernstein matched in cost, risk and coverage on every paired draw, yet their mean reported bounds were \usd3,905 and \usd594. No enumeration method succeeded on any draw at the eight sizes in \cref{fig:exp-paired}.

At $n=750$, Always second and the mixture had $988$ and $1{,}988$ successes. Two mixtures were unsafe, leaving $1{,}986$ verified successes. Across $44{,}000$ draws, the mixture returned $43{,}072$ policies, $22$ unsafe and another $9$ with $L_\chi>V_\chi$. Two lower bounds also failed on refusals. No upper bound understated cost.


\section{Certifying policies on continuous representations}\label{app:continuous}

At each stage the encoder can use the input and all model outputs observed so far. Fix the encoders and candidate rules before calibration, conditioning on any independent training data. We first study the consequences of hiding a feature from a threshold rule. We then give a uniform bound for rules on general representations.

\subsection{Which errors can a score hide?}\label{app:score}

Suppose $H=0$ and $\cdef=B>0$. Let $Z_0$ be a real score computed from $S_0$. Write $E=\1\{\hat Y_0\ne Y\}$, $\eta=P(E=1\mid S_0)$ and $q=q(Z_0)=\E[\eta\mid Z_0]$. The class $\cF$ consists of rules that answer below a cutoff on $Z_0$ and defer above it. Include both tie conventions and both constant rules. Mixing the conventions allows randomization at a tie \citep{franc2023optimal}. Write $b_*$ for the smallest allowance in \eqref{eq:priced} at $a=0$.

\begin{proposition}[Risk allowance for threshold rules]\label{prop:thresholdbudget}
If $q$ has a nondecreasing version, then
\begin{equation}\label{eq:thresholdbudget}
 b_*=\sup_{t>\alpha}\big\{\E([t-\eta]_+)-\E([t-q]_+)\big\}
 \le \tfrac12\E\abs{\eta-q}.
\end{equation}
It is zero exactly when $[\eta-\alpha]_+=[q-\alpha]_+$ almost surely. For every distribution, the simultaneous event in \cref{thm:upper} has probability at least $1-\delta$ for $e=\sqrt{\log(6/\delta)/(2n)}$.
\end{proposition}

\begin{proof}
At a positive error price $\lambda$, answering instead of deferring saves $B+\mu-\lambda(\eta-\alpha)$ in conditional adjusted cost. Thus, for $t=\alpha+(B+\mu)/\lambda$, the best full-history rule saves $\lambda[t-\eta]_+$ relative to deferral. With only the score, replace $\eta$ by $q$. Monotonicity makes the optimal action a threshold rule. Every $t>\alpha$ arises at $\mu=0$, and at $\lambda=0$ both classes can always answer. Taking expectations and dividing the difference by $\lambda$ proves the formula. Since $\E\eta=\E q$, the identity $[x]_+=(x+|x|)/2$ gives the upper bound. For $\alpha<t<1$, the difference at $t$ is the normalized grouping regret of \citet[full version, Appendix~B.7, Lemma~B.9]{perez2025grouping}, averaged over scores.

Equivalently, the difference at $t$ is $\E([\eta-t]_+)-\E([q-t]_+)\ge0$ by conditional Jensen. If $b_*=0$, integrating over $[\alpha,1]$ gives $\E X^2=\E X_q^2$ for $X=[\eta-\alpha]_+$ and $X_q=[q-\alpha]_+$. Since $\E[X\mid Z_0]\ge X_q\ge0$, we have $\E[XX_q]\ge\E X_q^2$ and hence $\E(X-X_q)^2=0$. Conversely, equality of these positive parts makes every difference zero.

For the statistical claim, apply the Dvoretzky--Kiefer--Wolfowitz inequality \citep{dvoretzky1956,massart1990} to $Z_0$ and two modified scores \citep[cf.][Appendix~G.5]{cieslak2026choice}. Map scores increasingly into $(0,1)$ and use a sentinel $2$ on correct predictions for one modification and on errors for the other. Below the sentinel, these distribution functions track answering, answering incorrectly and answering correctly. Left limits include strict cutoffs. All deviations are at most $e$ except with probability $6\exp(-2ne^2)=\delta$. Coverage determines cost, and $G_1$ weights incorrect and correct answer probabilities by $\alpha-1$ and $\alpha$, whose absolute values sum to one.
\end{proof}

\paragraph{A bound from observed errors.}
For $Z_0\in[0,1]$, the mean squared error $\E[(E-Z_0)^2]$ (Brier score, \citealp{brier1950}) bounds $b_*$ even without monotonicity. At $\lambda>0$ put $t=\alpha+(B+\mu)/\lambda$. For $t<1$, choose the cutoff $\sqrt{tU}$ with $U$ independent and uniform on $[0,1]$. This mixture answers with probability $p=[1-z^2/t]_+$ at score $z$. Its excess adjusted cost over a plan that sees $E$ and acts optimally bounds $g_{\cF}-g_{\mathrm{full}}$ from above. Dividing by $\lambda$, the excess is $t(1-p)\le z^2$ on correct answers and $(1-t)p\le(1-z)^2$ on errors, since $t(1-z)^2-(1-t)(t-z^2)=(t-z)^2$. For $t\ge1$ or $\lambda=0$, always answering is optimal. Thus $b_*\le\E[(E-Z_0)^2]$. Fix $0<\delta_b<\delta$ in advance. By Hoeffding, the sample mean of the squared errors plus $\sqrt{\log(1/\delta_b)/(2n)}$ covers $b_*$ with probability at least $1-\delta_b$. Use $\delta-\delta_b$ in \cref{thm:upper}.

\paragraph{Checking the three systems in \cref{sec:summary}.}
Fix the proposed binary answer. Let $Z_0$ be uniform on $[0,1/4]$ and draw $I$ given $Z_0=z$ with probability $z$ of one. With $B=\cdef=1$, $\alpha=0.1$ and $\gamma=0.7$, set the conditional error probabilities to
\[
 P(E=1\mid Z_0=z,I)=
 \begin{cases}
 z &\text{in A},\\
 z+(I-z)[\alpha-z]_+/(1-z) &\text{in B},\\
 I &\text{in C}.
 \end{cases}
\]
Draw $E$ with this probability and set the label accordingly. Each trajectory then carries exactly $(Z_0,I,E)$. All three systems share the laws of $(Z_0,I)$ and $(Z_0,E)$, with $q(z)=z$. They differ in how the bit and the error vary together.

In B the two risks at $z<\alpha$ are $z(1-\alpha)/(1-z)$ and $\alpha$. At $z\ge\alpha$ both are $z$. Thus $[\eta-\alpha]_+=[Z_0-\alpha]_+$ in A and B, giving $b_*=0$. In C, $\eta=E$ is binary with mean $1/8$. For $t\in[\alpha,1]$, the full input gives gain $\E([t-\eta]_+)=7t/8$. The score alone gives $4\int_0^{1/4}[t-z]_+\,dz$. Subtracting yields
\[
 \E([t-\eta]_+)-\E([t-q]_+)
 =\begin{cases}
 7t/8-2t^2,&\alpha\le t<1/4,\\
 (1-t)/8,&1/4\le t\le1.
 \end{cases}
\]
The maximum is $b_*=49/512$ at $t=7/32$. This maximization tests the loss across all prices in \eqref{eq:priced}. The change in the cost of meeting a particular risk and coverage requirement is a different quantity.

At fixed coverage $r$, answering the lowest fraction $r$ of scores minimizes errors among score rules, since exchanging a higher score for a lower one reduces expected error. Its selective risk is $r/8$, giving optimal coverage $0.8$ and cost $1/5$ in all three systems. In A and B this rule also minimizes the full-history adjusted cost at $(\lambda,\mu)=(10,0)$, where $t=0.2$. Its risk slack is zero, so the adjusted cost equals the operating cost and proves full-history optimality. In C the bit reveals $E$. Deferring a fraction $x$ leaves at least $1/8-x$ errors per request. Thus $1/8-x\le0.1(1-x)$ requires $x\ge1/36$, attained by deferring only on errors, with coverage $35/36$.

A plan that sees the label can attain the cost $1/36$ in each system. Since $Z_0$ is continuous, the initial history has no atoms, even when the bit is included. By \cref{thm:ceiling}, with probability at least $1-\delta$, any distribution-free lower bound is at most $1/36$ even in A and B. By contrast, if the model justifies $b=0$ in A and B, the cutoff answering the lowest $72\%$ has $G_1=0.72(0.1-0.09)=0.0072$ and $G_2=0.02$. The positive margin lets the bound on the gap in \cref{thm:upper} shrink to zero as the sample grows.

At fixed confidence levels, the empirical Brier bound converges almost surely to $\E[Z_0(1-Z_0)]=5/48$ in all three systems. This exceeds the risk slack deficit $1/40$ of always answering. That zero-cost rule eventually qualifies as a competitor almost surely, so $L_n=0$ even in A and B.

\paragraph{Estimating the allowance with group thresholds.}
Suppose $S_0=(Z_0,I)$ with $I\in\{0,1\}$ and let $\eta_i(z)=P(E=1\mid Z_0=z,I=i)$. We compare separate thresholds for the two groups to one common threshold \citep[cf.][]{wang2021split}. For $A_i=\{I=i\}$ and $A_{\mathrm{all}}$ the whole population, define
\[
 H_g(c,t)=\E\big[\1_{A_g}\1\{Z_0\le c\}(t-E)\big],\qquad
 T_g(t)=\sup_c H_g(c,t).
\]
Include strict cutoffs and both constant rules. Empirical versions use denominator $n$ even for one group.

\begin{proposition}[Estimating the risk allowance with two group thresholds]\label{prop:groups}
Let $\cF$ consist of all common threshold rules. Suppose $[\eta_i(z)-\alpha]_+$ has a nondecreasing version in each group. The smallest $b$ in \eqref{eq:priced} at $a=0$ satisfies
\[
 b_*=\sup_{\alpha\le t\le1}\big\{T_0(t)+T_1(t)-T_{\mathrm{all}}(t)\big\}.
\]
Let $\widehat b_*$ be the same expression with $\widehat T_g$ in place of $T_g$. For every $n$ and $\delta_b\in(0,1)$,
\[
 \Pr\!\left(\abs{\widehat b_*-b_*}\le 3u_n\right)\ge1-\delta_b,
 \qquad u_n=\sqrt{\frac{\log(12/\delta_b)}{2n}} .
\]
The upper bound $\widehat b_*+3u_n$ converges almost surely to $b_*$ for fixed $\delta_b$.
\end{proposition}

\begin{proof}
The assumption relaxes within-group monotonicity \citep{okati2023within} by requiring an ordering only above $\alpha$. For $\lambda>0$ and $t=\alpha+(B+\mu)/\lambda$, the adjusted cost is $B+\mu\gamma-\lambda\E[D(t-E)]$. In each group, the set $\{\eta_i(z)<t\}$ is a lower interval up to null sets for $t>\alpha$. Thus separate thresholds attain the best full-history gain. Subtracting the best common gain gives the expression at $t$. Both classes can always answer at $\lambda=0$ or $t\ge1$. All $t>\alpha$ occur at $\mu=0$. The three suprema are $1$-Lipschitz in $t$, so we may include $\alpha$ by continuity.

With $F_{gj}(c)=P(A_g,Z_0\le c,E=j)$ we have $H_g=tF_{g0}-(1-t)F_{g1}$. The sentinel argument of \cref{prop:thresholdbudget} bounds all six empirical distribution errors by $u$ except with probability $12\exp(-2nu^2)$. Thus each $T_g$ has uniform error at most $u$ and the difference at most $3u$. These tails are summable for every fixed $u>0$, giving almost sure convergence.
\end{proof}

The assumption $S_0=(Z_0,I)$ matters. Another feature could reveal every error. To compute $\widehat b_*$, sort scores and group ties. Each prefix with $k$ cases and $j$ errors gives the line $(kt-j)/n$. Check both endpoints and all breakpoints of the three upper envelopes.

To reuse the data in \cref{thm:upper}, also control the distribution of $Z_0$ for coverage and cost. All seven deviations are at most $e=\sqrt{\log(14/\delta)/(2n)}$ with probability at least $1-\delta$. On that event $b=\widehat b_*+3e$ covers $b_*$ and is at most $6e$ in A and B.

\paragraph{Why the ordering matters.}
Even knowing the two marginals conditional on the score does not resolve how the bit predicts errors. In the three systems above, keep $P(I=1\mid Z_0=z)=P(E=1\mid Z_0=z)=z$ fixed. Allow any measurable $h(z)=P(E=1\mid Z_0=z,I=1)$ in $[0,1]$. This determines a law $P_h$ with $\eta_0(z)=z(1-h(z))/(1-z)$.

\begin{proposition}[A limit without within-group ordering]\label{thm:bitlimit}
Fix $n$ and $\delta_b\in(0,1)$. If a statistic $\bar b_n$ from $n$ independent full trajectories satisfies $\Pr_{P_h}(\bar b_n\ge b_*(P_h))\ge1-\delta_b$ for every $h$, then
\[
 \Pr_{P_h}(\bar b_n\ge1/160)\ge1-\delta_b
 \qquad\text{for every }h.
\]
In particular, the bound cannot converge to zero in probability in A or B.
\end{proposition}

\begin{proof}
For any $h$ taking only values zero and one, apply \eqref{eq:thresholdbudget} at $t=1/4$. Since $q(z)=z\le1/4$, the gain is $\E([\eta-1/4]_+)$. Given $z$, its conditional contribution is $[(5z-1)/4]_+$ for $h(z)=0$ and $3z/4$ for $h(z)=1$. The latter is at least the former. The uniform density is four, so every such law has $b_*\ge\int_{1/5}^{1/4}(5z-1)\,dz=1/160$.

For general $h$, partition $[0,1/4]$ into $M$ equal intervals and draw independent uniform variables $U_j$ on $[0,1]$, one per interval \citep[cf.][]{barber2020binary,muller2025models,gopalan2026efficient}. In interval $j$ set $h_U(z)=\1\{U_j\le h(z)\}$ before drawing the sample. Each resulting law preserves both marginals. Given $z$, the probabilities of $(I,E)=(1,1),(1,0),(0,1),(0,0)$ are $zv,z(1-v),z(1-v),1-2z+zv$, respectively, with $v=h_U(z)$. These are affine in $v$. Conditional on scores in distinct intervals, averaging over the independent $U_j$ therefore gives exactly the sample law under $P_h$. The probability of any collision is at most $\binom n2/M$, which also bounds the total variation distance between the two sample laws. Independent randomization of the procedure preserves this bound. Averaging validity under the binary alternatives yields $\Pr_{P_h}(\bar b_n<1/160)\le\delta_b+\binom n2/M$. Send $M$ to infinity with $n$ fixed.
\end{proof}

\subsection{A uniform bound for general decision rules}\label{app:replaygrowth}

Fix the representations and rules before calibration, subject to the countability condition in \cref{app:priceproof}. Let $N$ bound the number of vectors of terminal stages and actions on any $2n$ trajectories. For each rule $f$, let $h_f$ be $K/B$ (zero if $B=0$), $\alpha D-W$ or $D-\gamma$. Jensen's inequality with an independent copy $P_n'$ of the empirical law $P_n$ bounds $\E\exp(u\sup_f(P-P_n)h_f)$ by $\E\exp(u\sup_f(P_n'-P_n)h_f)$ for $u>0$. Swapping paired observations independently with probability $1/2$ preserves the law. Given both samples, each difference becomes an average of independent signs times coefficients in $[-1,1]$. Terminal decisions determine the coefficients. Bounding the maximum of exponentials by their sum over at most $N$ vectors and using $\cosh(x)\le e^{x^2/2}$ gives $Ne^{u^2/(2n)}$. Markov's inequality with $u=ne$ and a union bound over six tails give the event in \cref{thm:upper} for $e=\sqrt{2\log(6N/\delta)/n}$.

\section{Sample sizes for evaluation, certification and learning}\label{app:taskrates}

Use the design class and parameters of \cref{thm:value}. The orders in $m$ in \cref{tab:results} hold at fixed $s,\varepsilon$. Where specified, these parameters may vary with $m$. All sample sizes count independent full trajectories. Recall $d\ge m/4$ from \cref{app:lower}.

\subsection{Evaluation and learning}\label{app:evallearn}
At fixed accuracy and confidence, the worst-case sample size for estimating a fixed policy's cost is $\Theta(1)$ as $m$ grows. Under any distribution, the mean replay cost differs from $J$ by more than $\varepsilon B$ with probability at most $2\exp(-2n\varepsilon^2)$ \citep{hoeffding1963}. Conversely, take two constant inputs with perfect answers and $\cdef=B$. Always answering has the required margin under either point mass. A policy deferring on just one input has costs $0$ and $B$, so zero observations cannot suffice.

For policy learning under \cref{ass:S}, the number of deterministic rules is $M=3^{\sum_{t<H}m_t}2^{m_H}$. By \cref{lem:reduction}, \eqref{eq:priced} holds with $a=b=0$. Both $2e_n\le s$ and $2(1+1/s)e_n\le\varepsilon$ hold when
\[
 n\ge 2\log(6M/\delta)\max\{s^{-2},(1+1/s)^2/\varepsilon^2\}.
\]
Thus \cref{thm:upper} gives a safe policy with the required suboptimality guarantee using $O(m/(s^2\varepsilon^2))$ observations for fixed $\delta$.

For the converse, take $n_0=\lfloor c_{\alpha,\gamma}^2(d+\log 16)/(4s^2\varepsilon^2)\rfloor$ and the design of \cref{app:lower}. For $\varepsilon\le4c_{\alpha,\gamma}$ and large $m$, $n_0\ge(d+\log 16)/(256s^2)$. If the probability of an unsafe return is at least $1/16$ under any law, that law already witnesses failure. Otherwise apply \cref{thm:lower} with failure level $1/16$. Under some law, refusal or a gap of at least
\[
 c_{\alpha,\gamma}\frac Bs\sqrt{\frac{d+\log 16}{n_0}}
\]
has probability at least $1/16$. This threshold is at least $2\varepsilon B$. An algorithm using fewer than $n_0$ observations could discard the extras, so the lower bound holds for all smaller sizes too. Letting the number of cells grow also rules out a single sample size that works for learning without structure.

\subsection{Estimating the optimal cost with unknown transitions}\label{app:treevalue}

We prove the multistage upper bound in \cref{thm:value}. Throughout, $h=s\varepsilon$ and $C$ may change from line to line and depend only on $H,\delta$. We first describe an approximation to the value, then show how to estimate it using independent full trajectories. Its auxiliary draws will never require access to the population. The proof has four parts.
\begin{itemize}[leftmargin=*,topsep=2pt,itemsep=1pt,parsep=0pt]
\item \Cref{lem:ms-kernel,lem:ms-weights,lem:ms-pilot} supply a polynomial kernel, weighted conditional averages and pilot values.
\item \Cref{lem:ms-accuracy} bounds the error of auxiliary values $T_{t,l}$ that approximate $v_t$ at resolution $2^l$.
\item \Cref{lem:ms-size} writes the mean of the finest auxiliary value as a finite sum of integrals over trees and bounds their sizes and coefficients.
\item \Cref{lem:ms-variance} estimates each integral from disjoint blocks of trajectories. The last paragraph chooses the scales.
\end{itemize}

\paragraph{Prices and the recursion.}
Divide all costs by $B$ and use prices in these units. By \cref{lem:reduction,lem:modeldual}, $V(P)/B=\sup_{\theta\ge0}g_{\cF}(\theta)$. A policy with both slacks at least $s$ gives $g_{\cF}(\lambda,\mu)\le1-s(\lambda+\mu)$, while $g_{\cF}(0)\ge0$. Each adjusted cost is $1$-Lipschitz in prices in $\ell_1$, since both slacks have magnitude at most one. So is their infimum. Round both coordinates down to multiples of $\varepsilon/16$ on $\lambda+\mu\le1/s$. The grid has radius $\varepsilon/8$ and size $M\le(1+16/h)^2$.

For this subsection only, multiply costs and prices by $s$ after normalization. Thus $\lambda+\mu\le1$, the mesh is $h/16$, and we maximize $g=\mu\gamma+\E v_0(\chi_0)$ to obtain $sV(P)/B$. Write $c=\cdef/B$ and $c_{t+1}=(\kappa_{t+1}-\kappa_t)/B$ using the original fees. At stage $t$, set $p_i=P(\chi_t=i)$ and $P_i=P(\cdot\mid\chi_t=i)$, ignoring null cells. Write $P_i U$ for the mean of a signal on a fresh trajectory in the cell, including any auxiliary randomness. Then
\[
 \begin{aligned}
 v_t(i)&=F_t(P_i E_t,P_i U),\qquad U=(1+s c_{t+1}+v_{t+1}(\chi_{t+1}))/3,\\
 F_t(x,y)&=\operatorname{clip}_{[-1,1]}\min\{\lambda(x-\alpha)-\mu,sc,3y-1\}.
 \end{aligned}
\]
At $H$ omit continuation. The two signals lie in $[0,1]$. Clipping leaves true values unchanged and keeps all approximations bounded. Each $F_t$ is $3$-Lipschitz in the maximum norm. Write $\|T\|_t^2=\sum_i p_i\E|T(i)|^2$. Averaging a next-stage error conditionally cannot increase its norm, by Jensen and $\sum_i p_i P_i=P$. No nesting of partitions is needed.

\paragraph{Two approximation tools.}
Let $d_j=2^j$ for $0\le j\le L$ and $D=2^L$. The integers $L\ge1$ and $0\le j_0\le L$ and the block sizes $N_j>0$ are arbitrary until the last paragraph, which fixes them before sampling. Always use the same $N_j$ at a given level.

\begin{lemma}[A polynomial kernel with small variance]\label{lem:ms-kernel}
There is an absolute constant $C$ such that for each integer $d\ge1$ some probability kernel $\mathcal K_d$ from $[0,1]$ to $[0,1]$ satisfies, for $0\le x\le1$ and $\tilde x\sim\mathcal K_d(x,\cdot)$,
\begin{equation}\label{eq:multi-kernel}
 \E\tilde x=x,\qquad \operatorname{Var}\tilde x\le Cx/d^2,\qquad
 \mathcal K_d(x,\cdot)=\sum_{k=0}^{2d+1}x^k\nu_k,\qquad
 \sum_k\|\nu_k\|_{\mathrm{TV}}\le e^{Cd},
\end{equation}
for finite signed measures $\nu_k$ on $[0,1]$. Here $\|\cdot\|_{\mathrm{TV}}$ denotes total variation mass.
\end{lemma}

\begin{proof}
Let $\mathcal G_d$ be the positive linear operator of \citet{gavrea1996positive} with values in the polynomials of degree at most $2d+1$. It reproduces affine functions and has second central moment at most $Cx(1-x)/d^2$ \citep[Section~6.3]{gonska2003second}. Let $\eta_0,\ldots,\eta_{d^2}$ be the hat functions on the uniform mesh $u_r=r/d^2$ and put $q_r=\mathcal G_d\eta_r$. The images of the hat functions give nonnegative polynomial probabilities summing to one, since $\mathcal G_d1=1$. Let $\mathcal K_d(x,\cdot)$ put mass $q_r(x)$ at $u_r$. Then $\E f(\tilde x)=(\mathcal G_df_d)(x)$, where $f_d$ is the piecewise linear interpolant of $f$ on the mesh. Affine functions are their own interpolants, so $\E\tilde x=x$. Interpolating $u^2$ adds at most $u/d^2$ pointwise: on a mesh interval the difference is $(u-u_r)(u_{r+1}-u)$, at most $u/d^2$ if $r=0$ and at most $d^{-4}/4\le u/d^2$ otherwise. By positivity,
\[
 \E\tilde x^2\le\mathcal G_d(u^2)(x)+x/d^2\le x^2+Cx(1-x)/d^2+x/d^2 ,
\]
so the moment bounds follow. The shifted Chebyshev coefficients of the vector $(q_r)_r$ have total variation at most two by the cosine integral formula: if $q_r(x)=\sum_k c_{r,k}T_k(2x-1)$, then $\sum_r|c_{r,k}|\le2$ for each $k$ because the $q_r$ are nonnegative and sum to one. The power coefficients of $T_k(2x-1)$ have absolute sum at most $7^k$ by the three-term recurrence. Collecting powers of $x$ gives $\sum_k\|\nu_k\|_{\mathrm{TV}}\le2\sum_{k\le2d+1}7^k\le e^{Cd}$.
\end{proof}

Second, conditional averages can be estimated even when most requested cells are absent. Recall that at stage $t$ we write $p_i=P(\chi_t=i)$ and $P_i=P(\cdot\mid\chi_t=i)$.

\begin{lemma}[Weighted conditional averages]\label{lem:ms-weights}
Fix a stage $t$ and a level $j$ and put $\tau_j=md_j^2/N_j$. Draw a Poisson$(N_j)$ number of independent trajectories. For $X_i$ matches to cell $i$ let $\widehat P_i$ be their empirical law (zero at $X_i=0$). Use the correction \citep[cf.][]{orlitsky2016unseen}
\[
 \widehat Q_{j,i}=w_{X_i}\widehat P_i,\qquad
 w_k=1-\frac{2(-\tau_j)^k k!}{(2k+2)!} .
\]
For every cell with $p_i>0$ and every bounded $f$:
\begin{enumerate}[label=(\roman*),leftmargin=*,nosep]
\item $\E\widehat Q_{j,i}=Q_{j,i}:=a_{j,i}P_i$, where
\[
 r_{j,i}=1-a_{j,i}=e^{-N_jp_i}\frac{2(1-\cos\sqrt{md_j^2p_i})}{md_j^2p_i}\in[0,1]
 \qquad\text{and}\qquad \sum_i p_i r_{j,i}\le\frac4{d_j^2}.
\]
\item The signed measure $\widehat Q_{j,i}$ has total variation mass at most $e^{\tau_j/4}$.
\item $\operatorname{Var}(\widehat Q_{j,i} f)\le 3e^{\tau_j/2}\|f\|_\infty^2/(N_jp_i)$.
\item The measures $\widehat Q_{j,i}$ of different cells of stage $t$ are independent.
\end{enumerate}
\end{lemma}

\begin{proof}
By Poisson splitting the counts $X_i\sim\mathrm{Poisson}(N_jp_i)$ are independent across cells. Given the count, the matches have law $P_i$. This gives (iv) and $\E\widehat Q_{j,i}=(\E w_{X_i})P_i$, because $w_0=0$. Summing the Poisson series with $x=N_jp_i$ gives the displayed formula,
\[
 1-\E w_{X_i}=2e^{-x}\sum_{k\ge0}\frac{(-\tau_jx)^k}{(2k+2)!}
 =e^{-x}\frac{2(1-\cos\sqrt{\tau_jx})}{\tau_jx},\qquad \tau_jx=md_j^2p_i .
\]
The ratio $2(1-\cos y)/y^2$ lies between zero and $\min\{1,4/y^2\}$. Thus $0\le r_{j,i}\le1$ and $p_ir_{j,i}\le4/(md_j^2)$. Summing over at most $m$ cells proves (i). From $(2k+2)!\ge2\cdot4^k(k+1)(k!)^2$ we get $|w_k-1|\le(\tau_j/4)^k/((k+1)k!)\le e^{\tau_j/4}/(k+1)$ and $|w_k|\le e^{\tau_j/4}$ (use $w_0=0$). This is (ii). For (iii), conditioning on $X=X_i$ and centering the conditional mean at $P_i f$ gives
\[
 \operatorname{Var}(\widehat Q_{j,i} f)
 \le \|f\|_\infty^2\left(e^{\tau_j/2}\,\E[\1\{X>0\}/X]+\E(w_X-1)^2\right)
 \le 3e^{\tau_j/2}\|f\|_\infty^2/(N_jp_i).
\]
The ratio is zero at zero and at most $2/(X+1)$, with $\E[1/(X+1)]\le1/(N_jp_i)$.
\end{proof}

\noindent We suppress $i$ below and write $Q_j$, $a_j$ and $r_j$.

\paragraph{Localizing the coarsest level.}
Fix $b=d_{j_0}\le D$. For each price, work backwards to compute pilot values $\bar v_t=F_t(\bar y^{\mathrm{err}},\bar y^{\mathrm{cont}})$. Each $\bar y_i$ is the within-cell mean of the corresponding signal $U_{j_0}$, either $E_t$ or the continuation signal $(1+sc_{t+1}+\bar v_{t+1}(\chi_{t+1}))/3$ using $\bar v_{t+1}$, with zero for an empty cell. Use a separate batch of $n_0=\lceil mb^2\vartheta\rceil$ trajectories per stage, shared across prices, where $\vartheta=\log(24mM/\delta)$. For count $X_i$ put
\[
 \omega_i=\max\{1/b,\min\{1,\sqrt{\vartheta/(X_i+1)}\}\}.
\]
When $b=1$ skip all pilot batches, set both means to zero and take $\omega_i=1$.

\begin{lemma}[Pilot values]\label{lem:ms-pilot}
Except with probability $\delta/3$, simultaneously over all stages, positive-mass cells, signals and prices,
\begin{equation}\label{eq:multi-pilot}
 |P_iU_{j_0}-\bar y_i|\le\omega_i,\qquad
 \sum_i p_i\omega_i^2\le C/b^2,\qquad
 \|\bar v_t-v_t\|_t\le C/b .
\end{equation}
\end{lemma}

\begin{proof}
For $b=1$ all three claims hold trivially. Otherwise condition on later batches and the current counts. Then $\bar y_i$ averages $X_i$ independent draws of a signal in $[0,1]$ with mean $P_iU_{j_0}$. Hoeffding's inequality costs at most $2e^{-\vartheta}$ per mean with $X_i\ge1$, and radius one always suffices. There are at most $2mM$ means, so the first claim fails with probability at most $4mMe^{-\vartheta}=\delta/6$. The radii are common to all prices and $\E[1/(X_i+1)]\le1/((n_0+1)p_i)$, so $\E\sum_ip_i\omega_i^2\le2/b^2$ at each stage. Markov's inequality and a union bound over stages give the second claim with $C=12(H+1)/\delta$, except with probability $\delta/6$. The last follows backwards by the Lipschitz and averaging bounds, since $|\bar v_t-v_t|(i)\le3\omega_i+P_i|\bar v_{t+1}-v_{t+1}|(\chi_{t+1})$.
\end{proof}

\noindent The estimator evaluates the same polynomial expansion for every pilot sample, without testing \eqref{eq:multi-pilot}. For the analysis, fix a pilot satisfying these bounds.

\paragraph{Coupling adjacent resolutions.}
For each stage $t$, level $j_0\le l\le L$ and cell $i$ we define a law on $[-1,1]$ and write $T_{t,l}(i)$ for a draw from it. These auxiliary values approximate $v_t(i)$. Their laws depend on $P$ only through finitely many unknown numbers in $[0,1]$. Start with the point masses $T_{t,j_0}=\bar v_t$. Work backwards over stages and upwards over levels.

Fix $t$ and $l>j_0$. In either coordinate of $F_t$ write $U_j$ for the signal using $T_{t+1,j}$ in place of $v_{t+1}$, or simply $E_t$. Thus in the continuation coordinate
\[
 U_j=(1+sc_{t+1}+T_{t+1,j}(\chi_{t+1}))/3,\qquad j_0\le j\le l,
\]
where the auxiliary value is drawn given the next cell of the trajectory. Write $U_*$ for the true signal. Set $y_j=Q_jU_j$. We express $y_l$ as a known offset plus a sum of terms $c_\iota(i)x_\iota(i)$ with known coefficients and unknown $x_\iota\in[0,1]$. At level $j_0$ use
\[
 x^\pm=Q_{j_0}\big[(1\pm(U_{j_0}-\bar y_i)/\omega_i)/2\big],\qquad
 y_{j_0}=\bar y_i+\omega_i(x^+-x^-)-\bar y_i r_{j_0}.
\]
Only the integrated quantities $x^\pm$ must lie in $[0,1]$, as guaranteed by \eqref{eq:multi-pilot}. The integrands can have either sign and are bounded by $1+b$ in magnitude. The third term has coefficient $-\bar y_i$ and argument $r_{j_0}$.

For $j>j_0$ evaluate $\Delta_j=U_j-U_{j-1}$ on the \emph{same} trajectory, drawing the two auxiliary child values independently given its next cell. To account for different missing masses, use the identity
\begin{equation}\label{eq:multi-coupling}
 y_j-y_{j-1}=a_{j-1}Q_j\Delta_j+r_{j-1}Q_jU_j-r_jQ_{j-1}U_{j-1},
\end{equation}
which follows from $Q_j=a_jP_i$ and $a_j+r_j=1$. The last two products are themselves admissible $x_\iota$ with coefficients $1,-1$. To split the first, put $u_k=2^{-k}$, $I_k=(u_k/2,u_k]$ for $k<L$ and $I_L=[0,1/D]$. Use
\[
 x_{k,\pm}=a_{j-1}Q_j\big[[\pm\Delta_j]_+\,\1\{|\Delta_j|\in I_k\}/u_k\big],
 \qquad c_{k,\pm}=\pm u_k,\qquad 0\le k\le L .
\]
All these arguments belong to $[0,1]$. Write $\mathcal I_j$ for the set of terms at level $j$. It has three elements at $j_0$ and $2L+4$ at each higher level. Altogether
\begin{equation}\label{eq:multi-sum}
 y_l=\bar y_i+\sum_{j=j_0}^{l}\ \sum_{\iota\in\mathcal I_j}c_\iota(i)\,x_\iota(i).
\end{equation}
Independently replace every $x_\iota$ at level $j$ by a draw $\tilde x_\iota$ from $\mathcal K_{d_l/d_j}(x_\iota(i),\cdot)$ given the current cell. Call the resulting sum $\widetilde y_l$. Apply $F_t$ to the two approximated coordinates to obtain
\[
 T_{t,l}(i)=F_t\big(\widetilde y_l^{\,\mathrm{err}}(i),\widetilde y_l^{\,\mathrm{cont}}(i)\big).
\]
At stage $H$ only the error coordinate is present.

\paragraph{Propagating accuracy.}
Each stage enlarges the error of the next by a factor of order $\sqrt{L+1}$.

\begin{lemma}[Accuracy of the auxiliary values]\label{lem:ms-accuracy}
Given a pilot satisfying \eqref{eq:multi-pilot}, for all stages $t$ and levels $j_0\le l\le L$,
\[
 \|T_{t,l}-v_t\|_t\le A_t/d_l,\qquad\text{where } A_{H+1}=0\ \text{ and }\ A_t=C\sqrt{L+1}\,(1+A_{t+1}).
\]
In particular $|\E T_{0,L}(\chi_0)-\E v_0(\chi_0)|\le(C\sqrt{L+1})^{H+1}/D$.
\end{lemma}

\begin{proof}
At $l=j_0$ this is the last claim of \eqref{eq:multi-pilot}, increasing $C$ to cover the pilot. Fix $l>j_0$ and suppose the bounds hold at $t+1$. The deficit bound and conditional averaging give
\[
 \|y_j-P_iU_*\|_t\le (2+A_{t+1})/d_j ,
\]
since $|y_j-P_iU_*|\le P_i|U_j-U_*|+r_j$ and $\sum_ip_ir_j^2\le4/d_j^2$. Also $\sum_i p_i P_i\Delta_j^2\le C A_{t+1}^2/d_j^2$, by comparison with the same true signal. For the terms $\mathcal I_j$ at each level, including the coarsest, we have
\begin{equation}\label{eq:multi-energy}
 \sum_i p_i\sum_{\iota\in\mathcal I_j} c_\iota(i)^2x_\iota(i)
 \le C(1+A_{t+1})^2/d_j^2 .
\end{equation}
For the coarsest level use $2\omega_i^2+r_{j_0}$ and \eqref{eq:multi-pilot}. The last two products in \eqref{eq:multi-coupling} cost at most $r_{j-1}+r_j$. In the other terms $u_k|\Delta_j|\le2\Delta_j^2$ on $I_k$ for $k<L$, and the last bin contributes at most $2D^{-2}$.

By \eqref{eq:multi-kernel} each draw is unbiased, so $\widetilde y_l$ has mean $y_l$ given the cell by \eqref{eq:multi-sum}. The draws are independent, so their variances add. By \eqref{eq:multi-kernel} and \eqref{eq:multi-energy},
\[
 \|\widetilde y_l-y_l\|_t^2
 \le C\sum_{j=j_0}^l(d_j/d_l)^2
       \sum_i p_i\sum_{\iota\in\mathcal I_j}c_\iota(i)^2x_\iota(i)
 \le C(L+1)(1+A_{t+1})^2/d_l^2 .
\]
Since $F_t$ is $3$-Lipschitz, the first and last displays give $\|T_{t,l}-v_t\|_t\le C\sqrt{L+1}\,(1+A_{t+1})/d_l$. Thus $A_t=C\sqrt{L+1}\,(1+A_{t+1})$ suffices. In particular $A_0\le(C\sqrt{L+1})^{H+1}$ after increasing $C$, and the difference of means at the root is at most $\|T_{0,L}-v_0\|_0$.
\end{proof}

\noindent The auxiliary distributions describe a target expectation. We next eliminate every unknown argument of their kernels.

\paragraph{Size and coefficients of the expansion.}
A \emph{tree} $\mathsf g$ at stage $t$ has finitely many edges $e$ with levels $j(e)\in\{j_0,\ldots,L\}$. Its root $o$ represents cell $\chi(o)=i$. Each other vertex $u$ carries a full trajectory $z_u$. Only vertices at depth $k$ with $t+k\le H$ may have children. A nonroot vertex at depth $k$ needs a cell label $\chi(u)=\chi_{t+k}(z_u)$ only when it has children. Let $\Psi(i,z;\cdot)$ be a known signed measure on an output space, depending measurably on $i$ and $z=(z_v)_{v\ne o}$. The \emph{tree integral} is
\begin{equation}\label{eq:multi-tree}
 I_{\mathsf g,\Psi}(i)=\int\Psi(i,z;\cdot)\prod_{e=(u,v)}Q_{j(e),\chi(u)}(dz_v),
\end{equation}
where we integrate children before parents. For each edge $(u,v)$, the trajectory $z_v$ must match $\chi(u)$ at the parent's stage. No edge requires a match to two cells.

An \emph{expansion} of signed measures $(\mu_i)$ indexed by stage-$t$ cells is a finite indexed family $\cE$ of pairs $(\mathsf g,\Psi)$ with $\mu_i=\sum_{\cE}I_{\mathsf g,\Psi}(i)$ for each positive-mass cell. We count repeated terms separately and identify scalars with measures on a one-point space. Define
\[
 \operatorname{wt}(\mathsf g)=\sum_e d_{j(e)},\qquad
 \operatorname{wt}(\cE)=\max_{\cE}\operatorname{wt}(\mathsf g),\qquad
 \Lambda(\cE)=\max\Big\{1,\ \sum_{\cE}\sup_{i,z}\|\Psi(i,z;\cdot)\|_{\mathrm{TV}}\Big\}.
\]
The supremum over labels precedes the sum. We use five rules for expansions.
\begin{enumerate}[label=(R\arabic*),leftmargin=*,nosep]
\item \emph{Sums.} Take the disjoint union of the index sets. The weight is the larger weight and the coefficient bound is at most the sum of the two bounds.
\item \emph{Products.} For each pair of indices, join the roots and take the product of the measures. This expands $(\mu_i\otimes\mu_i')$. Weights add and $\Lambda$ is at most the product of the two bounds.
\item \emph{Known maps.} Pushing every $\Psi$ forward through a known map, such as $F_t$, cannot increase total variation and leaves the trees unchanged. The map may depend on the cell and the pilot.
\item \emph{Edges.} For $t<H$, let $\cE$ expand $(\mu_{i'})$ at stage $t+1$ and let $|f(i,z,\zeta)|\le\Phi$ for known $f$ and $\Phi\ge1$. Adding an edge of level $j$ above each tree expands
\[
 i\ \mapsto\ Q_{j,i}\Big[\int f(i,z,\zeta)\,\mu_{\chi_{t+1}(z)}(d\zeta)\Big]
\]
with weight at most $d_j+\operatorname{wt}(\cE)$ and bound at most $\Phi\Lambda(\cE)$. If $f$ does not depend on $\zeta$ and each $\mu_{i'}$ has total mass one, we can omit the child expansion. At any stage, including $H$, a direct integral $Q_{j,i}f(i,\cdot)$ uses one edge of weight $d_j$ and has bound $\Phi$ for $|f|\le\Phi$.
\item \emph{Kernels.} Let $\cE$ expand scalars $x_i\in[0,1]$. For each power $x_i^k$ in \eqref{eq:multi-kernel} use $k$ independent copies of $\cE$, joined at the root by (R2). Applying $\mathcal K_d$ thus gives an expansion $\cE'$ of the laws $\mathcal K_d(x_i,\cdot)$ with
\[
 \operatorname{wt}(\cE')\le(2d+1)\operatorname{wt}(\cE),\qquad \log\Lambda(\cE')\le Cd+(2d+1)\log\Lambda(\cE).
\]
\end{enumerate}
For example, a scalar mass $a_j=Q_j1$ uses its own edge, and $r_j=1-Q_j1$ is expanded by subtraction with $\Lambda\le2$. In particular nonlinear operations act on the auxiliary values inside $\Psi$, never on signed estimates of means.

\begin{lemma}[Size of the expansion]\label{lem:ms-size}
Given a pilot satisfying \eqref{eq:multi-pilot}, for every stage $t$ and level $j_0\le l\le L$ the laws of $T_{t,l}(i)$ have an expansion $\cE_{t,l}$ with
\[
 \operatorname{wt}(\cE_{t,l})\le\xi_t d_l,\qquad
 \log\Lambda(\cE_{t,l})\le\xi_t d_l\log(eD)/b,
\]
where $\xi_{H+1}=0$ and $\xi_t=C(L+1)^2(1+\xi_{t+1})$. For some finite indexed family of trees $\mathsf g$ with root cell $\chi(o)=\chi_0(z_o)$ and known bounded integrands $\phi_{\mathsf g}$, we have
\begin{equation}\label{eq:multi-size}
\begin{gathered}
 \E T_{0,L}(\chi_0)=\sum_{\mathsf g}I_{\mathsf g},\qquad
 I_{\mathsf g}=\int\phi_{\mathsf g}(z)\,P(dz_o)\prod_{e=(u,v)}Q_{j(e),\chi(u)}(dz_v),\\
 \operatorname{wt}(\mathsf g)+1\le\Xi:=C_HD(L+1)^{2(H+1)},\qquad
 \sum_{\mathsf g}\|\phi_{\mathsf g}\|_\infty\le\exp\big(\Xi\log(eD)/b\big).
\end{gathered}
\end{equation}
\end{lemma}

\begin{proof}
The pilot law is a known point mass, expanded by the tree without edges. Fix $l>j_0$ and suppose the claim holds at $t+1$. Each argument $x_\iota$ at level $j$ uses a bounded number of edges at levels $j,j-1$ and at most two child laws of levels at most $j$. Multiply the child laws by (R2) and apply (R4), then (R2) for the scalar factors $a_{j-1}$, $r_{j-1}$ or $r_j$. Hence the weight of $x_\iota$ is at most $2(1+\xi_{t+1})d_j$ and its $\log\Lambda$ at most $2(1+\xi_{t+1})d_j\log(eD)/b$. Indeed, the coarse integrand costs at most $1+b\le eD$, the normalized bin integrands at most one, and the expansion of each deficit only doubles the bound. We used $d_j\ge b$ and $\log(eD)\ge1$.

Apply (R5) with $d=d_l/d_j$. Since $(2d+1)d_j\le3d_l$ and $d\le d_l/b$, this replaces $d_j$ by $d_l$ in both bounds, up to constants. The two coordinates have at most $8(L+1)^2$ arguments. Their draws are independent, so (R2) expands their joint law, and (R3) maps it to $T_{t,l}$ through \eqref{eq:multi-sum} and $F_t$. This proves the claim with $\xi_t=C(L+1)^2(1+\xi_{t+1})$.

To obtain \eqref{eq:multi-size}, draw $z_o\sim P$ at the root of each term of $\cE_{0,L}$ and set $\phi_{\mathsf g}(z)=\int\zeta\,\Psi(\chi_0(z_o),z;d\zeta)$. Integrating $\zeta$ gives the mean, and $|\zeta|\le1$ bounds the sum of the suprema by $\Lambda(\cE_{0,L})$. Use $\xi_0\le(C(L+1)^2)^{H+1}$ and count the root with weight one.
\end{proof}

\paragraph{Estimating the expansion.}
For each tree, first assign its edges disjoint intervals in $[0,1]$ of lengths $d_{j(e)}/\Xi$, possible by \eqref{eq:multi-size}. Use $\lceil N/\Xi\rceil$ fresh trajectories for the root empirical law $\widehat P_o$. Independently draw a Poisson$(N)$ pool with independent uniform marks on $[0,1]$. Each edge $e=(u,v)$ of level $j$ uses the trajectories marked in its interval to compute $\widehat Q^{\,e}_{j,i}$ from \cref{lem:ms-weights} at the parent's stage. These blocks are independent within a tree, with means $N_j=Nd_j/\Xi$, so $\tau_j=m\Xi d_j/N$. Set
\begin{equation}\label{eq:multi-estimator}
 \widehat I_{\mathsf g}=\int\phi_{\mathsf g}(z)\,\widehat P_o(dz_o)\prod_{e=(u,v)}\widehat Q^{\,e}_{j(e),\chi(u)}(dz_v),
 \qquad
 \widehat g=\mu\gamma+\sum_{\mathsf g}\widehat I_{\mathsf g}.
\end{equation}
Each $\widehat I_{\mathsf g}$ sums over assignments of trajectories to vertices that match each parent cell. Trees and prices share the root sample and the pool.

For $H=0$ and $b=1$, we have $\bar y_i=0$, $\omega_i=1$ and $\Delta_j=0$. Then $y_L=x^+-x^-+\sum_{j=1}^L(r_{j-1}Q_jE_0-r_jQ_{j-1}E_0)$ with $x^\pm=Q_0[(1\pm E_0)/2]$. Thus $\E T_{0,L}(\chi_0)$ averages a polynomial in these quantities over root cells. A factor $(x^+)^k$ uses $k$ disjoint blocks of level $0$. Each contributes $w_X$ times the mean of $(1+E_0)/2$ over its $X$ matches, or zero for $X=0$. Keeping the other blocks fixed, a deficit $r_j$ contributes $1-w_X$ from a separate level-$j$ block.

\begin{lemma}[Mean and variance of the estimate]\label{lem:ms-variance}
Given a pilot satisfying \eqref{eq:multi-pilot} and ignoring overflow of the pool, $\E[\widehat g\mid\text{pilot}]=\mu\gamma+\E T_{0,L}(\chi_0)$ and
\begin{equation}\label{eq:multi-var}
 \operatorname{Var}(\widehat g\mid\text{pilot})
 \le \frac{3\Xi^2}{N}\exp\left(\frac{m\Xi^2}{2N}+\frac{2\Xi\log(eD)}b\right).
\end{equation}
\end{lemma}

\begin{proof}
Fix a tree and write $F=\|\phi_{\mathsf g}\|_\infty$. Number the edges so each precedes its descendants. By independence and \cref{lem:ms-weights}(i), averaging over the blocks in reverse order replaces each $\widehat Q^{\,e}_{j,i}$ by $Q_{j,i}$. Averaging over the root sample gives $I_{\mathsf g}$.

For the variance, reveal the blocks in descending order, then the root sample. Let $\mathcal H_{>e}$ and $\mathcal H_{\ge e}$ be the $\sigma$-fields generated by the pilot and blocks indexed by $e'>e$ and $e'\ge e$, respectively. Revealing edge $e$ of level $j$ gives the martingale difference
\[
 D_e=\E[\widehat I_{\mathsf g}\mid\mathcal H_{\ge e}]
     -\E[\widehat I_{\mathsf g}\mid\mathcal H_{>e}]
     =\sum_i(\widehat Q^{\,e}_{j,i}-Q_{j,i})f_{e,i}.
\]
Given $\mathcal H_{>e}$, $f_{e,i}$ is fixed. It integrates $\phi_{\mathsf g}$ against the revealed signed measures, averaging the root and earlier blocks with the parent of $e$ restricted to cell $i$. This restriction leaves mass at most $p_i$ in the averaged prefix. Indeed, replacing each $Q_{j,i}=a_{j,i}P_i$ there by $P_i$ can only increase its mass, and every vertex then has marginal $P$ by $\sum_i p_iP_i=P$. By \cref{lem:ms-weights}(ii),
\[
 \|f_{e,i}\|_\infty\le Fp_i\exp\Big(\tfrac14\sum_{e'>e}\tau_{j(e')}\Big).
\]
Given $\mathcal H_{>e}$, the cell estimates are independent by Poisson splitting. By \cref{lem:ms-weights}(iii) and $\sum_{i:p_i>0}p_i^2/p_i=1$, the conditional variance of $D_e$ is at most $3F^2\exp(\sum_{e'}\tau_{j(e')}/2)/N_j$. The root increment obeys the same bound with $N/\Xi$ in the denominator. Summing the orthogonal increments and using $\sum_e\tau_{j(e)}\le m\Xi^2/N$ and $\sum_e1/N_{j(e)}+\Xi/N\le\Xi^2/N$ gives
\[
 \operatorname{Var}(\widehat I_{\mathsf g}\mid\text{pilot})\le\frac{3\Xi^2F^2}{N}\exp\Big(\frac{m\Xi^2}{2N}\Big).
\]
Across trees take the $L^2$ triangle inequality, since their data overlap, and use \eqref{eq:multi-size}.
\end{proof}

\paragraph{Choosing the scales before sampling.}
Take the least $L\ge1$ with $(C\sqrt{L+1})^{H+1}/D\le h/16$, using the constant from \cref{lem:ms-accuracy}. Then $L+1=O_{H,\delta}(\log(e/h))$ and $D\le C(L+1)^{(H+1)/2}/h$ by minimality. Fix sufficiently large constants $C_1,C_2$ and set
\[
 b_\star=C_1\Xi\log(eD)/\log m,\qquad N=\lceil C_2 m \Xi^2/\log m\rceil .
\]
If $b_\star>D$, then $\log m\le C(L+1)^{2(H+1)+1}$. The $O_\delta(m/h^2)$ bound from \cref{app:evallearn} suffices for both branches of the stated minimum, by \cref{thm:upper} with all rules. Its lower bound differs from $V(P)$ by at most the certified gap on the joint success event. Otherwise take the smallest dyadic $b\ge\max\{1,b_\star\}$, so $b\le D$.

In this second case the bias at each price is at most $h/16$ by \cref{lem:ms-accuracy}. Taking $1/(2C_2)+2/C_1\le1/4$ in \eqref{eq:multi-var} bounds the variance by $3\log m/(C_2 m^{3/4})$. By Chebyshev and a union bound the chance of a deviation above $h/8$ anywhere on the grid is at most $C\log m/(C_2 m^{3/4}h^4)$. Since $b_\star\le D$ implies $\log m\ge C_1(\Xi/D)\log(eD)$ and $D\ge1/h$, take $C_1\ge32$ and $\Xi\ge D$ to ensure $h^{-4}\le m^{1/8}$. Increasing $C_2$ makes the failure probability at most $\delta/3$ uniformly. Draw the pool size first and return zero if it exceeds $2N$. This costs at most $1/N\le\delta/3$ by coupling to an unlimited stream, without conditioning on the size.

Including pilot failure, with probability at least $1-\delta$ the grid error is at most $3h/16$. Return
\[
 L_n=(B/s)\left[\max_{\text{grid}}\widehat g-h/4\right]_+ .
\]
The grid loses at most $h/8$, hence $0\le V(P)-L_n\le\varepsilon B$. For $b>1$ we have $b<2b_\star$ and $\vartheta\le C\log m$, so the pilot costs at most $Cm\Xi^2\log^2(eD)/\log m$ trajectories. For $b=1$ it costs none. The total is bounded by
\[
 C\,\frac{m\Xi^2\log^2(eD)}{\log m}
 \le C\,\frac{m}{h^2\log m}\log^{5H+7}(e/h).
\]
The exponent $5(H+1)+2$ comes from $D^2$, $(L+1)^{4(H+1)}$ and the two pilot logarithms. Taking the smaller sufficient sample size here and in \cref{app:evallearn} before seeing data proves the claim.

The constant obtained here is polynomial in $1/\delta$, through Markov's inequality in \cref{lem:ms-pilot} and Chebyshev's inequality above. Running the procedure at a fixed level on $O(\log(1/\delta))$ independent batches and returning the median bound makes the dependence logarithmic, since a median of bounds of which most are valid and accurate lies between two of them. The expansion is finite but can have many terms. This argument bounds sample size, not running time. \qed

\subsection{One decision with a shrinking tolerance}\label{app:onestep}

When $H=0$, the minimum compares just two actions. We can estimate its expectation by estimating a distance between distributions. Throughout this proof fix $a>0$ and let $h=s\varepsilon\ge m^{-a}$. Use costs in units of $B$ and the original grid of mesh $\varepsilon/16$ on $\lambda+\mu\le1/s$ from \cref{app:treevalue}. Writing $c=\cdef/B$ for the normalized deferral fee, the two adjusted costs before adding $\mu\gamma$ are $\lambda(\rho_0-\alpha)-\mu$ and $c$. If $\lambda=0$ or $\lambda>0$ and $t=\alpha+(c+\mu)/\lambda\ge1$, answering always minimizes adjusted cost. The empirical mean error then suffices. Otherwise $0<t<1$.

\paragraph{From decisions to a distance.}
Partition the $m$ cells into $K=\lceil\sqrt m\rceil$ groups of size at most $K$. In a group $g$ of positive probability $p_g$, put $p_{ij}=P(\chi_0=i,E_0=j\mid g)$, padding with zeros as needed. The expected gain over deferring, in units of $\lambda$, is
\[
 D_g=\sum_i[t p_{i0}-(1-t)p_{i1}]_+,\qquad
 g_{\cF}(\theta)=\mu\gamma+c-\lambda\sum_g p_gD_g .
\]
To estimate $D_g$, form two distributions $U,V$ on these cells and two extra symbols $A,B'$. Put $U_i=t p_{i0}/2$, $V_i=(1-t)p_{i1}/2$, $U_A=1/2$, $V_A=0$ and assign the remaining mass to $B'$. Then $U_{B'}\le V_{B'}$. Summing the positive differences gives $\|U-V\|_1=1+D_g$. To sample $U$, output $A$ with probability $1/2$. Otherwise retain $i$ only for a correct answer and with probability $t$, sending the rest to $B'$. For $V$, retain $i$ only for an error and with probability $(1-t)/2$, sending the rest to $B'$.

\paragraph{Accuracy at one price.}
Take a batch of $n=\lceil C m/(h^2\log m)\rceil$ trajectories. Conditional on the group counts, the samples in different groups are independent. Use independent randomization across groups and set $D_g=0$ for zero-mass groups. In a group with $k$ observations return $\widehat D_g=0$ if $k<m^{1/4}$. Otherwise \citet[Theorem~6]{jiao2018l1} gives an estimator with
\[
 \E[(\widehat D_g-D_g)^2\mid k]\le C_a K/(k\log m).
\]
Indeed, simulate four independent Poisson counts of mean $\lfloor k/8\rfloor$ and use disjoint observations to make two samples from each distribution. Subtract one from the distance estimate and clip to $[0,1]$. Return zero on overflow, which adds at most $\exp(-\Omega(k))$ to the risk by coupling to an infinite stream. The cited log-size condition holds since $\log k$ is between $\tfrac14\log m$ and $(2+2a)\log m$ for large $m$, while the alphabet has size $K+2$. Thus $C_a$ can be chosen before $C$.

Weight each group by its observed frequency $k_g/n$. Relative to $\sum_g(k_g/n)D_g$, Cauchy--Schwarz and conditional independence give
\[
 |\text{conditional bias}|\le\frac{K m^{1/4}}n+
 \sqrt{\frac{C_a K^2}{n\log m}},\qquad
 \text{conditional variance}\le\frac{C_a K}{n\log m}.
\]
For large enough $C$ and then $m$, these are at most $h/16$ and $O_a(h^2/\sqrt m)$ respectively. The average of the true $D_g$ over sampled groups differs from $\sum_g p_gD_g$ by at most $h/16$ except with probability $2\exp(-nh^2/128)$. Chebyshev's inequality at $h/16$ and $\lambda\le1/s$ now give error at most $\varepsilon/4$ in $g_{\cF}(\theta)$ except with probability $O_a(m^{-1/2})$. The same bound holds in the always-answer case by Hoeffding's inequality.

\paragraph{Uniformity across prices.}
Take the median at each price over $2J-1$ independent batches for $J=\lfloor4a\rfloor+1$. At least $J$ batches must fail for the median to fail. A union bound over $O(h^{-2})$ grid points gives failure probability $O_a(m^{2a-J/2})$, below $\delta$ for sufficiently large $m$. Subtract $\varepsilon/4$ from the maximum, clip below at zero and multiply by $B$. The grid loses at most $\varepsilon/8$, so this proves the one-stage claim of \cref{thm:value} for large $m$. For the remaining $m\ge8$, absorb the bounded $\log m$ into the constant in \cref{app:evallearn}. \qed

\section{Additional related work}\label{app:related}

\paragraph{Foresight as a benchmark.}
A prophet sees every value before choosing one. For independent nonnegative values, some stopping rule earns at least half of the prophet's expected reward \citep{krengel1978}, and a single threshold suffices \citep{samuelcahn1984}. \citet{hill1992survey} survey such prophet inequalities. For independent draws from an unknown distribution, the guarantee depends on how many extra samples the rule may use \citep{correa2019iid}, and \citet{goldenshluger2022optimal} propose a rule whose regret relative to the expected maximum vanishes over suitable nonparametric classes. In these works the analyst chooses foresight as the benchmark and asks how well a stopping rule can perform against it. In \cref{thm:ceiling} foresight is not a choice. It enters the lower bound because calibration data cannot rule it out, and only from the first non-atomic history onward. It limits what we can certify about a policy, not how well the policy performs.

\paragraph{Removing foresight.}
Dual methods for American options let the holder see the whole path and subtract a martingale from the payoff. Every martingale gives an upper bound on the price \citep{rogers2002monte,haugh2004pricing}, which \citet{andersen2004primal} compute by nested simulation. \citet{brown2010information} extend the idea to general dynamic programs. They relax nonanticipativity, penalize its violation and show that an ideal penalty makes the bound exact. Good penalties require conditional expectations given a history, which a simulator supplies by drawing new continuations. Full trajectories contain a single continuation of each non-atomic history. By \cref{thm:ceiling}, no penalty estimated from them can reliably lift a distribution-free bound above $\Vpc(P)$. The empirical tree of \cref{thm:atoms} approaches this ceiling. On histories seen only once, it is an information relaxation without a penalty. \citet{glanzer2025bounds} assume instead that continuation values lie in a reproducing kernel Hilbert space and obtain bounds on the optimal value at a prescribed confidence level.

%% file: main.bbl
\begin{thebibliography}{59}
\providecommand{\natexlab}[1]{#1}

\bibitem[Andersen and Broadie(2004)]{andersen2004primal}
L.~Andersen and M.~Broadie.
\newblock Primal-dual simulation algorithm for pricing multidimensional {A}merican options.
\newblock \emph{Management Science}, 50\penalty0 (9):\penalty0 1222--1234, 2004.

\bibitem[Angelopoulos et~al.(2025)]{angelopoulos2025ltt}
A.~N. Angelopoulos, S.~Bates, E.~J. Cand{\`e}s, M.~I. Jordan, and L.~Lei.
\newblock Learn then test: Calibrating predictive algorithms to achieve risk control.
\newblock \emph{The Annals of Applied Statistics}, 19:\penalty0 1641--1662, 2025.

\bibitem[Antoine et~al.(2007)]{antoine2007euclidean}
B.~Antoine, H.~Bonnal, and E.~Renault.
\newblock On the efficient use of the informational content of estimating equations: Implied probabilities and {E}uclidean empirical likelihood.
\newblock \emph{Journal of Econometrics}, 138\penalty0 (2):\penalty0 461--487, 2007.

\bibitem[Assouad(1983)]{assouad1983}
P.~Assouad.
\newblock Deux remarques sur l'estimation.
\newblock \emph{Comptes Rendus de l'Acad{\'e}mie des Sciences de Paris, S{\'e}rie I}, 296:\penalty0 1021--1024, 1983.

\bibitem[Backhoff et~al.(2022)]{backhoff2022adapted}
J.~Backhoff, D.~Bartl, M.~Beiglb{\"o}ck, and J.~Wiesel.
\newblock Estimating processes in adapted {W}asserstein distance.
\newblock \emph{The Annals of Applied Probability}, 32\penalty0 (1):\penalty0 529--550, 2022.

\bibitem[Bahadur and Savage(1956)]{bahadur1956}
R.~R. Bahadur and L.~J. Savage.
\newblock The nonexistence of certain statistical procedures in nonparametric problems.
\newblock \emph{The Annals of Mathematical Statistics}, 27\penalty0 (4):\penalty0 1115--1122, 1956.

\bibitem[Barber(2020)]{barber2020binary}
R.~F. Barber.
\newblock Is distribution-free inference possible for binary regression?
\newblock \emph{Electronic Journal of Statistics}, 14\penalty0 (2):\penalty0 3487--3524, 2020.

\bibitem[Barber et~al.(2021)]{barber2021limits}
R.~F. Barber, E.~J. Cand{\`e}s, A.~Ramdas, and R.~J. Tibshirani.
\newblock The limits of distribution-free conditional predictive inference.
\newblock \emph{Information and Inference: A Journal of the IMA}, 10\penalty0 (2):\penalty0 455--482, 2021.

\bibitem[Bates et~al.(2021)]{bates2021rcps}
S.~Bates, A.~Angelopoulos, L.~Lei, J.~Malik, and M.~I. Jordan.
\newblock Distribution-free, risk-controlling prediction sets.
\newblock \emph{Journal of the ACM}, 68\penalty0 (6):\penalty0 43:1--43:34, 2021.

\bibitem[Brier(1950)]{brier1950}
G.~W. Brier.
\newblock Verification of forecasts expressed in terms of probability.
\newblock \emph{Monthly Weather Review}, 78\penalty0 (1):\penalty0 1--3, 1950.
\bibitem[Brown et~al.(2010)]{brown2010information}
D.~B. Brown, J.~E. Smith, and P.~Sun.
\newblock Information relaxations and duality in stochastic dynamic programs.
\newblock \emph{Operations Research}, 58\penalty0 (4, part 1):\penalty0 785--801, 2010.

\bibitem[Cai and Low(2011)]{cai2011nonsmooth}
T.~T. Cai and M.~G. Low.
\newblock Testing composite hypotheses, {H}ermite polynomials and optimal estimation of a nonsmooth functional.
\newblock \emph{The Annals of Statistics}, 39\penalty0 (2):\penalty0 1012--1041, 2011.

\bibitem[Chen et~al.(2024)]{chen2024frugalgpt}
L.~Chen, M.~Zaharia, and J.~Zou.
\newblock {FrugalGPT}: How to use large language models while reducing cost and improving performance.
\newblock \emph{Transactions on Machine Learning Research}, 2024.

\bibitem[Cie{\'s}lak and Czy{\.z}ewski(2026)]{cieslak2026choice}
D.~Cie{\'s}lak and A.~Czy{\.z}ewski.
\newblock The price of choice in selective prediction.
\newblock arXiv:2610.29067v1, 2026.

\bibitem[Correa et~al.(2019)]{correa2019iid}
J.~Correa, P.~D{\"u}tting, F.~Fischer, and K.~Schewior.
\newblock Prophet inequalities for i.i.d.\ random variables from an unknown distribution.
\newblock In \emph{Proceedings of the ACM Conference on Economics and Computation (EC)}, 2019.

\bibitem[Dvoretzky et~al.(1956)]{dvoretzky1956}
A.~Dvoretzky, J.~Kiefer, and J.~Wolfowitz.
\newblock Asymptotic minimax character of the sample distribution function and of the classical multinomial estimator.
\newblock \emph{The Annals of Mathematical Statistics}, 27\penalty0 (3):\penalty0 642--669, 1956.

\bibitem[Franc et~al.(2023)]{franc2023optimal}
V.~Franc, D.~Prusa, and V.~Voracek.
\newblock Optimal strategies for reject option classifiers.
\newblock \emph{Journal of Machine Learning Research}, 24\penalty0 (11):\penalty0 1--49, 2023.

\bibitem[Gavrea(1996)]{gavrea1996positive}
I.~Gavrea.
\newblock The approximation of the continuous functions by means of some linear positive operators.
\newblock \emph{Results in Mathematics}, 30:55--66, 1996.

\bibitem[Geifman and El-Yaniv(2017)]{geifman2017selective}
Y.~Geifman and R.~El-Yaniv.
\newblock Selective classification for deep neural networks.
\newblock In \emph{Advances in Neural Information Processing Systems 30}, 2017.

\bibitem[Glanzer et~al.(2025)]{glanzer2025bounds}
M.~Glanzer, S.~Maier, and G.~C. Pflug.
\newblock Guaranteed bounds for optimal stopping problems using kernel-based non-asymptotic uniform confidence bands.
\newblock \emph{European Journal of Operational Research}, 327\penalty0 (1):\penalty0 162--173, 2025.

\bibitem[Goel et~al.(2017)]{goel2017sample}
K.~Goel, C.~Dann, and E.~Brunskill.
\newblock Sample efficient policy search for optimal stopping domains.
\newblock In \emph{Proceedings of the Twenty-Sixth International Joint Conference on Artificial Intelligence (IJCAI)}, pages 1711--1717, 2017.

\bibitem[Goldenshluger and Zeevi(2022)]{goldenshluger2022optimal}
A.~Goldenshluger and A.~Zeevi.
\newblock Optimal stopping of a random sequence with unknown distribution.
\newblock \emph{Mathematics of Operations Research}, 47\penalty0 (1):\penalty0 29--49, 2022.

\bibitem[Gonska and Tachev(2003)]{gonska2003second}
H.~H. Gonska and G.~T. Tachev.
\newblock The second {Ditzian--Totik} modulus revisited: Refined estimates for positive linear operators.
\newblock \emph{Revue d'Analyse Num\'erique et de Th\'eorie de l'Approximation}, 32(1):39--61, 2003.

\bibitem[Gopalan et~al.(2026)]{gopalan2026efficient}
P.~Gopalan, K.~Stavropoulos, K.~Talwar, and P.~Tankala.
\newblock Efficient calibration for decision making.
\newblock In \emph{Proceedings of the 58th Annual ACM Symposium on Theory of Computing}, pages 2164--2175, 2026.
\bibitem[Guigues et~al.(2017)]{guigues2017bounds}
V.~Guigues, A.~Juditsky, and A.~Nemirovski.
\newblock Non-asymptotic confidence bounds for the optimal value of a stochastic program.
\newblock \emph{Optimization Methods and Software}, 32\penalty0 (5):\penalty0 1033--1058, 2017.

\bibitem[Haugh and Kogan(2004)]{haugh2004pricing}
M.~B. Haugh and L.~Kogan.
\newblock Pricing {A}merican options: A duality approach.
\newblock \emph{Operations Research}, 52\penalty0 (2):\penalty0 258--270, 2004.

\bibitem[Helfrich et~al.(2023)]{helfrich2023convex}
S.~Helfrich, S.~Ruzika, and C.~Thielen.
\newblock Efficiently constructing convex approximation sets in multiobjective optimization problems.
\newblock arXiv:2305.15166v2, 2023.

\bibitem[Hill and Kertz(1992)]{hill1992survey}
T.~P. Hill and R.~P. Kertz.
\newblock A survey of prophet inequalities in optimal stopping theory.
\newblock \emph{Contemporary Mathematics}, 125:\penalty0 191--207, 1992.

\bibitem[Hoeffding(1963)]{hoeffding1963}
W.~Hoeffding.
\newblock Probability inequalities for sums of bounded random variables.
\newblock \emph{Journal of the American Statistical Association}, 58\penalty0 (301):\penalty0 13--30, 1963.

\bibitem[Hironaka and Goda(2023)]{hironaka2023estimating}
T.~Hironaka and T.~Goda.
\newblock Estimating nested expectations without inner conditional sampling and application to value of information analysis.
\newblock arXiv:2306.04363, 2023.

\bibitem[Hu et~al.(2023)]{hu2023omni}
L.~Hu, I.~R. Livni Navon, O.~Reingold, and C.~Yang.
\newblock Omnipredictors for constrained optimization.
\newblock In \emph{Proceedings of the 40th International Conference on Machine Learning}, PMLR 202, pages 13497--13527, 2023.

\bibitem[Jiao et~al.(2018)]{jiao2018l1}
J.~Jiao, Y.~Han, and T.~Weissman.
\newblock Minimax estimation of the {$L_1$} distance.
\newblock \emph{IEEE Transactions on Information Theory}, 64\penalty0 (10):\penalty0 6672--6706, 2018. Preprint at arXiv:1705.00807.

\bibitem[Jiao et~al.(2019)]{jiao2019limits}
J.~Jiao, Y.~Han, I.~Fischer-Hwang, and T.~Weissman.
\newblock Estimating the fundamental limits is easier than achieving the fundamental limits.
\newblock \emph{IEEE Transactions on Information Theory}, 65\penalty0 (10):\penalty0 6704--6715, 2019. Preprint at arXiv:1707.01203.

\bibitem[Khan and Subramanian(2023)]{khan2023cooperative}
N.~Khan and V.~Subramanian.
\newblock Cooperative multi-agent constrained {POMDP}s: Strong duality and primal-dual reinforcement learning with approximate information states.
\newblock arXiv:2307.16536, 2023.

\bibitem[Kong et~al.(2020)]{kong2020sublinear}
W.~Kong, E.~Brunskill, and G.~Valiant.
\newblock Sublinear optimal policy value estimation in contextual bandits.
\newblock In \emph{Proceedings of the 23rd International Conference on Artificial Intelligence and Statistics (AISTATS)}, volume 108 of \emph{PMLR}, pages 4377--4387, 2020.

\bibitem[Krengel and Sucheston(1978)]{krengel1978}
U.~Krengel and L.~Sucheston.
\newblock On semiamarts, amarts, and processes with finite value.
\newblock In \emph{Probability on Banach Spaces}, volume~4 of \emph{Advances in Probability and Related Topics}, pages 197--266. Dekker, New York, 1978.

\bibitem[Lee and Barber(2021)]{lee2021distribution}
Y.~Lee and R.~F. Barber.
\newblock Distribution-free inference for regression: discrete, continuous, and in between.
\newblock In \emph{Advances in Neural Information Processing Systems}, volume~34, 2021.

\bibitem[Li et~al.(2026)]{li2026babr}
X.~Li, N.~Xu, G.~Xu, C.-H. Chiu, K.~Huang, D.~Z. Chen, and Y.~Shi.
\newblock Trajectory-cost optimization for multi-stage {LLM} routing with finite-sample deployment guarantees.
\newblock arXiv:2612.02027v1, 2026.

\bibitem[Massart(1990)]{massart1990}
P.~Massart.
\newblock The tight constant in the {D}voretzky--{K}iefer--{W}olfowitz inequality.
\newblock \emph{The Annals of Probability}, 18\penalty0 (3):\penalty0 1269--1283, 1990.

\bibitem[Maurer and Pontil(2009)]{maurer2009empirical}
A.~Maurer and M.~Pontil.
\newblock Empirical {B}ernstein bounds and sample variance penalization.
\newblock In \emph{Proceedings of the 22nd Conference on Learning Theory}, 2009.

\bibitem[M{\"u}ller et~al.(2025)]{muller2025models}
M.~M. M{\"u}ller, Y.~Luo, and R.~F. Barber.
\newblock Are all models wrong? {F}undamental limits in distribution-free empirical model falsification.
\newblock In \emph{Proceedings of the Thirty Eighth Conference on Learning Theory}, volume 291 of \emph{PMLR}, pages 4271--4308, 2025. Preprint at arXiv:2502.06765.

\bibitem[Okati et~al.(2023)]{okati2023within}
N.~Okati, S.~Tsirtsis, and M.~Gomez~Rodriguez.
\newblock On the within-group fairness of screening classifiers.
\newblock In \emph{Proceedings of the 40th International Conference on Machine Learning}, PMLR 202, pages 26495--26516, 2023.
\bibitem[Orlitsky et~al.(2016)]{orlitsky2016unseen}
A.~Orlitsky, A.~T. Suresh, and Y.~Wu.
\newblock Optimal prediction of the number of unseen species.
\newblock \emph{Proceedings of the National Academy of Sciences}, 113\penalty0 (47):\penalty0 13283--13288, 2016.

\bibitem[Perez-Lebel et~al.(2025)]{perez2025grouping}
A.~Perez-Lebel, G.~Varoquaux, S.~Koyejo, M.~Doutreligne, and M.~Le~Morvan.
\newblock Decision from suboptimal classifiers: Excess risk pre- and post-calibration.
\newblock In \emph{Proceedings of the 28th International Conference on Artificial Intelligence and Statistics}, PMLR 258, pages 2395--2403, 2025. Full version at arXiv:2503.18025v1.

\bibitem[Pflug and Pichler(2016)]{pflug2016tree}
G.~C. Pflug and A.~Pichler.
\newblock From empirical observations to tree models for stochastic optimization: Convergence properties.
\newblock \emph{SIAM Journal on Optimization}, 26\penalty0 (3):\penalty0 1715--1740, 2016.

\bibitem[Rigollet and Tong(2011)]{rigollet2011np}
P.~Rigollet and X.~Tong.
\newblock {N}eyman--{P}earson classification under a strict constraint.
\newblock In \emph{Proceedings of the 24th Annual Conference on Learning Theory}, PMLR 19, pages 595--614, 2011.

\bibitem[Rogers(2002)]{rogers2002monte}
L.~C.~G. Rogers.
\newblock Monte {C}arlo valuation of {A}merican options.
\newblock \emph{Mathematical Finance}, 12\penalty0 (3):\penalty0 271--286, 2002.

\bibitem[Roijers et~al.(2013)]{roijers2013survey}
D.~M. Roijers, P.~Vamplew, S.~Whiteson, and R.~Dazeley.
\newblock A survey of multi-objective sequential decision-making.
\newblock \emph{Journal of Artificial Intelligence Research}, 48:\penalty0 67--113, 2013.

\bibitem[Samuel-Cahn(1984)]{samuelcahn1984}
E.~Samuel-Cahn.
\newblock Comparison of threshold stop rules and maximum for independent nonnegative random variables.
\newblock \emph{The Annals of Probability}, 12\penalty0 (4):\penalty0 1213--1216, 1984.

\bibitem[{\c S}en et~al.(2026)]{sen2026multistage}
B.~{\c S}en, Y.~Hu, and D.~Kuhn.
\newblock Multistage conditional compositional optimization.
\newblock arXiv:2604.14075, 2026.

\bibitem[Shapiro(2003)]{shapiro2003inference}
A.~Shapiro.
\newblock Inference of statistical bounds for multistage stochastic programming problems.
\newblock \emph{Mathematical Methods of Operations Research}, 58\penalty0 (1):\penalty0 57--68, 2003.

\bibitem[Subramanian et~al.(2022)]{subramanian2022ais}
J.~Subramanian, A.~Sinha, R.~Seraj, and A.~Mahajan.
\newblock Approximate information state for approximate planning and reinforcement learning in partially observed systems.
\newblock \emph{Journal of Machine Learning Research}, 23\penalty0 (12):\penalty0 1--83, 2022.

\bibitem[Syed and Wang(2023)]{syed2023optimal}
Y.~Syed and G.~Wang.
\newblock Optimal randomized multilevel {Monte Carlo} for repeatedly nested expectations.
\newblock In \emph{Proceedings of the 40th International Conference on Machine Learning}, PMLR 202, pages 33343--33364, 2023.

\bibitem[Tsybakov(2009)]{tsybakov2009}
A.~B. Tsybakov.
\newblock \emph{Introduction to Nonparametric Estimation}.
\newblock Springer, New York, 2009.

\bibitem[Vaswani et~al.(2022)]{vaswani2022cmdp}
S.~Vaswani, L.~F. Yang, and C.~Szepesv{\'a}ri.
\newblock Near-optimal sample complexity bounds for constrained {MDP}s.
\newblock In \emph{Advances in Neural Information Processing Systems 35}, 2022.

\bibitem[Wang et~al.(2021)]{wang2021split}
H.~Wang, H.~Hsu, M.~Diaz, and F.~P. Calmon.
\newblock To split or not to split: The impact of disparate treatment in classification.
\newblock \emph{IEEE Transactions on Information Theory}, 67\penalty0 (10):\penalty0 6733--6757, 2021.
\bibitem[Wu and Rus(2026a)]{wu2026safe}
Y.~Wu and V.~Rus.
\newblock Safe to stop? {R}isk-constrained stopping for sequential clinical diagnosis agents.
\newblock arXiv:2609.09678, 2026a.

\bibitem[Wu and Rus(2026b)]{wu2026certified}
Y.~Wu and V.~Rus.
\newblock Safe but not certified: {T}he calibration cost of a risk-controlled stopping policy.
\newblock arXiv:2612.26192, 2026b.

\bibitem[Zheng et~al.(2021)]{zheng2021casehold}
L.~Zheng, N.~Guha, B.~R. Anderson, P.~Henderson, and D.~E. Ho.
\newblock When does pretraining help? {A}ssessing self-supervised learning for law and the {CaseHOLD} dataset of 53{,}000+ legal holdings.
\newblock In \emph{Proceedings of the 18th International Conference on Artificial Intelligence and Law (ICAIL)}, pages 159--168, 2021.

\end{thebibliography}
